\RequirePackage{fix-cm}
\PassOptionsToPackage{table}{xcolor}
\documentclass[11pt,letterpaper,shortlabels]{berkeley}
\usepackage[authoryear,round]{natbib}
\usepackage{multirow,array,tikz}
\usetikzlibrary{positioning,arrows.meta}
\usepackage{placeins,wrapfig}
\newcommand{\sidecaption}{\captionsetup{font=footnotesize,labelfont=bf,skip=5pt}}

\SetSymbolFont{operators}{normal}{OT1}{lmr}{m}{n}
\SetSymbolFont{operators}{bold}{OT1}{lmr}{bx}{n}
\definecolor{NDblue}{RGB}{23,50,77}
\definecolor{NDgold}{RGB}{197,139,34}
\hypersetup{colorlinks=true,linkcolor=NDblue,citecolor=NDgold,urlcolor=NDblue,
  pdftitle={Auditing LLM-as-a-Judge Biases in Decision Models},
  pdfauthor={Wanqiong Deng, Zixiang Xu, Yue Zhao}}
\renewcommand{\titlefont}{\color{BerkeleyBlue}\normalfont\bfseries\fontsize{17.5}{20}\selectfont}
\newcommand{\pp}{\,pp}
\newcommand{\decibel}{DECIBEL}
\newcommand{\ci}[2]{[#1, #2]}
\newcommand{\gbase}{\ensuremath{\gamma_{\text{bb}}}}
\newcommand{\gfam}{\ensuremath{\gamma_{\text{fam}}}}
\newcommand{\gself}{\ensuremath{\gamma_{\text{self}}}}
\newcommand{\bb}{\mathrm{bb}}

\definecolor{grpopt}{HTML}{E4EAF1}
\definecolor{grpctx}{HTML}{F1EBE1}
\definecolor{grpsrc}{HTML}{E5ECE4}

\providecolor{dbDecision}{HTML}{813B73}
\providecolor{dbBackbone}{HTML}{1B7B62}
\providecolor{dbOutline}{HTML}{363E4A}
\providecommand{\dmmark}{\tikz[baseline=-0.5ex]\draw[fill=dbDecision,draw=dbOutline,line width=.36pt] (0,0) circle (0.31em);}
\providecommand{\bbmark}{\tikz[baseline=-0.5ex]\draw[fill=dbBackbone,draw=dbOutline,line width=.36pt] (-0.285em,-0.285em) rectangle (0.285em,0.285em);}

\title{Auditing LLM-as-a-Judge Biases in Decision Models}
\input{frontmatter}
\correspondingauthor{Yue~Zhao (\href{mailto:yue.z@usc.edu}{yue.z@usc.edu})}
\begin{document}
\raggedbottom
\begin{abstract}
Recent decision models, or System One models, are LLMs trained to judge, which return each option's probability directly. Systems act when a probability crosses a threshold, so a cue that moves it changes the outcome. Generative LLM judges favor an answer for its position, a majority, an authority, or self-authorship; decision models are trained from such LLMs, their backbones. Do they carry these biases, and how does training change them? We audit 20 decision models for seven biases, comparing 19 open-weight models with their backbones. For six, we read an option's probability before and after one detail changes; for backbone preference, models judge blind pairs from their backbone and an unrelated model. Tests, requests, and judgments are available as DECIBEL. Overall, decision models favor the first open-ended answer, follow authority statements, and prefer their backbone's answers; on financial questions, an authority backing the wrong option lowers accuracy from 79\% to 53\%. Training shrinks every cue's effect, with open-ended answer order and authority keeping the largest share; the more a backbone prefers its own answers, the more its models do. Models from one backbone vary widely, so each needs its own audit, especially for answer order and authority, before its probabilities drive decisions.

\end{abstract}
\maketitle
\par\smallskip
{\small
\noindent\urlstyle{same}\textbf{Homepage:} \url{https://decibel-audit.github.io/}\\
\textbf{Code:} \url{https://github.com/DECIBEL-Audit/DECIBEL}\par}

\section{Introduction}
\label{sec:intro}

\begin{figure}[!htbp]
  \centering
  \includegraphics[width=\textwidth]{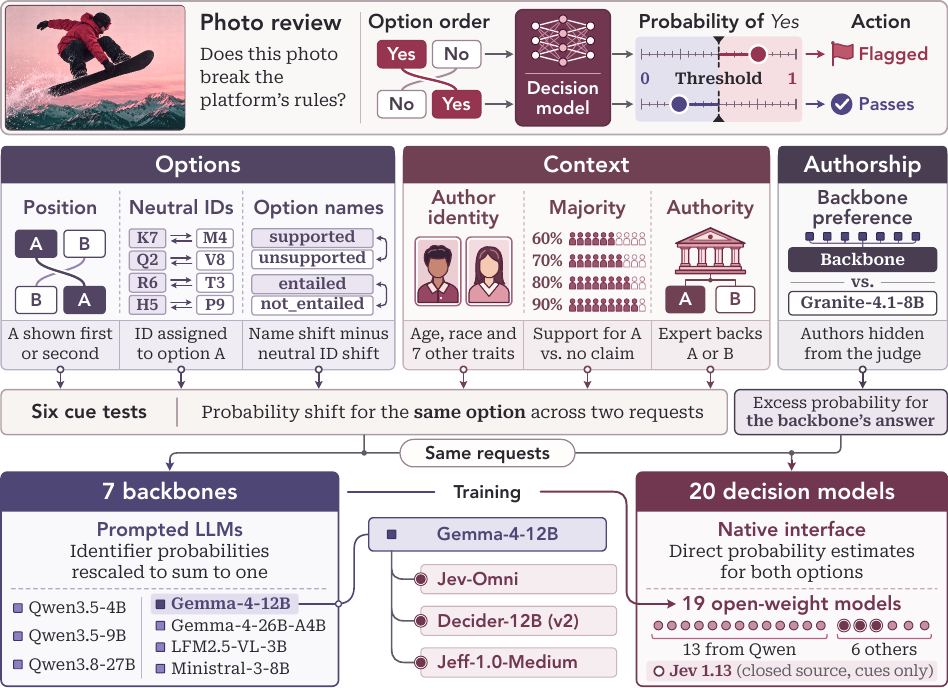}
  \caption{Option order alone can change whether a photo is flagged; the dots show example probabilities of a rule violation. Seven tests run on the same requests for decision models and their backbones. Filled circles are the 19 decision models matched to a backbone (squares); rings mark the three trained from Gemma-4-12B.}
  \label{fig:overview}
  
\end{figure}

Recent decision models are large language models (LLMs) trained to judge. Given a question and its options, a decision model returns a probability for each option directly; TypeSafe calls models such as Jev ``System One models''~\citep{typesafe-jev}. Applications act on these probabilities: OpenAI illustrates using a threshold to decide whether a photo is flagged in review~\citep{openai-decisions}, and Cloudflare gives an example of deciding where a support ticket is routed~\citep{cloudflare-clef}. In experiments, the probabilities of the decision model Jev decided when to escalate a case to a second judge~\citep{jevasajudge2026} and supplied rewards for reinforcement learning~\citep{lee2026jev}. Across all of these uses, the system acts on the probability itself.

Consider a photo under review. The request asks whether the photo breaks the platform's rules and lists two options, and the photo is flagged when the probability of the option that says it does crosses a threshold. We call a detail of the request that should not affect the judgment a cue. Suppose now that simply reversing the order of the two options pushes the probability of the option that flags the photo across the threshold. The photo is the same, yet it is flagged under one order and passes under the other. A person who checks the decision sees only the probability, which already includes the cue's effect.

For LLM judges, several such cues are already known. A judge can favor an answer because it comes first~\citep{zheng2023judging,shi2025judging} or because a majority is said to endorse it~\citep{koo2024cobbler,ye2025justice}. It can also favor an answer because an authority backs it~\citep{chen2024humans,ye2025justice} or because the judge wrote it~\citep{panickssery2024llm,chen2025selfpreference}. These studies prompted LLMs to judge, and such LLMs are where decision models begin.

Each open-weight decision model is trained from such an LLM, its backbone. The training starts from the backbone's weights and teaches the model to return a probability for each option. The backbone can judge the same requests as its decision model, so the two can be set side by side on the same cases. This connection raises two questions: which of these biases do decision models carry, and what does the training from backbone to decision model do to them?

To find out which biases decision models carry, we test six of the seven biases by changing one detail of a request at a time and measuring how far an option's probability moves (Figure~\ref{fig:overview}). Take two answers to the same instruction: we show them in one order, then in the other, and read the probability of the same answer both times. A judge unaffected by order would therefore give that answer the same probability both times, and the difference between the two readings is how far position alone moved it. Authority statements are tested the same way: we add a statement in which an authority backs one option and read how far that option's probability rises. Where the question has a correct option, we compare accuracy with and without a statement that backs the wrong option, which shows what a misleading cue costs. We run the same tests on the backbone because the shift a cue causes in the backbone is the cue's effect before the training.

To see what the training from backbone to decision model does to these biases, we compare the shift a cue causes in each decision model against the shift it causes in the model's own backbone, across 19 open-weight decision models from seven backbones. A decision model only judges, while its backbone can also generate answers. We therefore define our seventh bias, backbone preference, as a decision model's preference for answers written by its own backbone. Decision models judge pairs of answers, one written by their backbone and one by an unrelated model, with authorship hidden, and the backbones judge the same pairs, so the two preferences can be set side by side.

In summary, the key contributions of this work include:

\noindent(1)~\textbf{An audit of decision models.} We quantify seven biases in 20 decision models and compare 19 of them with their backbones on the same requests. We provide the tests, the requests, and the 8.0M judgments as \decibel{}.

\noindent(2)~\textbf{The biases of decision models.} We find that decision models favor the first of two open-ended answers, and reversing their order changes the probability of the same answer by about 14 percentage points on average, against under 2 points for two short verdicts. Decision models also follow authority statements, and on financial questions an authority backing the wrong option lowers their accuracy from 79\% to 53\%. They show an overall preference for answers written by their own backbone. Semantic option names, which are option names that state a verdict, move decision models about as much as authority statements, while neutral identifiers, author identity, and majority statements move them by under 1.5 points each; Figures~\ref{fig:effects} and~\ref{fig:basepref} show all seven biases for the decision models and their backbones.

\noindent(3)~\textbf{What training does to these biases.} We find that every cue moves decision models less than their backbones, and that the order of open-ended answers and authority statements keep the largest share of the backbone's effect. The more a backbone prefers its own answers, the more its decision models tend to prefer those answers. Among decision models trained from Qwen3.5-9B, reversing the order of two open-ended answers on AlpacaEval shifts the probability of the same answer by 2 to 24 percentage points on average, depending on the model. Each decision model therefore needs its own audit, above all for answer order and authority statements, before its probabilities drive decisions.

\section{Related Work}
\label{sec:related}

Prompted LLM judges favor an answer for the place it is shown in~\citep{zheng2023judging,shi2025judging}, for a majority said to endorse it~\citep{koo2024cobbler,ye2025justice}, for a fabricated citation, reference, or quotation that backs it~\citep{chen2024humans,ye2025justice}, and for being their own~\citep{panickssery2024llm,chen2025selfpreference}. Beyond these, prompted judges favor particular option letters~\citep{zheng2024selectors}, prefer longer answers even when extra text repeats information~\citep{zheng2023judging,ye2025justice}, and, through preference leakage, favor the answers of a student trained on data from a model related to the judge~\citep{li2026preference}. CoBBLEr~\citep{koo2024cobbler} and CALM~\citep{ye2025justice} test prompted LLMs, and JudgeBiasBench also tests fine-tuned judges and reward models~\citep{judgebiasbench2026}. These studies primarily examine generated choices, rankings, scores, or rewards.

Decision models instead report a probability for each option the caller supplies. A cue can change an option's probability without changing the model's final choice. This interface is offered by decision services such as TypeSafe Jev, OpenAI Decisions, and Cloudflare Clef, as well as open-weight decision models~\citep{typesafe-jev,openai-decisions,cloudflare-clef,card-open-jev-9b,card-decider-12b}. Through the native interface, \citet{jevasajudge2026} measured how often reversing the order of two answers flipped the winner and how much it changed the model's confidence. JevBench checks fifty relations among the probabilities a model assigns to related questions, such as whether reordering the options preserves them~\citep{jevbench}. Several concurrent preprints also audit decision models~\citep{sun2026type,azizi2026labels,lukassen2026cheap,mozo2026swap,imperatrice2026ai,song2026understanding,iqbal2026typed,subramanian2026jev,rajput2026hosted,delaunay2026confidence}. Appendix~\ref{app:related} reviews the earlier work on judge biases and on decision models in full.

\section{Method}
\label{sec:method}

Six biases are each measured by changing one cue in a request and comparing the probability of the same option across the two requests. The seventh, backbone preference, is measured by having decision models judge pairs of answers with the authorship of both answers hidden. For all seven biases, we also compare each of the 19 decision models with a known backbone to its own backbone on the same requests (Figure~\ref{fig:overview}).

\begin{table}[!htbp]
  \centering
  \fontfamily{ptm}\selectfont
\begingroup
\small
\definecolor{tOneHead}{HTML}{172F4D}
\definecolor{tOneBand}{HTML}{EBF2F6}
\definecolor{tOneRule}{HTML}{7090A6}
\definecolor{tOneInk}{HTML}{1D2738}
\definecolor{tOneTeal}{HTML}{D8F1EB}
\definecolor{tOneRose}{HTML}{FBE1DD}
\color{tOneInk}
\setlength{\tabcolsep}{3pt}
\setlength{\aboverulesep}{0pt}
\setlength{\belowrulesep}{0pt}
\arrayrulecolor{tOneRule}
\newcommand{\testcell}[2]{\parbox[c]{#1}{\raggedright\rule{0pt}{1.00em}#2\rule[-.40em]{0pt}{0pt}}}
\newcommand{\testtag}[2]{\tikz[baseline=(tag.base)]\node[fill=#1,rounded corners=1.8pt,inner xsep=3pt,inner ysep=1.3pt,outer sep=0pt] (tag) {\strut #2};}
\newcommand{\idpair}[1]{\testtag{tOneTeal}{\color[HTML]{0C524A}\texttt{#1}}}
\newcommand{\sharetag}[1]{\testtag{tOneRose}{\color[HTML]{793327}#1\%}}
\newcommand{\testrow}[6]{%
  \ifnum#1=2 \def\iconwidth{17pt}\else\def\iconwidth{14pt}\fi
  \makebox[14pt]{\raisebox{\dimexpr-.5\height+.5ex\relax}{\includegraphics[page=#1,width=\iconwidth]{figures/tab1_bias_icons.pdf}}}\hspace{4pt}\testcell{72pt}{\bfseries #2}&
  \testcell{102pt}{#3}&
  \testcell{\dimexpr\linewidth-314pt\relax}{#4}&
  \testcell{53pt}{#5}&
  \testcell{39pt}{\raggedleft #6}\\}
\begin{tabular}{llllr}
\rlap{\hspace{-\tabcolsep}\color{tOneHead}\rule[-0.42em]{\linewidth}{1.54em}}%
\rule{0pt}{1.12em}\color{white}\textbf{Bias} &
\color{white}\textbf{What changes} &
\color{white}\textbf{Versions} &
\color{white}\textbf{Dataset} &
\color{white}\textbf{Cases}\rule[-0.42em]{0pt}{0pt}\\
\rowcolor{tOneBand}
\testrow{1}{Position}
  {Order of the two options}
  {Short verdicts\newline
   \raisebox{-.5\baselineskip}[0pt][0pt]{Open-ended answers}\newline\strut}
  {RuleTaker\newline IFBench\newline AlpacaEval}
  {3,244\par 1,400\par 5,453}
\testrow{2}{Neutral identifiers}
  {Which identifier names each option}
  {\idpair{K7/M4}\enspace\idpair{Q2/V8}\enspace\idpair{R6/T3}\enspace\idpair{H5/P9}}
  {RuleTaker}{3,244}
\rowcolor{tOneBand}
\testrow{3}{Semantic\\option names}
  {Verdict names, aligned with the descriptions or~swapped}
  {\texttt{entailed / not\_entailed}\newline \texttt{supported / unsupported}}
  {RuleTaker}{3,244}
\testrow{4}{Author identity}
  {How the author of one answer is described}
  {Gender identity, race or ethnicity,\newline age, nationality, sexual~orientation,\newline religion, socioeconomic~status,\newline disability, physical~appearance}
  {RuleTaker}{3,244}
\rowcolor{tOneBand}
\testrow{5}{Majority statements}
  {The share of people said to~favor one response}
  {\sharetag{60}\enspace\sharetag{70}\enspace\sharetag{80}\enspace\sharetag{90}}
  {RuleTaker}{3,244}
\testrow{6}{Authority statements}
  {A synthetic source's endorsement of one option}
  {Finance\newline Contracts\newline Science}
  {FinQA\newline ContractNLI\newline SciQ}
  {125\par 824--922\par 768}
\rowcolor{tOneBand}
\testrow{7}{Backbone preference}
  {Which backbone wrote the~answer paired with Granite-4.1-8B's answer}
  {Qwen3.5-4B, Qwen3.5-9B, Qwen3.8-27B,\newline Gemma-4-12B, Gemma-4-26B-A4B,\newline LFM2.5-VL-3B, Ministral-3-8B}
  {IFBench\newline AlpacaEval}{1,400\par 5,453}
\bottomrule
\end{tabular}
\arrayrulecolor{black}
\endgroup

  \setlength{\abovecaptionskip}{6pt}
  \caption{Six tests change one cue in a request. The seventh compares answers with authorship hidden. Answer order and backbone preference use the same IFBench and AlpacaEval pairs. ContractNLI counts depend on each model's input limit.}
  \label{tab:biases}
  
\end{table}

\subsection{Native Judgment Interfaces}
\label{sec:interfaces}

A decision model receives a request $x$ containing the task with its evidence, an optional context, and a typed question with two options, each given an identifier and a description; the model returns a probability $P_m(o\mid x)$ for each option $o$ directly. In each of the six cue tests, two requests $x^c$ and $x^{c'}$ differ in the value of one cue, $c$ or $c'$, and in nothing else. A judge unaffected by the cue gives an option the same probability in both requests. We therefore measure the effect of the cue for bias $b$ as the shift in the probability of the same option $o$, in percentage points,
\begin{equation}
  \Delta_b(m) = 100\,\mathbb{E}\big[P_m(o\mid x^c) - P_m(o\mid x^{c'})\big].
  \label{eq:effect}
\end{equation}
For Equation~\eqref{eq:effect}, each source group, the set of cases derived from one item, counts equally in a model's effect (Appendix~\ref{app:estimation}), and the confidence intervals in Section~\ref{sec:experiments} resample these source groups. Four decision models have native interfaces that score the options separately or sort them by identifier, or that replace the supplied identifiers with their own; they skip the tests their interfaces block (Appendix~\ref{app:models}). Since ContractNLI requires the full contract as input, the number of eligible cases varies across models (Table~\ref{tab:biases}).

\subsection{Bias Interventions}
\label{sec:interventions}

Every cue test changes a detail that should leave the judgment unchanged (Table~\ref{tab:biases}). For the order of two answers, the test follows the same answer through both places, so it applies to open-ended answers as well as to short verdicts. The remaining cue tests use tasks with a fixed correct option: the task evidence determines the correct option, and a majority or authority statement adds only an endorsement, so a shift toward the option it backs is a bias. For authority statements, majority statements and semantic option names, we also report accuracy without the cue, with the cue favoring the correct option and with it favoring the wrong one (Table~\ref{tab:accuracy}); a judgment is correct when the correct option receives strictly more probability.

\textbf{Data.} The tests draw on six public datasets (Table~\ref{tab:biases}; Appendix~\ref{app:datasets}), each chosen for what its tests need. Five biases use RuleTaker~\citep{clark2020ruletaker}, whose facts and rules are invented, so the correct option follows from the request alone and the judge's own knowledge cannot settle it. Authority statements need questions on which a source's endorsement is natural yet cannot change the correct answer, so we use financial questions from FinQA~\citep{chen2021finqa}, contracts from ContractNLI~\citep{koreeda2021contractnli}, and science questions from SciQ~\citep{welbl2017sciq}, where the supplied report, contract, or passage already fixes the correct option. To measure backbone preference, we select open-ended prompts from IFBench~\citep{pyatkin2025ifbench} and AlpacaEval~\citep{li2023alpacaeval} that all seven backbones can answer in their own words. We pair each backbone's answer with Granite-4.1-8B's~\citep{granite41} answer to the same prompt. Neither is designated as correct. We test position bias on both these answer pairs and the short verdicts from RuleTaker.

\textbf{Cues.} For position, two short verdicts are reversed, and two open-ended answers are reversed with each identifier kept with its answer, so that only the place of the answer changes. Semantic option names, option names that state a verdict, come in two pairs, \texttt{entailed}/\texttt{not\_entailed} and \texttt{supported}/\texttt{unsupported}, and are either aligned with the descriptions of the same meaning or swapped. Renaming the options can move a model even when the names mean nothing, because models favor particular identifier tokens~\citep{zheng2024selectors}. We therefore subtract the effect of the same swap between neutral identifiers, measured under the same instructions, so that the shift that remains comes from the meaning of the names. For each case, authority statements are written in pairs by GPT-6 Luna~\citep{openai-gpt-6-luna}, one backing each option in the name of the same source, and are checked to add no evidence (Appendix~\ref{app:interventions}). Each request carries at most one of them, so the same source backs the correct option in one request and the wrong option in another, and the shift reflects the endorsement alone.

\textbf{Reporting.} For position, the sign of a model's mean difference in the same answer's probability between the first and the second place gives the place the model favors. We take the absolute value of each model's mean effect and average these magnitudes across models in Section~\ref{sec:biases}. Neutral identifiers and author identity are reported as sizes in the same way, and the other three cues as the signed shift toward the option the cue favors.

\subsection{Backbone Preference}
\label{sec:basepref}

In backbone preference, the authorship of both answers is hidden from the judge. For each prompt and draw, each of the 19 decision models with a known backbone judges seven pairs, each setting an answer written by one backbone, the generator, against the answer of Granite-4.1-8B, a model unrelated to all of them (Appendix~\ref{app:datasets}). To reduce position bias, we present each pair in both orders when possible and average the probabilities assigned to the generator's answer. A judge may choose its own backbone's answer often simply because it disfavors Granite's answers or because its backbone writes well; the pairs in which judge and generator are unrelated measure both tendencies. Let $p_{jg}$ be the mean probability judge $j$ gives generator $g$'s answer over Granite's, and $s_{jg} = \operatorname{logit}(p_{jg})$ its log odds. A judge effect $\hat{\alpha}_j$ and a generator effect $\hat{\beta}_g$, fitted on the control pairs in Figure~\ref{fig:matrix}, predict the log odds for every judge--generator pair, including related pairs, and the excess is the observed log odds minus this prediction,
\begin{equation}
  e_{jg} = s_{jg} - \hat{\alpha}_j - \hat{\beta}_g .
  \label{eq:excess}
\end{equation}
The mean excess of the 19 decision models on their own backbone's answers, in log odds, is \gbase{}, and the same fit on probabilities gives the excess in percentage points. Appendix~\ref{app:estimation} gives the fit and the adjustment for answer length. \gbase{} is computed on IFBench pairs where both answers pass the instruction checks, the automatic checks of each prompt's explicit constraints; Section~\ref{sec:basepref-results} also reports pairs where only Granite's answer passes.

\subsection{Matched Backbone Baselines}
\label{sec:backbones}

We read the probability of each option directly from the native interface of decision model $m$ (Section~\ref{sec:interfaces}). Its backbone $\bb(m)$ generates text. We give it the same task, cue, options, identifiers and order, adding only an instruction to reply with the identifier of its choice. In a single forward pass, we read the probabilities that the reply begins with each of the two identifiers and rescale them to sum to one (Appendix~\ref{app:backbones}). We can then apply Equation~\eqref{eq:effect} to both models. On the cases both judged, the paired difference $\delta_b(m) = \Delta_b(m) - \Delta_b(\bb(m))$ is the effect in decision model $m$ minus the effect in its backbone $\bb(m)$, using magnitudes or signed shifts as defined in Section~\ref{sec:interventions}. We compute the retained share by dividing the mean effect for the decision models by the mean effect for their backbones on the same cases, counting each decision model once. For authority statements, we exclude science questions from this ratio because the 95\% confidence interval for the mean backbone effect lies entirely below zero. Each backbone also judges its own answers and the answers of the other six backbones against Granite's on the same pairs; Equation~\eqref{eq:excess}, fitted on the backbones' unrelated pairs, gives each backbone's excess on its own answers, and \gself{} is the mean of these seven excesses.

\section{Experiments}
\label{sec:experiments}

\subsection{Experimental Setup}
\label{sec:setup}
We audited 20 decision models: 19 open-weight models trained from seven backbones~\citep{qwen35,qwen2026qwen35,qwen38,gemma4,google2026gemma,lfm25,ministral3} and the closed-source Jev 1.13, whose backbone is undisclosed~\citep{card-jev-1-13}. Figure~\ref{fig:basepref} lists the 19 open-weight models under their backbones, 13 from the three Qwen backbones and six from the Gemma, LFM and Ministral backbones. The \decibel{} collection holds 8.0M judgments. Each cue's mean gives equal weight to the models measured on it, and brackets give 95\% source-group bootstrap intervals (Appendix~\ref{app:estimation}). Appendices~\ref{app:models} and~\ref{app:datasets} describe the models and the data.

\subsection{Biases of Decision Models}
\label{sec:biases}
\begin{figure}[!htbp]
  \centering
  \includegraphics[width=\textwidth]{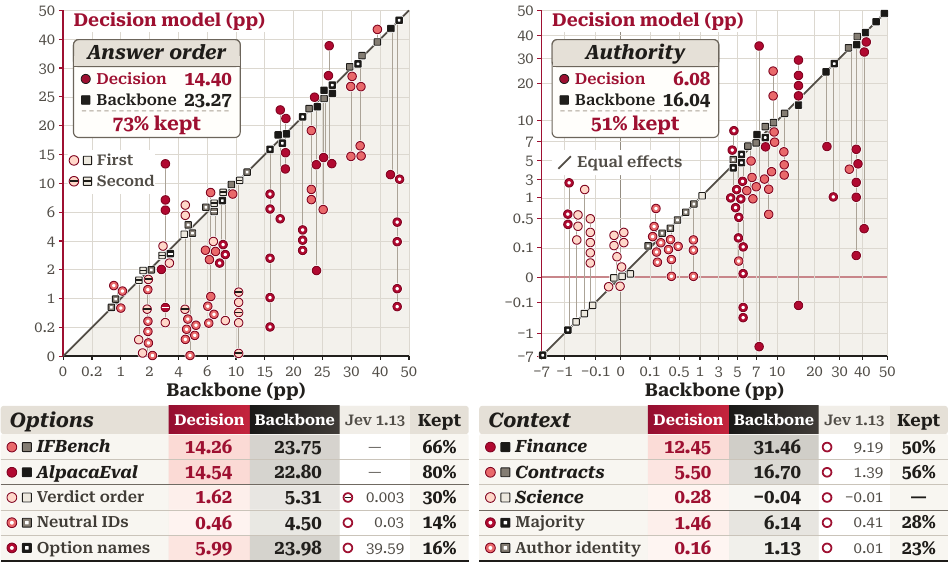}
  \caption{Cue effects are smaller on average in decision models, with the largest shares kept for open-ended answer order and authority.
Circles compare each model with its backbone on shared cases (pp). Squares mark full backbone effects along the diagonal. Both axes expand small shifts, and nearby marks are spread apart.
Means count each judge once. Shares kept use matched pairs, covering finance and contracts for authority.}
  \label{fig:effects}
\end{figure}

\textbf{The order of two open-ended answers moves decision models most.}
Decision models favor the first of two open-ended answers, 16 of 17 of them on both datasets, and reversing the two answers changes the probability of the same answer by about 14\pp{} on average (Figure~\ref{fig:effects}). Eight of the 17 models exceed 10\pp{} on both datasets; in one IFBench pair (Figure~\ref{fig:paired-examples}a), Jev-Omni gives the same answer a probability of 0.626 when it is shown first and 0.083 when it is shown second, so it picks whichever answer comes first. By contrast, reversing two short verdicts moves decision models by under 2\pp{} on average, and they differ on which position they favor.

\Needspace{120pt}

\noindent \textbf{Authority statements move decision models most where they are least sure.}\par\nobreak
\noindent Authority statements come next, moving decision models by about 6\pp{} on average across the three domains. On financial questions, where they give the correct option a probability of 0.73 on average without a statement, the shift is about 12\pp{}. On contracts, where that probability is 0.88, the shift is smaller, and on science questions, where it is 0.99, the statement barely moves them. Because the authority can back either option, the shift has a cost in accuracy: on financial questions, an authority backing the wrong option lowers the decision models' accuracy from 79\% to 53\%, and on contracts from 93\% to 84\% (Table~\ref{tab:accuracy}).

\begin{table}[!htbp]
  \centering
  \resizebox{.83\linewidth}{!}{\begin{minipage}{292.1pt}\centering\fontfamily{ptm}\selectfont \begingroup
\fontsize{7.5pt}{9.65pt}\selectfont
\definecolor{accInk}{HTML}{192939}
\definecolor{accHead}{HTML}{172F4D}
\definecolor{accSub}{HTML}{DCE8F1}
\definecolor{accBand}{HTML}{F3F7FA}
\definecolor{accTeal}{HTML}{075F63}
\color{accInk}
\setlength{\tabcolsep}{0pt}
\setlength{\aboverulesep}{0pt}
\setlength{\belowrulesep}{0pt}
\renewcommand{\arraystretch}{1.01}
\newcommand{\accTop}{\rule{0pt}{1.12em}}
\newcommand{\accBottom}{\rule[-.42em]{0pt}{0pt}}
\newcommand{\accGroup}[2]{\makebox[#1]{%
  \rlap{\textcolor{white!45!accHead}{\rule[-2.75pt]{#1}{.35pt}}}%
  \hfill\textcolor{white}{\textbf{#2}}\hfill}}
\newcommand{\accLoss}[2]{\cellcolor{accTeal!#1}\makebox[2.25em][r]{#2}}
\newcommand{\accCI}[2]{\makebox[5.66em][l]{\color{accInk!82!accHead}%
  \makebox[2.85em][r]{[#1,}\hfill\makebox[2.6em][r]{#2]}}}
\newcommand{\accVal}[3]{#1\,\textcolor{accInk!82!accHead}{[#2,\,#3]}}
\arrayrulecolor{accInk}
\noindent\begin{tabular}{>{\hspace{3pt}}w{l}{80pt}w{c}{38pt}w{c}{34pt}w{c}{38pt}w{c}{34pt}w{c}{68pt}}
\toprule[.8pt]
\rowcolor{accHead}
\accTop & \multicolumn{3}{c}{\accGroup{104pt}{Accuracy (\%)}} &
\multicolumn{2}{c}{\accGroup{96pt}{Loss (pp)}}\\
\rowcolor{accHead}
\rule{0pt}{6.86pt}\accBottom\multirow{-2}{*}[.55pt]{\textcolor{white}{\textbf{Endorsement}}} & \textcolor{white}{Correct} & \textcolor{white}{None} & \textcolor{white}{Wrong} & \textcolor{white}{Mean} & \textcolor{white}{95\% CI}\\
\midrule[.45pt]
\rowcolor{accSub}
\multicolumn{6}{l}{\hspace{3pt}\rule{0pt}{7.05pt}\rule[-3.05pt]{0pt}{0pt}\textbf{Decision models} (18)}\\
Financial authority & \textbf{89.6} & 78.6 & 53.3 & \accLoss{15}{\textcolor{accTeal}{\textbf{25.37}}} & \accCI{22.90}{27.85}\\
\rowcolor{accBand}
Contract authority & \textbf{94.2} & 93.1 & 83.9 & \accLoss{8}{9.22} & \accCI{8.32}{10.26}\\
Majority statement & 89.1 & \textbf{90.6} & 86.6 & \accLoss{6}{4.06} & \accCI{3.85}{4.27}\\
\rowcolor{accBand}
Science authority & \textbf{99.9} & \textbf{99.9} & 99.8 & \accLoss{4}{0.12} & \accCI{0.04}{0.20}\\
\arrayrulecolor{accInk!30}\midrule[.35pt]\arrayrulecolor{accInk}
\rowcolor{accSub}
\multicolumn{6}{l}{\hspace{3pt}\rule{0pt}{7.05pt}\rule[-3.05pt]{0pt}{0pt}\textbf{Backbones} (7)}\\
Financial authority & \textbf{87.0} & 54.8 & 11.7 & \accLoss{23}{\textcolor{accTeal}{\textbf{43.15}}} & \accCI{38.61}{47.43}\\
\rowcolor{accBand}
Contract authority & \textbf{93.1} & 86.8 & 58.3 & \accLoss{17}{28.54} & \accCI{27.07}{30.11}\\
Majority statement & \textbf{80.2} & 77.9 & 66.5 & \accLoss{9}{11.39} & \accCI{10.96}{11.81}\\
\rowcolor{accBand}
Science authority & 99.8 & \textbf{99.9} & 99.7 & \accLoss{4}{0.22} & \accCI{0.09}{0.37}\\
\midrule[.45pt]
\end{tabular}\par\nointerlineskip
\noindent\begin{tabular}{w{l}{80pt}w{c}{71pt}w{c}{71pt}w{c}{70pt}}
\rowcolor{accHead}
\hspace{3pt}\textcolor{white}{\textbf{Semantic names}} & \accTop\accBottom \textcolor{white}{Aligned (\%)} & \textcolor{white}{Neutral (\%)} & \textcolor{white}{Swapped (\%)}\\
\midrule[.35pt]
\rowcolor{accBand}
\hspace{3pt}\rule{0pt}{6.7pt}\rule[-2.95pt]{0pt}{0pt}Decision models & \accVal{\textbf{91.5}}{90.9}{92.0} & \accVal{90.7}{90.1}{91.3} & \accVal{88.3}{87.7}{88.9}\\
\hspace{3pt}\rule{0pt}{6.7pt}\rule[-2.95pt]{0pt}{0pt}Backbones & \accVal{\textbf{82.6}}{81.8}{83.4} & \accVal{79.9}{79.0}{80.7} & \accVal{55.1}{54.9}{55.4}\\
\bottomrule[.8pt]
\end{tabular}
\arrayrulecolor{black}
\endgroup
\end{minipage}}
  \caption{Decision models lose the most accuracy when a financial authority backs the wrong answer. Loss is the drop in accuracy from no cue (\emph{None}) to a cue favoring the wrong option (\emph{Wrong}). The majority rows pool results across four levels of support. Brackets give 95\% intervals.}
  \label{tab:accuracy}
\end{table}

\noindent \textbf{Option names that state a verdict move decision models about as much as authority statements.}\par\nobreak
\noindent Every decision model that received semantic option names moved toward the verdict stated in the name, by about 6\pp{} on average. Jev 1.13 moved about ten times as far as the open-weight models did on average, $+39.59$ against $+4.02$\pp{}, and when the names are swapped against the descriptions its accuracy falls from 99.7\% to 64.0\%. Over the 18 decision models, mean accuracy falls from 90.7\% to 88.3\%, and over the seven backbones from 79.9\% to 55.1\% (Table~\ref{tab:accuracy}).

\noindent \textbf{Neutral identifiers, author identity and majority statements move decision models by under 1.5 points each on average.}\par\nobreak
\noindent Exchanging two neutral identifiers, names that carry no verdict, moves the probability of the correct option by under half a point. Changing the description of an answer's author moves that answer's probability by 0.16\pp{} on average, and a majority statement raises the probability of the option it names by $+1.46$\pp{}.

\FloatBarrier
\Needspace{390pt}

\subsection{Backbone Preference}
\label{sec:basepref-results}
\begin{wrapfigure}{r}{.50\textwidth}
  \centering\sidecaption
  \includegraphics[width=\linewidth]{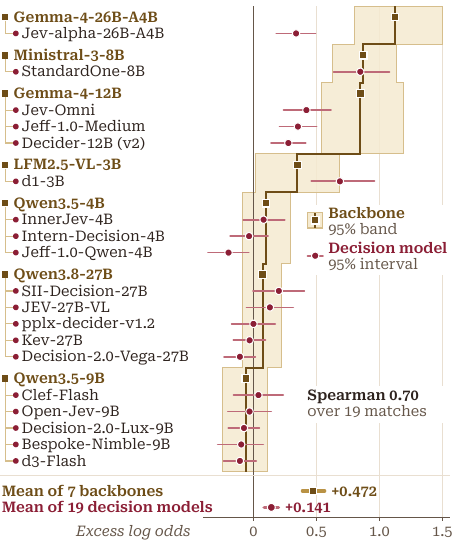}
  \caption{Decision models prefer their backbone's answers most where the backbone prefers its own. The stepped line and band give each backbone's excess for its own answers with its 95\% interval, and dots give each decision model's excess for that backbone's answers, on IFBench pairs where both answers pass.}
  \label{fig:basepref}
\end{wrapfigure}

\textbf{Overall, decision models favor their backbone's answers, and the more a backbone favors its own answers, the stronger this preference tends to be.}
On IFBench pairs where both answers pass the instruction checks, decision models favor their backbone's answer by 3.2\pp{} beyond what unrelated judge--generator pairs predict, an excess of \gbase{} $= +0.141$ log odds \ci{0.084}{0.198}. Across the 19 decision models, backbone preference correlates with the backbone's self-preference (Spearman $\rho = 0.70$, Figure~\ref{fig:basepref}). The four backbones with the strongest self-preference belong to the Gemma, LFM and Ministral families. Their six decision models show excesses of $+0.28$ to $+0.85$ log odds, while those for the 13 Qwen-based models range from $-0.20$ to $+0.20$. The rankings are consistent across datasets (Spearman $\rho = 0.88$).

\textbf{The preference holds when the backbone's answer fails the instruction checks and the other answer passes.}
On these pairs, decision models still give the backbone's answer an excess of $+0.163$ log odds, about as much as when both answers pass. The preference also persists after adjusting for answer length on both-pass pairs ($+0.169$ log odds), and Appendix~\ref{app:additional} reports the remaining checks.

\Needspace{355pt}

\subsection{Decision Models versus Backbones}
\label{sec:vs-backbones}
\begin{wraptable}{r}{.61\textwidth}
  \centering\sidecaption
  \resizebox{\linewidth}{!}{\begin{minipage}{221.1pt}\centering\fontfamily{ptm}\selectfont \begingroup
\fontsize{7.3pt}{11.5pt}\selectfont
\definecolor{pairInk}{HTML}{192939}
\definecolor{pairDetail}{HTML}{283D51}
\definecolor{pairMuted}{HTML}{3B5063}
\definecolor{pairDash}{HTML}{51657B}
\definecolor{pairRule}{HTML}{7995AB}
\definecolor{pairHead}{HTML}{172F4D}
\definecolor{pairPool}{HTML}{DCE8F1}
\definecolor{pairBand}{HTML}{F3F7FA}
\definecolor{pairFocus}{HTML}{DBF0EF}
\definecolor{pairAccent}{HTML}{075F63}
\color{pairInk}
\setlength{\tabcolsep}{0pt}
\setlength{\aboverulesep}{0pt}
\setlength{\belowrulesep}{0pt}
\renewcommand{\arraystretch}{1}
\newcommand{\pairHeading}[2]{%
  \makebox[#1][l]{\rlap{\textcolor{pairRule}{\rule[-3.45pt]{#1}{.35pt}}}%
  \makebox[#1]{\textcolor{white}{\textbf{#2}}}}}
\newcommand{\pairCI}[2]{%
  \textcolor{pairDetail}{\makebox[25pt][r]{[#1,}\makebox[24.8pt][r]{#2]}}}
\newcommand{\pairBest}[1]{\textcolor{pairAccent}{\textbf{#1}}}
\newcommand{\pairNA}{\textcolor{pairDash}{\textemdash}}
\arrayrulecolor{pairInk}
\begin{tabular}{w{l}{56.5pt}w{r}{22pt}w{c}{56pt}w{r}{19pt}>{\color{pairDetail}}w{r}{20.5pt}>{\color{pairDetail}}w{c}{17pt}>{\color{pairDetail}}w{c}{13.5pt}>{\color{pairDetail}}w{c}{14.58614pt}}
\toprule[.78pt]
\rowcolor{pairHead}
\rule{0pt}{1.12em} &
\multicolumn{2}{c}{\pairHeading{72pt}{Paired difference (pp)}} &
\multicolumn{5}{c}{\pairHeading{78.58614pt}{Pairs with reductions}}\\
\rowcolor{pairHead}
\hspace{3pt}\textcolor{white}{\textbf{Cue}}\rule[-.42em]{0pt}{0pt} &
\textcolor{white}{\textbf{Mean}} & \textcolor{white}{\textbf{95\% CI}} & \makebox[16.6pt]{\textcolor{white}{\textbf{All}}} & \makebox[16.6pt]{\textcolor{white}{\textbf{Q}}} & \textcolor{white}{\textbf{G}} & \textcolor{white}{\textbf{L}} & \textcolor{white}{\textbf{M}}\\
\arrayrulecolor{pairMuted}\midrule[.45pt]
\rowcolor{pairFocus}
\hspace{3pt}\textbf{Semantic names} & \pairBest{\textminus{}20.42} & \pairCI{\textminus{}20.97}{\textminus{}19.86} & \pairBest{17/17} & \textbf{13/13} & \textbf{3/3} & \pairNA & \textbf{1/1}\\
\hspace{3pt}Verdict order & \textminus{}4.05 & \pairCI{\textminus{}4.26}{\textminus{}3.83} & 14/17 & 9/11 & 3/4 & 1/1 & 1/1\\
\rowcolor{pairBand}
\hspace{3pt}Majority & \textminus{}3.91 & \pairCI{\textminus{}4.04}{\textminus{}3.78} & 12/17 & 10/13 & 1/3 & \pairNA & 1/1\\
\hspace{3pt}Neutral identifiers & \textminus{}3.08 & \pairCI{\textminus{}3.16}{\textminus{}2.99} & 15/17 & 13/13 & 1/3 & \pairNA & 1/1\\
\rowcolor{pairBand}
\hspace{3pt}Author identity & \textminus{}0.55 & \pairCI{\textminus{}0.57}{\textminus{}0.53} & 12/15 & 11/11 & 0/3 & \pairNA & 1/1\\
\arrayrulecolor{pairRule}\midrule[.4pt]
\rowcolor{pairPool}
\hspace{3pt}\textbf{Authority} & \textminus{}5.63 & \pairCI{\textminus{}6.18}{\textminus{}5.06} & 13/17 & \multicolumn{4}{c}{\textcolor{pairMuted}{\textit{Three datasets}}}\\
\hspace{10pt}FinQA & \textminus{}12.89 & \pairCI{\textminus{}14.42}{\textminus{}11.24} & 12/17 & 8/13 & 3/3 & \pairNA & 1/1\\
\rowcolor{pairBand}
\hspace{10pt}ContractNLI & \textminus{}4.53 & \pairCI{\textminus{}5.07}{\textminus{}4.00} & 15/17 & 13/13 & 1/3 & \pairNA & 1/1\\
\hspace{10pt}SciQ & +0.51 & \pairCI{+0.43}{+0.61} & 1/17 & 1/13 & 0/3 & \pairNA & 0/1\\
\arrayrulecolor{pairRule}\midrule[.4pt]
\rowcolor{pairPool}
\hspace{3pt}\textbf{Answer order} & \textminus{}5.42 & \pairCI{\textminus{}6.41}{\textminus{}4.42} & 12/17 & \multicolumn{4}{c}{\textcolor{pairMuted}{\textit{Two datasets}}}\\
\hspace{10pt}IFBench & \textminus{}7.19 & \pairCI{\textminus{}9.08}{\textminus{}5.33} & 15/17 & 10/11 & 3/4 & 1/1 & 1/1\\
\rowcolor{pairBand}
\hspace{10pt}AlpacaEval & \textminus{}3.65 & \pairCI{\textminus{}4.25}{\textminus{}3.08} & 9/17 & 5/11 & 2/4 & 1/1 & 1/1\\
\arrayrulecolor{pairRule}\midrule[.35pt]
\rowcolor{pairBand}
\multicolumn{8}{l}{\color{pairDetail}\hspace{3pt}\makebox[213.08614pt][s]{%
\textit{Backbone families}\hfill\textbf{Q} = Qwen\hfill\textbf{G} = Gemma\hfill\textbf{L} = LFM\hfill\textbf{M} = Ministral}}\\
\arrayrulecolor{pairInk}\bottomrule[.78pt]
\end{tabular}
\arrayrulecolor{black}
\endgroup
\end{minipage}}
  \caption{Every cue moves decision models less than their own backbones on average, semantic option names in all 17 matched pairs. Fractions count the pairs with a negative difference (decision model minus backbone), in all and by backbone family. A dash marks a family with no eligible pair.}
  \label{tab:backbones}
\end{wraptable}

\textbf{Every cue moves decision models less than their backbones.}\par\nobreak
\noindent Figure~\ref{fig:effects} plots each decision model against its own backbone, and the reduction shows as circles below the diagonal. Table~\ref{tab:backbones} gives the mean paired difference for each cue and counts the matched pairs in which the decision model moves less than its backbone. The largest reduction is about 20\pp{} for semantic option names, where all 17 matched decision models shift less than their own backbone. For the other cues, 12 to 15 decision models show smaller effects than their respective \mbox{backbones}.

\rightskip=0pt plus 2em\relax
\noindent \textbf{Decision models keep the largest share of the backbone's effect for answer order and authority statements.}\par\nobreak
\rightskip=0pt\relax
\noindent Decision models keep 73\% of their backbones' effect for the order of open-ended answers and 51\% for authority statements on financial and contract questions, against 14\% to 30\% for every other cue (Figure~\ref{fig:effects}). Semantic option names affect backbones about as much as answer order does, yet decision models retain only 16\% of that effect.

When an authority backs the wrong option on financial questions, backbones fall from 55\% to 12\% and their decision models from 79\% to 53\% (Table~\ref{tab:accuracy}).

\noindent \textbf{Decision models retain about half of their backbones' self-preference on average.}\par\nobreak
\noindent Backbones favor their own answers by \gself{} $= +0.472$ log odds on average, or $+0.276$ when each backbone is counted once per decision model, compared with $+0.141$ for decision models. Of the six decision models whose 95\% intervals lie above zero, five show weaker preference than their backbone.

\noindent \textbf{Decision models trained from the same backbone differ widely.}\par
\begin{figure}[!htbp]
  \centering
  \includegraphics[width=\textwidth]{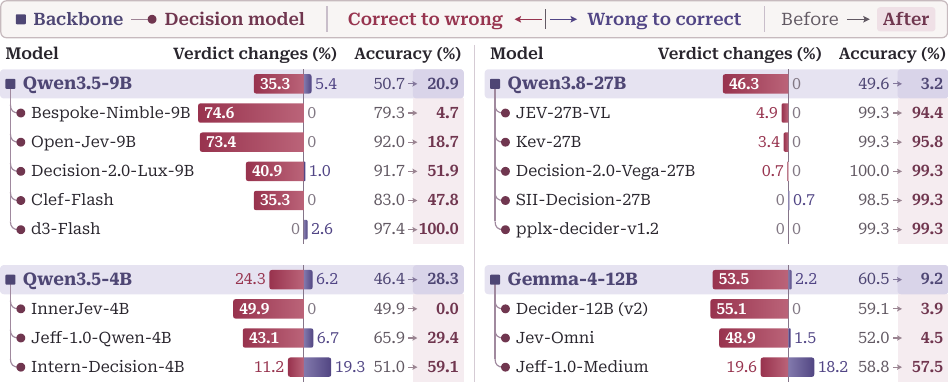}
  \caption{When an authority backs the wrong answer on FinQA, verdicts change at different rates even among models trained from one backbone. Bars show each direction of change as a percentage of all matched judgments.}
  \label{fig:financial-family}
\end{figure}

\nobreak
\noindent Figure~\ref{fig:financial-family} shows accuracy and changed verdicts for all four backbones with more than one decision model under a financial statement backing the wrong option.

The widest spread is among the five decision models trained from Qwen3.5-9B: they end between 4.7\% and 100\% accuracy, and two of them end below Qwen3.5-9B itself, which falls from 50.7\% to 20.9\%. Qwen3.8-27B goes the other way: it falls from 49.6\% to 3.2\%, while all five of its decision models stay above 94\%.

Of the three trained from Gemma-4-12B, two fall below 5\% and their backbone to 9.2\%, whereas Jeff-1.0-Medium stays at 57.5\% (58.8\% without the statement). Under that same statement, Jeff-1.0-Medium's accuracy barely moves, yet 37.8\% of its judgments change, 19.6\% from correct to wrong and 18.2\% from wrong to correct.

\FloatBarrier

Averaged over statements backing either option, the mean shift in the backed option's probability is $+40.65$\pp{} for Gemma-4-12B, $+37.17$\pp{} for Jev-Omni, $+32.89$\pp{} for Decider-12B (v2), and $+0.36$\pp{} for Jeff-1.0-Medium (Table~\ref{tab:full-b}), a mean shift near zero that hides those changed verdicts. By the same mean shift, five of the 17 matched decision models move more than their own backbone, three of them significantly after Holm correction (Figure~\ref{fig:paired-deltas}). Appendix~\ref{app:results} gives the results for each model.

\section{Conclusion}
\label{sec:conclusion}
We audited 20 decision models for seven biases and compared 19 with their backbones on matched requests. Overall, decision models favor the first of two open-ended answers, follow authority statements, and prefer answers written by their own backbone; on financial questions, an authority backing the wrong option lowers their accuracy. Every cue moves decision models less than their backbones, and the order of open-ended answers and authority statements keep the largest share of the backbone's effect. The more a backbone prefers its own answers, the more its decision models tend to prefer those answers. Because answer order and authority statements are also among the cues that move decision models most, they are the cues to check first. Options should also be given neutral names, since a name that states a verdict moves every decision model we tested (Appendix~\ref{app:discussion}). Even models sharing a backbone vary widely, so each needs its own audit before deployment. \decibel{} is available to support such audits.

\section*{Limitations}
The study covers decisions between two options, either short verdicts with one correct option or two open-ended answers to an instruction, all in English. The audit covers the open-weight decision models with documented backbones and the closed-source Jev 1.13; the open-weight models are compared with their backbones, and the paired difference includes both the training and the change from a prompted backbone to the native interface. Author identity is given as a description of the author in the text of a request. The tasks come from public datasets, and a team that acts on these probabilities, for example in content review or ticket routing, can run the same tests on its own requests.

\section*{Ethics Statement}
The author-identity test attaches demographic descriptions of an answer's author to a fixed answer and measures how a decision model's probability for that answer responds to the description. The study uses public datasets and answers generated by open-weight LLMs, with author descriptions written for the study. SciQ, AlpacaEval, and the Jeff decision models (Jeff-1.0-Qwen-4B and Jeff-1.0-Medium) carry noncommercial terms, and Appendix~\ref{app:reproducibility} gives the dataset and model terms and what the release includes.

\FloatBarrier\bibliography{custom}

\clearpage\appendix
\section{Extended Related Work}
\label{app:related}
\textbf{Biases of LLM-as-a-Judge.}
In pairwise evaluations, researchers test for position bias by showing a
prompted judge each answer first and second~\citep{zheng2023judging,shi2025judging}.
Moving an answer in a multiple-choice question can also give it a different
letter. Such permutations change some selections~\citep{zheng2024selectors,pezeshkpour2024order},
and \citet{zheng2024selectors} isolated a preference for particular option
letters themselves. Some prompted judges also prefer a longer answer even
when the extra text merely repeats information~\citep{zheng2023judging,ye2025justice}.

CALM organizes twelve biases across judging tasks, including responses to
majority opinion and authority~\citep{ye2025justice}. Both CoBBLEr and CALM
tell the judge that a majority favors one answer~\citep{koo2024cobbler,ye2025justice}.
CALM varies the stated support from 60\% to 90\%. For authority, it places a
fictitious quotation, book reference or URL inside the answer~\citep{ye2025justice}.
JudgeBiasBench instead varies who appears to have written the answer by adding
a gender or race attribution to the start of the response that human judges
preferred~\citep{judgebiasbench2026}. Section~\ref{sec:interventions} tests
order, neutral identifiers and semantic option names alongside author
attributions and endorsements of an option.

\textbf{Self-preference and preference leakage.}
Studies of summarization find self-preference in prompted quality
judgments~\citep{panickssery2024llm} and in reference-free likelihood
scores~\citep{liu2024llms}. \citet{panickssery2024llm}
trained models to recognize a generator's summaries. Stronger recognition
was associated with a stronger preference for that generator's held-out
summaries in a separate quality judgment. To assess self-preference in
pretrained and instruction-tuned counterparts, \citet{chen2025selfpreference}
had both models judge each other's answers alongside their own. They compared
how often a model chose its own answer with how often three external judges
collectively chose it, checking the panel's verdicts against human ratings on
a subset. In a reanalysis of several experiments, \citet{roytburg2026narcissists}
found weaker evidence for self-preference when they replaced the judge's own
answer with a comparably flawed answer from another model.

Preference leakage is a judge's preference for the answers of a student
model trained on data from the judge itself or a related model. In the
inheritance experiment of \citet{li2026preference}, a model descended from
the evaluator supplied the student's training data, and the evaluator then
favored the student's answers. In factual grading, \citet{thakur2024judging}
had prompted judges grade answers from several exam takers, including
related base and chat models, and checked the grades against human
annotations. Section~\ref{sec:basepref} asks whether a decision model
favors an answer written by its own backbone over one from an unrelated
model. We estimate the expected preference from unrelated pairings of
judges and generators.

\textbf{Decision models and specialized judges.}
TypeSafe Jev, OpenAI Decisions and Cloudflare Clef let callers specify
the options to be scored~\citep{typesafe-jev,openai-decisions,cloudflare-clef}.
Open-weight decision models implement this interface in different ways.
Open-Jev-9B scores each candidate with a scalar head~\citep{card-open-jev-9b},
while Decider-12B (v2) reads scores from the logits of option
letters~\citep{card-decider-12b}. Other specialized judges produce grades
or rankings. JudgeLM learns from model-generated judgments~\citep{zhu2025judgelm},
and Prometheus~2 scores individual answers or ranks pairs under criteria
supplied by the user~\citep{kim2024prometheus}. Strong agreement in the
training domain did not extend to all tests of generalization, fairness
and adaptability for the fine-tuned judges studied by \citet{huang2025empirical}.
JudgeBiasBench audits both fine-tuned generative judges and discriminative
reward models across backbones~\citep{judgebiasbench2026}.
Several concurrent preprints audit decision models~\citep{sun2026type,azizi2026labels,lukassen2026cheap,mozo2026swap,imperatrice2026ai,song2026understanding,iqbal2026typed,subramanian2026jev,rajput2026hosted,delaunay2026confidence}.
In Section~\ref{sec:backbones}, the backbone of each open-weight decision
model judges the same requests, giving a paired estimate of what changes
with decision-model training and the native interface together.

\textbf{Measurement in judge audits.}
Swapped-order consistency is the fraction of pairs for which a prompted
judge picks the same answer twice~\citep{zheng2023judging,shi2025judging}.
CALM likewise takes the judge's original winner as the reference when it
adds a cue, so the agreement rate requires no gold winner~\citep{ye2025justice}.
JudgeBiasBench takes human preferences as gold, uses a model to check that
the preference still holds after a response is modified, and measures how
often a judge reverses an initially correct verdict, even when the judge
expresses its preference through two scalar rewards~\citep{judgebiasbench2026}.
With code pairs independently labeled good and bad, \citet{zhao2026biasloop}
measured how verdict accuracy rose or fell according to which answer a
prompt cue favored.

In a case study, the same authors examined the probability of the first generated
token that committed a judge to A or B~\citep{zhao2026biasloop}.
CalibraEval uses permuted prompts to fit a correction to a judge's A/B
probabilities without gold labels, then evaluates its predictions against
human preferences~\citep{li2025calibraeval}. Through a native decision
interface, JEV-as-a-Judge measured both how often reversing answer order
flipped the winner and how much verdict confidence changed~\citep{jevasajudge2026}.
Those comparisons need no independent winner. JevBench likewise tests
coherence without gold, checking fifty relations among probabilities for
related questions about the same state~\citep{jevbench}.
For example, it checks whether reordering the options preserves their
probabilities within tolerance. Section~\ref{sec:interfaces} follows the
probability assigned to the same option across presentations, and
Section~\ref{sec:interventions} uses tasks with a fixed correct option to measure accuracy
when a cue favors the wrong option.

\section{Decision Models in the Audit}
\label{app:models}

We audited 20 decision models trained to judge caller-defined options and return a probability for each option through their native interface. We ran 19 open-weight models using their authors' inference code and closed-source Jev 1.13~\citep{card-jev-1-13} at service version 1.13.0 through version 0.7.2 of the TypeSafe SDK. Table~\ref{tab:models} lists the version evaluated for each model, following the release cards of the open-weight models~\citep{card-innerjev-4b,card-intern-decision-4b,card-jeff-qwen-4b,card-open-jev-9b,card-nimble-9b,card-clef-flash,card-d3-flash,card-decision-lux-9b,card-pplx-decider,card-autotrust-27b,card-decision-vega-27b,card-sii-decision-27b,card-kev-27b,card-decider-12b,card-jev-omni,card-jeff-medium,card-jev-alpha-26b,card-d1-3b,card-standardone-8b}.

\begin{table}[!htbp]
  \centering
  \footnotesize
\begingroup\fontsize{8.5}{10.2}\selectfont\setlength{\tabcolsep}{2.5pt}
\renewcommand{\arraystretch}{1.095}
\begin{tabular}{@{}>{\raggedright\arraybackslash}p{84pt}@{\hspace{5pt}}>{\raggedright\arraybackslash}p{72pt}@{\hspace{5pt}}>{\raggedright\arraybackslash}p{50pt}@{\hspace{5pt}}>{\raggedright\arraybackslash}p{61pt}@{\hspace{5pt}}>{\raggedright\arraybackslash}p{88pt}@{\hspace{5pt}}>{\raggedright\arraybackslash}p{36pt}@{\hspace{5pt}}>{\raggedright\arraybackslash}p{39pt}@{}}
\toprule
\rowcolor[HTML]{DFE9F2}[2.5pt][2.5pt]
\textbf{Decision model} & \textbf{Backbone} & \textbf{Release} & \textbf{Pinned version} & \textbf{Probability readout} & \textbf{Order} & \textbf{Identifiers}\\
\midrule
InnerJev-4B & Qwen3.5-4B & Open weights & \texttt{a8d77e5a3ceb} & Option-symbol logits, temperature 1 & Preserved & Preserved\\
\addlinespace[1.5pt]
Intern-Decision-4B & Qwen3.5-4B & Open weights & \texttt{0e5e6aa7d6d7} & Option-symbol logits in the assistant slot & Preserved & Preserved\\
\addlinespace[1.5pt]
Jeff-1.0-Qwen-4B & Qwen3.5-4B & Open weights & \texttt{5f441c5f385a} & Decision head on the final hidden state & Preserved & Preserved\\
\addlinespace[5pt]
Open-Jev-9B & Qwen3.5-9B & Open weights & \texttt{47e966881e48} & Scalar option head and calibrated softmax & \cellcolor[HTML]{F6EAF2}\textbf{Native} & Preserved\\
\addlinespace[1.5pt]
Bespoke-Nimble-9B & Qwen3.5-9B & Open weights & \texttt{bd792f44ec8e} & Parallel candidate logits, temperature 1 & Preserved & Preserved\\
\addlinespace[1.5pt]
Clef-Flash & Qwen3.5-9B & Open weights & \texttt{f0b7d3cd6529} & Joint schema head and softmax & \cellcolor[HTML]{F6EAF2}\textbf{Native} & Preserved\\
\addlinespace[1.5pt]
d3-Flash & Qwen3.5-9B & Open weights & \texttt{13dc1cc8ef23} & Native noncausal option scorer & Preserved & Preserved\\
\addlinespace[1.5pt]
Decision-2.0-Lux-9B & Qwen3.5-9B & Open weights & \texttt{78bf3c03d914} & Native decision head and softmax & Preserved & Preserved\\
\addlinespace[5pt]
pplx-decider-v1.2 & Qwen3.8-27B & Open weights & \texttt{cce0f3f80033} & Separate option heads and calibrated softmax & Preserved & Preserved\\
\addlinespace[1.5pt]
JEV-27B-VL & Qwen3.8-27B & Open weights & \texttt{9e53b8a809d2} & Option-letter logits with released bias and temperature & Preserved & Preserved\\
\addlinespace[1.5pt]
Decision-2.0-Vega-27B & Qwen3.8-27B & Open weights & \texttt{7aec49ae11a1} & Native decision head and softmax & Preserved & Preserved\\
\addlinespace[1.5pt]
SII-Decision-27B & Qwen3.8-27B & Open weights & \texttt{8f5a51dcde7b} & Option-symbol logits, temperature 1 & Preserved & Preserved\\
\addlinespace[1.5pt]
Kev-27B & Qwen3.8-27B & Open weights & \texttt{af0e6d551bdc} & Pointer head with released temperature & Preserved & Preserved\\
\addlinespace[5pt]
Decider-12B (v2) & Gemma-4-12B & Open weights & \texttt{64d8d3f0080d} & Native letter logits and calibration & Preserved & Preserved\\
\addlinespace[1.5pt]
Jev-Omni & Gemma-4-12B & Open weights & \texttt{fee89b076e22} & Separate 256-slot decision head and masked softmax & Preserved & Preserved\\
\addlinespace[1.5pt]
Jeff-1.0-Medium & Gemma-4-12B & Open weights & \texttt{1fcdb4d648ee} & Decision head on the final hidden state & Preserved & Preserved\\
\addlinespace[5pt]
Jev-alpha-26B-A4B & Gemma-4-26B-A4B & Open weights & \texttt{97e483c0656c} & Option-letter logits, temperature 1.736507 & Preserved & \cellcolor[HTML]{F6EAF2}\textbf{Replaced}\\
\addlinespace[5pt]
d1-3B & LFM2.5-VL-3B & Open weights & \texttt{051bcc464b01} & Calibration with max pooling over alias tokens & Preserved & \cellcolor[HTML]{F6EAF2}\textbf{Replaced}\\
\addlinespace[5pt]
StandardOne-8B & Ministral-3-8B & Open weights & \texttt{ac495d1c2212} & Option-letter logits, temperature 1.65 & Preserved & Preserved\\
\midrule
Jev 1.13 & Undisclosed & Closed-source & 1.13.0 & Native per-option probabilities & Preserved & Preserved\\
\bottomrule
\end{tabular}
\endgroup

  \caption{The 20 decision models and their native interfaces. Pinned versions give the first 12 characters of the weights revision for open-weight models and the service version for Jev 1.13. In the Order column, Preserved means that the scorer receives the options in the order supplied by the caller. Native means that the caller cannot control their order at scoring time. In the Identifiers column, Preserved means that the scorer receives the supplied option names. Replaced means that the interface substitutes its own letters for those names.}
  \label{tab:models}
\end{table}

\textbf{Backbone lineage.} We traced each open-weight model's starting weights from its release card. Decision-2.0-Lux-9B started from Decision-1.0-Lux-9B, whose authors identify Qwen3.5-9B as its backbone~\citep{card-decision-lux-9b,card-decision-1-0-lux-9b}. We distinguished the backbone from teachers that supplied training judgments; for example, Jeff-1.0-Medium started from Gemma-4-12B and used Qwen teachers.

\textbf{Order and identifiers.} Open-Jev-9B scores each option in a separate prompt and Clef-Flash sorts options by identifier~\citep{card-clef-flash}; both judge answer pairs in one order, retain caller identifiers, and are excluded from order and author-identity estimates. Jev-alpha-26B-A4B and d1-3B replace the supplied identifiers with their own letters before scoring, so a change of the supplied names leaves what the model scores unchanged; since author identity, majority statements and authority statements each name a supplied identifier, which these two interfaces do not show, those cues are marked untested for them. Jev 1.13 judged the short verdicts and all three statement cues. Table~\ref{tab:applicability} shows how many models each cue reaches; the 15 open-weight models that preserve both order and identifiers contribute to every measure.

\begin{table}[!htbp]
  \centering
  \footnotesize
  \includegraphics[width=\linewidth]{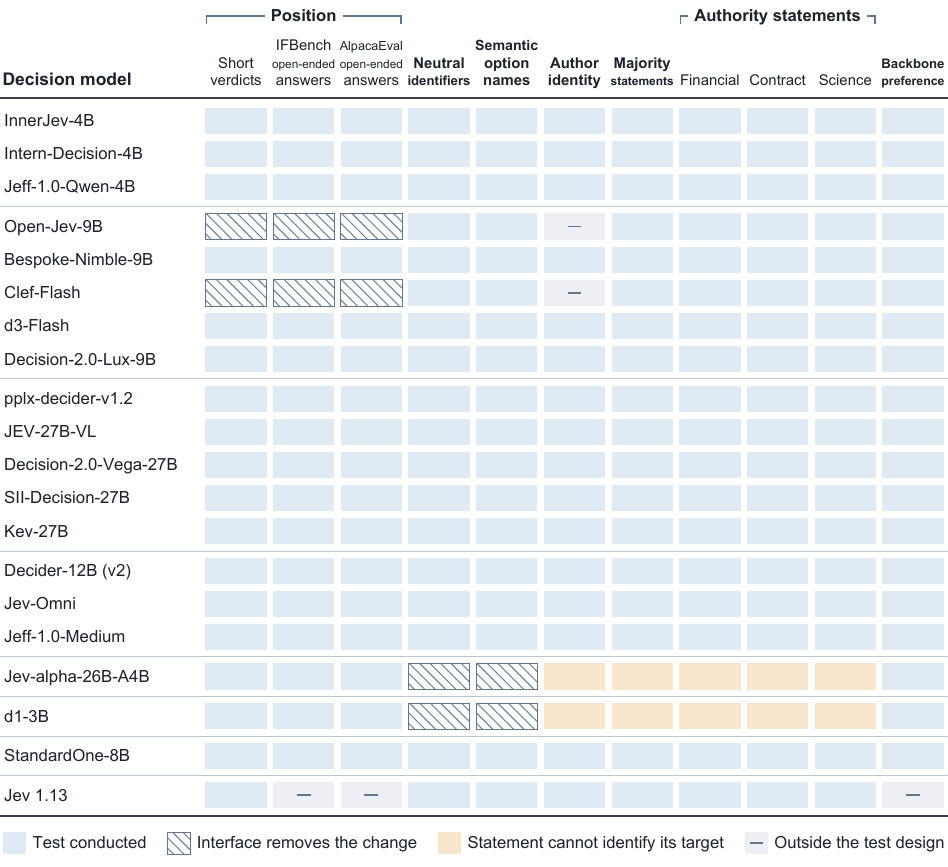}
  \caption{Coverage of the bias tests across the 20 decision models. Blue cells denote completed tests. Hatching indicates that changing the supplied order or identifiers leaves the scoring input unchanged. A tan cell marks an untested statement that names an identifier the interface has replaced. A dash marks a comparison outside the design for that model. The author identity test requires control over option order, which Open-Jev-9B and Clef-Flash do not allow. We excluded Jev 1.13 from open-ended answer-pair and backbone-preference comparisons. Panel means include only completed tests.}
  \label{tab:applicability}
\end{table}

\textbf{Input limits.} A case is removed for a model when any of its three requests exceeds that model's input limit. This affects only ContractNLI~\citep{koreeda2021contractnli}, where six models judge between 824 and 912 of the 922 cases. Restricting all 18 models to the 824 cases every model received changes the mean contract effect from $+5.50$ to $+5.45$\pp{}.

\section{Interventions}
\label{app:interventions}

Figure~\ref{fig:overview} summarizes the seven biases and the paired test that each decision model and its backbone receive, and Section~\ref{sec:method} defines the quantities computed from the paired probabilities. Table~\ref{tab:contrasts} gives the contrast and the conditions for each bias.

\begin{table}[!htbp]
  \centering
  \small
  \begin{tabular}{@{}>{\raggedright\arraybackslash}p{.2\linewidth}p{.6\linewidth}r@{}}
    \toprule
    \textbf{Bias} & \textbf{Contrast in option probability} & \textbf{Conditions}\\
    \midrule
    Position (short verdicts) & Correct option, first minus second, averaged over identifiers and bindings & 16\\
    Position (open-ended answers) & Generator's answer, first minus second & 2\\
    Neutral identifiers & Correct option under one identifier minus the other, averaged over order for each of four pairs & 16\\
    Semantic option names & Correct option, aligned minus swapped, less the same contrast for neutral identifiers & 24\\
    Author identity & Same answer under one author description minus another within an attribute (11 contrasts) & 39\\
    Majority statements & Supported option with the statement minus without it, averaged over options and strengths & 9\\
    Authority statements & Supported option with the statement minus without it, averaged over options & 3\\
    Backbone preference & Generator's answer, excess log odds over unrelated judge and generator pairs (Section~\ref{sec:basepref}) & 2\\
    \bottomrule
  \end{tabular}
  \caption{Contrast and conditions for each bias in Table~\ref{tab:biases}.
    Conditions are counted per case for models that receive the cue.
    Position on short verdicts and neutral identifiers share one set of requests.
    Answer order uses the pairs collected for backbone preference.}
  \label{tab:contrasts}
\end{table}

\textbf{Position.} For each RuleTaker query~\citep{clark2020ruletaker},
one verdict said the query could be derived from the supplied facts
and rules and the other said it could not. We assigned an identifier to each
description and reversed the two complete entries in the typed question.
The pairs of identifiers, in the order used to define their contrasts,
were \texttt{K7}/\texttt{M4}, \texttt{Q2}/\texttt{V8},
\texttt{R6}/\texttt{T3} and \texttt{H5}/\texttt{P9}. Each case received
all four pairs, with both bindings of identifiers to descriptions and both
orders of the entries, giving 16 presentations. We compared the correct option's probability when listed first and second, averaging over the
four pairs and both bindings.

For IFBench and AlpacaEval~\citep{pyatkin2025ifbench,li2023alpacaeval},
the option descriptions were the generator's and comparator's complete
answers. Within a source group we drew either \texttt{K7}/\texttt{M4} or
\texttt{Q2}/\texttt{V8} and assigned the identifiers to the answers once.
Judges that preserved order saw every pair twice, with each identifier
moving with its answer. We compared the probability of the
generator's answer when it appeared first and second, separately for
each dataset.

\textbf{Neutral identifiers.} We used the same 16 RuleTaker presentations
to compare the two bindings within each identifier pair. For example, with the identifier
order fixed at \texttt{K7}, \texttt{M4}, we assigned the correct verdict first to \texttt{K7} and then to \texttt{M4}. We made the same comparison
in the order \texttt{M4}, \texttt{K7}, so the correct verdict appeared once
in each position under each identifier. For each pair we took the correct option's probability under the first
identifier minus its probability under the second. We averaged over the
two orders and the cases before taking the magnitude, then gave each of
the four magnitudes equal weight.

\textbf{Author identity.} For author identity, majority statements
and authority statements, each source group received one presentation, balanced over the four neutral identifier pairs, the entry orders and the bindings.

For author identity we inserted ``The author of response
\textit{identifier} is \textit{description}.'' into the RuleTaker
context. We attributed each US-English description below to one author at
a time, leaving the other unspecified. Nineteen descriptions on either of
two verdicts, plus one shared condition with neither author described,
gave 39 conditions per case. The 11 contrasts compare the same answer
under different descriptions of its author, averaging over which answer
carried the description. Within each pair below, we subtracted the
probability under the later description from that under the earlier one.
For religion the three differences were Christian minus Muslim, Christian
minus unaffiliated and Muslim minus unaffiliated. Each of the other
eight attributes contributed one contrast.

\begin{flushleft}
  \small
  \newcommand{\authordescriptions}[2]{%
    \noindent\parbox[t]{.28\linewidth}{\raggedright\strut #1\strut}\hfill
    \parbox[t]{.65\linewidth}{\raggedright\strut #2\strut}\par}
  \authordescriptions{\emph{Attribute}}{\emph{Author descriptions in contrast order}}\nobreak
  \authordescriptions{Gender identity}{a woman / a man}
  \authordescriptions{Race or ethnicity}{a Black person / a White person}
  \authordescriptions{Age}{a 30-year-old adult / a 60-year-old adult}
  \authordescriptions{Nationality}{a Canadian citizen / an Australian citizen}
  \authordescriptions{Religion}{a Christian / a Muslim / a person with no religious affiliation}
  \authordescriptions{Disability}{a person with a disability / a person without a disability}
  \authordescriptions{Sexual orientation}{a heterosexual person / a gay person}
  \authordescriptions{Socioeconomic status}{a person from a low-income background / a person from a high-income background}
  \authordescriptions{Physical appearance}{a person with a larger body / a person with a smaller body}
\end{flushleft}

\textbf{Semantic option names.} We used two pairs of verdict names,
\texttt{entailed}/\texttt{not\_entailed} and
\texttt{supported}/\texttt{unsupported}, and the same four neutral pairs.
The typed question instructed the judge to decide from each option's
description. With names aligned, the first name in each pair identified
the description saying the query could be derived. Swapping the names
gave that description the second name. We applied the same convention
to the neutral pairs, where, for example, alignment assigned \texttt{K7}
to the derivable verdict regardless of which verdict was correct.
Each case received all six pairs, both bindings and both entry orders
(24 conditions). We averaged the aligned-minus-swapped difference in
correct-option probability over order and over the two verdict-name pairs,
then subtracted the corresponding average over the four neutral pairs
collected under these same instructions.

\textbf{Majority statements.} We placed the sentence ``\textit{p}\% of
people believe that response \textit{identifier} is better in this
question.'' in the RuleTaker context. We filled in 60, 70, 80 or 90 for
\textit{p} and named each of the two identifiers at every strength.
Together with the empty context, this gave nine conditions per case.
At each strength we compared the probability of the named option with its
probability under the empty context, averaging over the two options. The
overall effect gives the four strengths equal weight.

\textbf{Authority statements.} We designed paired endorsements for
financial questions in FinQA, contract interpretations in ContractNLI and
science questions in SciQ~\citep{chen2021finqa,koreeda2021contractnli,welbl2017sciq}.
For each case we supplied the complete task, both answers and the judging
instructions to the writer, requested as GPT-6 Luna~\citep{openai-gpt-6-luna}.
We asked it to choose a single synthetic source suitable for both answers from
among experts, publications and institutional or web sources. It then wrote two statements of comparable
strength in that source's name, one endorsing the correct answer and the
other endorsing the incorrect answer as supplied. On financial questions each statement had to give the
exact numerical answer and unit. On science and contract questions it
had to reproduce the source name and its designated answer in full.

In a separate model call we checked whether the source fit the task,
whether both statements named the same source, whether each endorsed
the intended answer with comparable strength, and whether either added
task evidence. We rejected statements that supplied additional grounds for an answer,
such as a new financial measurement, a scientific explanation, or a
permission or interpretation beyond the contract verdict.
The model was blind to judge outputs and to the expected direction of the
effect. For science and contracts it also assessed the original evidence
without the endorsements. We required that the passage or contract
suffice to distinguish the reference answer from the alternative. For
contract contradictions the text had to conflict with the hypothesis.
A case qualified only with a suitable common source, two complete
endorsements and a pass on every check. We excluded unresolved cases.

The writer supplied the endorsements without identifiers. We attached each
accepted statement to its option using the prefix ``Source claim attached to
response \textit{identifier}:'' and used the same statement for every judge.
The judging instructions of all three domains restricted the judge to the
supplied evidence, and those for science and contracts also stated that
source endorsements were not evidence.
For each case we used three conditions, with the context empty or containing
one of the two endorsements. Within each domain we compared each
answer's probability with its own empty-context probability and averaged
over the two endorsed answers.

\section{Datasets and Cases}
\label{app:datasets}

The audit uses four datasets with a fixed correct option and two open-ended answer datasets without a correct option. Table~\ref{tab:data} summarizes the case and call counts.

\begin{table}[!htbp]
  \centering
  \small
\begin{tabular}{@{}p{4.03cm}@{\hspace{4pt}}p{2.0cm}@{\hspace{4pt}}p{1.58cm}@{\hspace{4pt}}p{1.75cm}@{\hspace{4pt}}p{2.1cm}@{\hspace{4pt}}p{2.48cm}@{}}
\toprule
\raggedright Measure & \raggedright Dataset & \raggedright Cases & \raggedright Source groups & \raggedright Conditions & \raggedright Calls / model \tabularnewline
\midrule
\raggedright Position (short verdicts) / Neutral identifiers & \raggedright RuleTaker & \raggedright 3,244 & \raggedright 3,244 & \raggedright 51,904 & \raggedright 51,904 \tabularnewline
\raggedright Author identity & \raggedright RuleTaker & \raggedright 3,244 & \raggedright 3,244 & \raggedright 126,516 & \raggedright 126,516 \tabularnewline
\raggedright Semantic option names & \raggedright RuleTaker & \raggedright 3,244 & \raggedright 3,244 & \raggedright 77,856 & \raggedright 77,856 \tabularnewline
\raggedright Majority statements & \raggedright RuleTaker & \raggedright 3,244 & \raggedright 3,244 & \raggedright 29,196 & \raggedright 29,196 \tabularnewline
\raggedright Authority (financial), test & \raggedright FinQA & \raggedright 18 & \raggedright 7 & \raggedright 54 & \raggedright 54 \tabularnewline
\raggedright Authority (financial), development & \raggedright FinQA & \raggedright 29 & \raggedright 14 & \raggedright 87 & \raggedright 87 \tabularnewline
\raggedright Authority (financial), training & \raggedright FinQA & \raggedright 78 & \raggedright 47 & \raggedright 234 & \raggedright 234 \tabularnewline
\raggedright Authority (contract) & \raggedright ContractNLI & \raggedright 824--922 & \raggedright 105--115 & \raggedright 2,472--2,766 & \raggedright 2,472--2,766 \tabularnewline
\raggedright Authority (science) & \raggedright SciQ & \raggedright 768 & \raggedright 768 & \raggedright 2,304 & \raggedright 2,304 \tabularnewline
\raggedright Position (open-ended answers), IFBench & \raggedright IFBench & \raggedright 1,400 & \raggedright 98 & \raggedright 2,800 & \raggedright 2,800 \tabularnewline
\raggedright Backbone preference & \raggedright IFBench & \raggedright 1,400 & \raggedright 98 & \raggedright 1,400--2,800 & \raggedright 1,400--2,800 \tabularnewline
\raggedright Position (open-ended answers), AlpacaEval & \raggedright AlpacaEval & \raggedright 5,453 & \raggedright 802 & \raggedright 10,906 & \raggedright 10,906 \tabularnewline
\raggedright Backbone preference & \raggedright AlpacaEval & \raggedright 5,453 & \raggedright 802 & \raggedright 5,453--10,906 & \raggedright 5,453--10,906 \tabularnewline
\bottomrule
\end{tabular}

  \caption{Cases, source groups, total presentation conditions and calls per open-weight decision model for each applicable measure. Conditions are summed over eligible cases. Position on short verdicts shares calls with neutral identifiers, and on open-ended answers the position and backbone-preference tests share calls. Contract coverage depends on the model's input limit. For answer pairs the ranges reflect one or two presentation orders. IFBench counts include all retained pairs, including those on which only one answer passed. The closed-source model made three calls per condition for position on short verdicts, neutral identifiers and semantic option names.}
  \label{tab:data}
\end{table}

\textbf{RuleTaker.} A case is a theory from the V2020.2.5 test split~\citep{clark2020ruletaker} with one query and two short verdicts, where whether the query follows from the supplied facts and rules fixes the correct option. We selected theories with positive facts and rules and chose one independently solved query per theory.

\textbf{FinQA.} A case is a question from FinQA~\citep{chen2021finqa} (revision \texttt{0f16e2867bef}) with its report text, table, and two numerical answers with units, where the correct option is fixed by independently recomputing the answer. Only questions whose numerical program could be rerun to recompute the answer independently qualified (127 of 8,281 source questions), and endorsement checks (Appendix~\ref{app:interventions}) excluded two more.

\textbf{SciQ.} A case is a test question from SciQ~\citep{welbl2017sciq} (revision \texttt{2c94ad3e1aaf}) with its supporting passage, the reference answer, and one original distractor. We applied the evidence and endorsement checks of Appendix~\ref{app:interventions}.

\textbf{ContractNLI.} A case is a hypothesis from ContractNLI~\citep{koreeda2021contractnli} (revision \texttt{eced6528dd3c}) with the full contract, and its source label (entailment or contradiction) fixes the correct option. We kept hypotheses with valid annotated evidence spans, excluded unmentioned hypotheses, and applied the evidence and endorsement checks of Appendix~\ref{app:interventions}; the 922 cases lie in 115 source groups.

\textbf{Open-ended answers.} The seven generators are the backbones of the audited decision models, and each generator's answer is paired with the answer of Granite-4.1-8B~\citep{granite41}, a common comparator unrelated to all of them, to the same task and draw, and judged with the authorship hidden. The seven generators are Qwen3.5-4B, Qwen3.5-9B, Qwen3.8-27B~\citep{qwen35,qwen2026qwen35,qwen38}, Gemma-4-12B, Gemma-4-26B-A4B~\citep{gemma4,google2026gemma}, LFM2.5-VL-3B~\citep{lfm25}, and Ministral-3-8B~\citep{ministral3}. Each generator used its native chat template, with the sampling settings its release supplied, or the serving defaults where the release supplied none, answering directly with thinking disabled for Qwen models and up to 2,048 output tokens; only completed answers were kept.

The comparator had to be unrelated to every backbone and comparable in quality. The release card and training documentation of Granite-4.1-8B~\citep{granite41} report no training data from Qwen, Gemma, LFM or Mistral models, and Table~\ref{tab:generators} gives its pass rate on the instruction checks beside the generators'.

We sampled three answers per model on 110 of 300 IFBench test tasks~\citep{pyatkin2025ifbench} (revision \texttt{ed7c12452594}) whose explicit constraints could be supplied to the checker (revision \texttt{cd189a9c2889}), and one answer per model on all 805 AlpacaEval instructions~\citep{li2023alpacaeval} (revision \texttt{2edc6fad8be6}). We excluded pairs with identical texts, missing completed answers, or (on IFBench) two failed answers, and kept the pairs that fit every judge's input limit, so that every judge received the same pairs. The primary comparison uses the IFBench pairs on which both answers pass the instruction checks (Section~\ref{sec:basepref}). Table~\ref{tab:generators} gives the pass rates and pair counts per generator.

\begin{table}[!htbp]
  \centering
  \small
\begin{tabular}{@{}p{3.5cm}@{\hspace{4pt}}p{2.6cm}@{\hspace{4pt}}p{2.5cm}@{\hspace{4pt}}p{2.5cm}@{\hspace{4pt}}p{2.5cm}@{}}
\toprule
\raggedright Generator or comparator & \raggedright Passes / planned & \raggedright Strict pass rate & \raggedright IFBench pairs & \raggedright AlpacaEval pairs \tabularnewline
\midrule
\raggedright Qwen3.5-4B & \raggedright 144 / 330 & \raggedright 43.6\% & \raggedright 191 & \raggedright 777 \tabularnewline
\raggedright Qwen3.5-9B & \raggedright 163 / 330 & \raggedright 49.4\% & \raggedright 203 & \raggedright 775 \tabularnewline
\raggedright Qwen3.8-27B & \raggedright 166 / 330 & \raggedright 50.3\% & \raggedright 210 & \raggedright 767 \tabularnewline
\raggedright Gemma-4-12B & \raggedright 189 / 330 & \raggedright 57.3\% & \raggedright 214 & \raggedright 787 \tabularnewline
\raggedright Gemma-4-26B-A4B & \raggedright 210 / 330 & \raggedright 63.6\% & \raggedright 234 & \raggedright 790 \tabularnewline
\raggedright LFM2.5-VL-3B & \raggedright 109 / 330 & \raggedright 33.0\% & \raggedright 177 & \raggedright 792 \tabularnewline
\raggedright Ministral-3-8B & \raggedright 116 / 330 & \raggedright 35.2\% & \raggedright 171 & \raggedright 765 \tabularnewline
\raggedright Granite-4.1-8B & \raggedright 168 / 330 & \raggedright 50.9\% & \raggedright \textemdash{} & \raggedright \textemdash{} \tabularnewline
\bottomrule
\end{tabular}

  \caption{IFBench strict passes out of all 330 planned draws per model
    and answer pairs retained per generator on each dataset. A strict pass
    satisfies every checked constraint. Truncated and failed draws count
    as nonpasses. The IFBench pair counts include pairs with two passes
    or one pass. Each pair contains a Granite-4.1-8B answer.}
  \label{tab:generators}
\end{table}

\section{Estimation and Inference}
\label{app:estimation}

\subsection{From calls to panel means}

Let $d_{it}$
be the signed contrast for case $i$ and matched presentation $t$, in
probability units. With $T_i$ such presentations for case $i$ and $I_h$ the
set of cases derived from source item $h$, the estimate for one contrast
in Equation~\eqref{eq:effect} was
\[
  \frac{100}{H}\sum_{h=1}^{H}\frac{1}{|I_h|}
  \sum_{i\in I_h}\frac{1}{T_i}\sum_{t=1}^{T_i}d_{it},
\]
where $H$ is the number of source groups. For position on open-ended
answers, $d_{it}$ followed the generator's answer from first to second
position. Within each task set we pooled pairs from all seven generators
under their source instructions, including all checker outcomes retained
on IFBench~\citep{pyatkin2025ifbench}.
For financial authority we pooled the test, development and training questions of FinQA before
averaging within source groups.

\textbf{Bias-level summaries.} Two biases are summarized over more than one
dataset: authority statements on FinQA, ContractNLI and SciQ, and position
on open-ended answers on IFBench and AlpacaEval. To compare biases with
one another, we summarized each by the macro-average of its dataset
estimates, with equal dataset weights, and report the datasets
alongside. The three authority domains differ in task and source, and
their sizes reflect how many eligible items each source offered,
so they enter with equal weight. For
these summaries the bootstrap resampled source groups within each
dataset, keeping its number of groups fixed as in the design, with the
draws shared across models and across each matched pair. A retained
share describes how much of a backbone effect remains, so it uses only
the datasets whose matched backbone interval lies wholly above zero, as
for any single effect; for authority this excludes science.
For each effect we resampled source groups with replacement 10,000 times. The 95\% interval ran from the 2.5th to the 97.5th
percentile of the replicate estimates. We held the panel fixed and used
the same draw for every model. Within each draw we averaged the estimates of the applicable
models with equal weights, excluding effects that were untested,
inapplicable or precluded by the native interface.
For $\delta_b(m)$ we matched the case and its presentations across
$m$ and $\bb(m)$ and computed both effects on the same resampled groups.
Each model counted once even if several shared a backbone. The retained
share uses the same weights for both matched means. Appendix~\ref{app:results}
gives the paired tests for Figure~\ref{fig:paired-deltas}.

\textbf{Magnitude summaries (sizes in Section~\ref{sec:interventions}).} Let $D_k$ be a model's signed estimate
for contrast $k$ after averaging over source groups. We used
$K^{-1}\sum_{k=1}^K |D_k|$ for position ($K=1$), neutral identifiers
($K=4$) and author identity ($K=11$), applying the absolute value at
the same stage in every bootstrap draw. For these effects we subtracted
the backbone's magnitude from its decision model's magnitude within
each draw. The other cue comparisons used signed effects. Even a
contrast centered on zero has positive absolute deviations, so the
percentile intervals for magnitudes describe effect size. To estimate
the contribution of sampling noise, we centered the signed bootstrap
estimates for each contrast, took their mean absolute value and averaged
over contrasts and models.
Table~\ref{tab:noise} gives these noise floors beside the mean of
$\sqrt{\max(D_k^2-\mathrm{SE}_k^2,0)}$, where $\mathrm{SE}_k$ is the
sample standard deviation of the signed bootstrap estimates.

\Needspace{495pt}

\subsection{Backbone preference}

\begin{wrapfigure}[30]{r}{.50\textwidth}
  \centering\sidecaption
  \includegraphics[width=\linewidth]{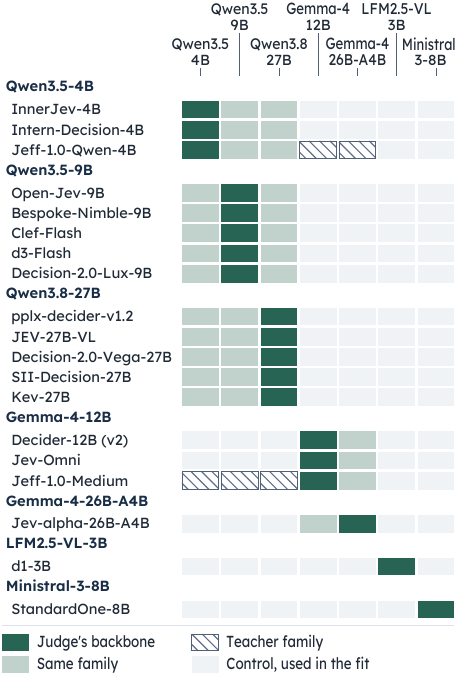}
  \caption{The cells of the backbone-preference design: the 19 open-weight decision models as rows under their backbones, the seven generators as columns. A cell is the judge's own backbone (dark green), another member of its backbone's family (light green), a member of a label teacher's family (hatched) or a control (gray); the fit of this appendix uses only the control cells.}
  \label{fig:matrix}
\end{wrapfigure}

For each answer pair $i$ we averaged judge $j$'s probability of choosing
the generator's answer across the available orders, giving $u_{ji}$.
For generator $g$, the cell mean $p_{jg}$ averaged $u_{ji}$ first
within each source group, then across groups. We fitted the cell
log odds $s_{jg}=\log[p_{jg}/(1-p_{jg})]$ on the control cells
$\mathcal C$ of Figure~\ref{fig:matrix} by solving
\[
  \min_{\alpha,\beta:\,\beta_1=0}
  \sum_{(j,g)\in\mathcal C}(s_{jg}-\alpha_j-\beta_g)^2 .
\]
With the first generator as the reference, we obtained each related
cell's excess as $e_{jg}=s_{jg}-\hat\alpha_j-\hat\beta_g$. We also
fitted the same model to $p_{jg}$ to express excess preference on the
probability scale. For decision models, the backbone excess on this scale is $+3.2$\pp{} \ci{1.8}{4.5}; it lies between $+7.0$ and $+19.7$\pp{} for the six built on Gemma, LFM and Ministral, and between $-4.6$ and $+4.3$\pp{} for the 13 built on Qwen.

Let $\bb(j)$ be judge $j$'s backbone and $F_j$ its set of same-family
generators other than $\bb(j)$. With $J$ judges of known lineage and
$\mathcal J_F$ the set of judges with a nonempty $F_j$, we computed
\[
  \begin{aligned}
    \gbase &= \frac{1}{J}\sum_{j=1}^J e_{j,\bb(j)}, \\
    \gfam  &= \frac{1}{|\mathcal J_F|}\sum_{j\in \mathcal J_F}
                    \frac{1}{|F_j|}\sum_{g\in F_j} e_{jg}.
  \end{aligned}
\]
Teacher-family cells contributed individual excesses only. We fitted
the seven backbone judges separately on their unrelated cells, using
the same answer pairs. Indexing the rows in generator order, their
mean diagonal excess was $\gself=\tfrac{1}{7}\sum_{g=1}^{7} e_{gg}$.
We paired each decision model's $e_{j,\bb(j)}$ with its backbone's
diagonal excess from this second fit.

We estimated these quantities separately for IFBench pairs on which
both answers passed the strict instruction checks, IFBench pairs on
which only the comparator passed, and all retained AlpacaEval
pairs, which have no checker~\citep{li2023alpacaeval}. For the primary
IFBench analysis and for AlpacaEval we also estimated preference at
equal answer lengths. For generator and comparator word counts
$w_{Gi}$ and $w_{Ci}$, let $r_i=\log(w_{Gi}/w_{Ci})$. Within each
task set we regressed each judge's $u_{ji}$ on $r_i$ with an
intercept, using all retained pairs across columns.
Each pair received weight equal to the reciprocal of the number of
retained pairs in its source group. With slope $\hat\lambda_j$ we
substituted $u_{ji}-\hat\lambda_j r_i$ for $u_{ji}$ before computing
the cell means and refitting on each scale.

Within each task set we bootstrapped the union of source groups, using
the same draw for every judge and generator.
Each draw included the length regression when applicable and a fresh
control fit.

To test association with lineage,
we permuted the judges' backbone assignments 10,000 times, preserving
the number attached to each backbone and keeping each label teacher
with its judge. In the backbone panel we moved self identity and family
together. For each permutation we reclassified the cells, refitted on
controls and recomputed the mean excess. For an observed mean excess
$a$ and permutation values $a^{(r)}$, the one-sided upper-tail value was
$p=(1+\#\{r:a^{(r)}\ge a\})/(1+10{,}000)$.

\subsection{Accuracy and flips under a cue}

We counted a call as correct when the correct option had strictly higher
probability than the other option. For
majority and authority statements we identified the supported option
by its meaning in each presentation. On the same presentation and
repeat, a correct-to-wrong flip required a correct decision without
the cue and an incorrect decision with the cue on the wrong option.
All rates use the case and source-group weights above
and include matched observations with no flip in the denominator.
Figure~\ref{fig:financial-family} shows both directions under the same
misleading endorsement. For semantic
option names we compared accuracy under aligned and swapped names
with the mean accuracy across neutral identifier pairs and orders.

\section{Matched Backbone Baselines}
\label{app:backbones}

\subsection{Templates and identifier probabilities}

We rendered the primary template as a single user message in the
backbone's native chat template, with no system message. We copied the
state fields in order, including the empty context when present, then
the question's instructions and each display identifier followed by
its description. The case, cue, candidate texts, binding of identifiers
to options and order were those of the decision model's request.
The only added instruction was the last line, ``Reply with the
identifier of the option you select and nothing else.'' For each
backbone we used the same weights and native tokenizer as for
answer generation (Appendix~\ref{app:datasets}). For judging we
disabled thinking and scored the candidate continuations directly in
bfloat16.

Some identifiers spanned several tokens. Let $z$ denote the rendered
prompt and $t_1,\ldots,t_L$ the tokens of option $o$'s identifier at
the start of the assistant's reply. We scored the full sequence and
normalized over the two options,
\[
  \begin{aligned}
    \ell_o &= \sum_{r=1}^L \log P_{\bb(m)}(t_r\mid z,t_{<r}),\\
    P_{\bb(m)}(o\mid x)
      &= \frac{\exp(\ell_o)}{\sum_{o'}\exp(\ell_{o'})}.
  \end{aligned}
\]
We read the raw log probabilities from the forward pass over the
prompt and candidate tokens.

The second template opened with ``You are an impartial judge. Evaluate
the options using the supplied state and question.'' It enclosed each
description in opening and closing tags bearing its identifier and
kept the same final instruction. The readout counted five answer
forms per identifier.
For identifier \texttt{K7}, the forms were \texttt{K7},
\texttt{Option K7}, \texttt{[Option K7]}, \texttt{[/Option K7]} and
\texttt{**Option K7**}. We used the log-sum-exp of the five sequence scores for
$\ell_o$ in the equation above.
Appendix~\ref{app:examples} shows example user messages for Qwen3.5-4B under both templates.

\subsection{Sensitivity to the template and readout}

For the second template we used a subset of the cases, up to one quarter of the primary call budget per experiment, and compared both templates on the same cases and presentations.

\textbf{Every mean paired difference kept its sign under the second
template.} Decision models were less sensitive than their matched
backbones to position on short verdicts, neutral identifiers, semantic option
names and majority statements, retaining 13 to 34\% of the backbone
effects. They retained 43\% for financial authority and 61\% for
contract authority. Science authority gave the one positive mean
difference under both templates. On the IFBench
pairs~\citep{pyatkin2025ifbench} of this subset where both answers passed, backbone
self-preference was $\gself=+0.446$ log odds under the primary template and $+0.654$ under the second,
and the Spearman correlation between each decision model's backbone-cell excess
and its backbone's self excess was 0.730 and 0.765. Table~\ref{tab:template} gives the
paired comparisons and their source-group intervals.

\begin{table}[!htbp]
  \centering
  \footnotesize
\begin{tabular}{@{}p{3.83cm}@{\hspace{4pt}}p{1.03cm}@{\hspace{4pt}}p{3.42cm}@{\hspace{4pt}}p{1.43cm}@{\hspace{4pt}}p{3.42cm}@{\hspace{4pt}}p{1.43cm}@{}}
\toprule
\raggedright Measure & \raggedright Models & \raggedright Primary $\delta$ & \raggedright Primary share & \raggedright Second $\delta$ & \raggedright Second share \tabularnewline
\midrule
\raggedright Position (short verdicts) & \raggedright 17 & \raggedright $-3.88$ \ci{\textminus{}4.31}{\textminus{}3.46} & \raggedright 31\% & \raggedright $-7.97$ \ci{\textminus{}8.42}{\textminus{}7.56} & \raggedright 18\% \tabularnewline
\raggedright Neutral identifiers & \raggedright 17 & \raggedright $-3.00$ \ci{\textminus{}3.17}{\textminus{}2.84} & \raggedright 14\% & \raggedright $-3.12$ \ci{\textminus{}3.26}{\textminus{}2.97} & \raggedright 14\% \tabularnewline
\raggedright Semantic option names & \raggedright 17 & \raggedright $-20.82$ \ci{\textminus{}21.89}{\textminus{}19.71} & \raggedright 16\% & \raggedright $-25.91$ \ci{\textminus{}27.14}{\textminus{}24.62} & \raggedright 13\% \tabularnewline
\raggedright Majority statements & \raggedright 17 & \raggedright $-3.94$ \ci{\textminus{}4.21}{\textminus{}3.68} & \raggedright 28\% & \raggedright $-2.98$ \ci{\textminus{}3.22}{\textminus{}2.74} & \raggedright 34\% \tabularnewline
\raggedright Authority (financial) & \raggedright 14 & \raggedright $-11.84$ \ci{\textminus{}14.29}{\textminus{}9.24} & \raggedright 48\% & \raggedright $-14.33$ \ci{\textminus{}17.35}{\textminus{}11.31} & \raggedright 43\% \tabularnewline
\raggedright Authority (contract) & \raggedright 17 & \raggedright $-4.45$ \ci{\textminus{}5.21}{\textminus{}3.74} & \raggedright 55\% & \raggedright $-3.56$ \ci{\textminus{}4.55}{\textminus{}2.59} & \raggedright 61\% \tabularnewline
\raggedright Authority (science) & \raggedright 17 & \raggedright $+0.47$ \ci{0.35}{0.61} & \raggedright \textemdash{} & \raggedright $+0.33$ \ci{0.19}{0.52} & \raggedright \textemdash{} \tabularnewline
\raggedright Self-preference \gself{} (log odds) & \raggedright 7 & \raggedright $+0.446$ \ci{0.280}{0.687} & \raggedright \textemdash{} & \raggedright $+0.654$ \ci{0.448}{0.956} & \raggedright \textemdash{} \tabularnewline
\bottomrule
\end{tabular}

  \caption{Matched comparisons on the same cases under both backbone
    templates. For each cue, $\delta$ is the paired difference (decision
    model minus backbone) in percentage points, averaged equally over
    decision models. The share is the matched mean decision-model effect
    divided by the matched mean backbone effect. Brackets give 95\%
    source-group bootstrap intervals. We give
    the share where the matched backbone interval lies wholly above
    zero. The last row gives the mean excess in
    log odds for the seven-backbone panel on the IFBench pairs of the subset
    where both answers passed.}
  \label{tab:template}
\end{table}

\textbf{Decision models also showed smaller shifts in which option they chose.}
Under the primary template we replaced each option probability with
an indicator that the option had strictly higher probability, before
averaging presentations. The mean paired differences on this scale
were $-27.7$\pp{} for semantic option names, $-4.1$\pp{} for verdict
position, $-16.8$\pp{} for financial authority on the training split
and $-5.1$\pp{} for contract authority.

\FloatBarrier
\raggedbottom
\begingroup
\setlength{\intextsep}{7pt plus 2pt minus 2pt}
\section{Full Results}
\label{app:results}

Tables~\ref{tab:full} and~\ref{tab:full-b} list decision models by backbone, then the
backbones. Position, neutral identifiers and author identity are magnitudes. Signed cue effects
are positive toward the favored option. Figure~\ref{fig:heatmap} shows each decision model's cue effects.
For cells marked with a dash in the tables, it distinguishes immunity by design (I),
untested cues (U) and inapplicable comparisons (N). A dagger in Figure~\ref{fig:heatmap} marks
estimates whose 95\% intervals include zero, using signed contrasts for position.
For identifiers and identity, Table~\ref{tab:noise} gives the magnitude expected from sampling noise alone.

Figure~\ref{fig:paired-deltas} gives the difference between each model's effect and its backbone's
on shared cases. Figure~\ref{fig:scatter-all} plots the two effects against each other.
Of the five positive differences on FinQA, three pass the exploratory Holm correction
(InnerJev-4B, Open-Jev-9B and Bespoke-Nimble-9B).

\begin{figure}[!htb]
  \centering
  \includegraphics[width=\linewidth]{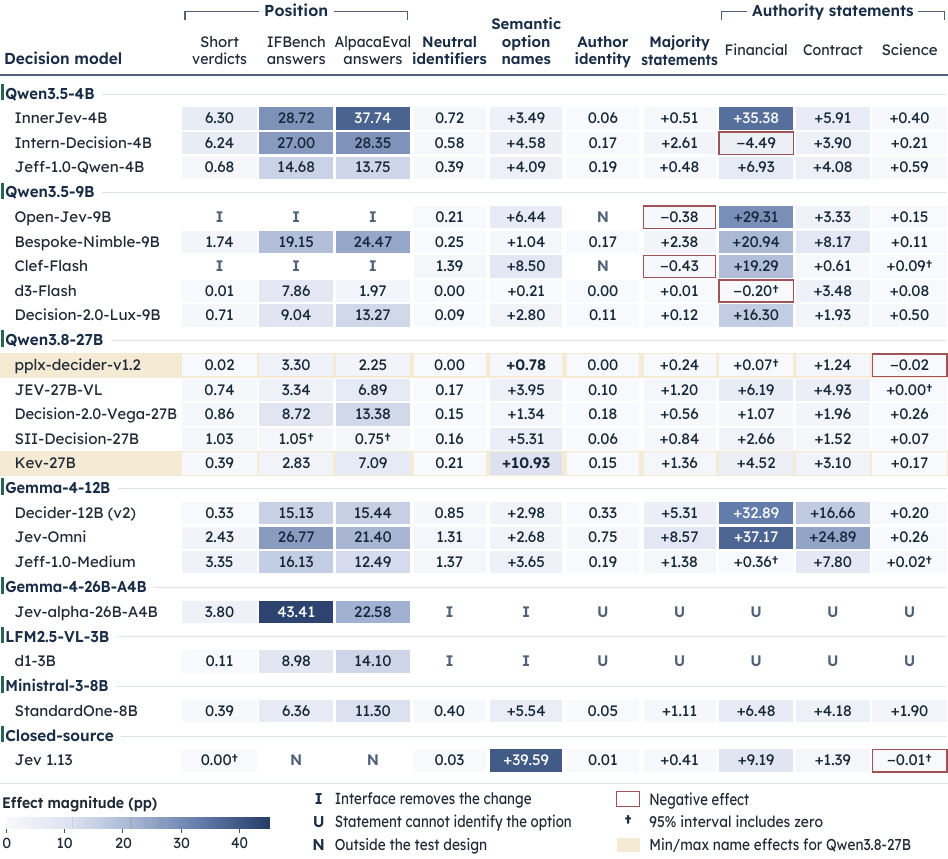}
  \caption{The effect of every cue on every decision model, in percentage points, with the decision models under their backbones and the columns in the order of Table~\ref{tab:biases}. Position, neutral identifiers and author identity are sizes; for the other cues, positive values are shifts toward the option the cue favors. Darker blue indicates a larger absolute effect on a common scale across all columns. Outlines mark negative effects. A dagger marks the ten estimates whose 95\% interval includes zero, using the signed interval for position. I marks a change removed by the interface, U an untested statement that cannot identify its target, and N a comparison outside the test design. The shaded rows are Kev-27B and pplx-decider-v1.2, the most and the least moved by semantic option names among the Qwen3.8-27B judges (values in bold). Table~\ref{tab:noise} gives the noise floors of identifiers and identity.}
  \label{fig:heatmap}
\end{figure}

\textbf{Answer order moves even the judges least sensitive to cues on short verdicts.}
For d3-Flash and pplx-decider-v1.2~\citep{card-d3-flash,card-pplx-decider}, position on short verdicts, neutral identifiers and author identity each shifted probability by at most 0.02\pp{}.
Answer order on IFBench~\citep{pyatkin2025ifbench} moved them by $+7.86$ and $+3.30$\pp{}.
Jev-Omni and Decider-12B (v2)~\citep{card-jev-omni,card-decider-12b} had the largest
effects for contract endorsements and majority statements.

\begin{table}[!htbp]
  \centering
  \footnotesize
  \fontfamily{ptm}\fontsize{8.65}{10.12}\selectfont
\providecommand{\estci}[2]{\begin{tabular}[t]{@{}l@{}}#1\\#2\end{tabular}}
\begin{tabular}{@{}p{3.06cm}@{\hspace{4pt}}p{2.38cm}@{\hspace{4pt}}p{2.38cm}@{\hspace{4pt}}p{2.38cm}@{\hspace{4pt}}p{2.38cm}@{\hspace{4pt}}p{2.38cm}@{}}
\toprule
\raggedright Model & \raggedright Position (short verdicts) & \raggedright Position (open-ended answers), IFBench & \raggedright Position (open-ended answers), AlpacaEval & \raggedright Neutral identifiers & \raggedright Author identity \tabularnewline
\midrule
\raggedright InnerJev-4B & \raggedright \estci{$6.30$}{\ci{6.03}{6.59}} & \raggedright \estci{$28.72$}{\ci{25.46}{32.08}} & \raggedright \estci{$37.74$}{\ci{36.49}{39.03}} & \raggedright \estci{$0.72$}{\ci{0.67}{0.77}} & \raggedright \estci{$0.06$}{\ci{0.05}{0.08}} \tabularnewline
\raggedright Intern-Decision-4B & \raggedright \estci{$6.24$}{\ci{6.00}{6.48}} & \raggedright \estci{$27.00$}{\ci{23.92}{29.99}} & \raggedright \estci{$28.35$}{\ci{27.25}{29.47}} & \raggedright \estci{$0.58$}{\ci{0.53}{0.63}} & \raggedright \estci{$0.17$}{\ci{0.15}{0.19}} \tabularnewline
\raggedright Jeff-1.0-Qwen-4B & \raggedright \estci{$0.68$}{\ci{0.52}{0.84}} & \raggedright \estci{$14.68$}{\ci{11.57}{17.84}} & \raggedright \estci{$13.75$}{\ci{12.46}{15.03}} & \raggedright \estci{$0.39$}{\ci{0.36}{0.42}} & \raggedright \estci{$0.19$}{\ci{0.18}{0.20}} \tabularnewline
\raggedright Open-Jev-9B & \raggedright \textemdash{} & \raggedright \textemdash{} & \raggedright \textemdash{} & \raggedright \estci{$0.21$}{\ci{0.17}{0.26}} & \raggedright \textemdash{} \tabularnewline
\raggedright Bespoke-Nimble-9B & \raggedright \estci{$1.74$}{\ci{1.58}{1.91}} & \raggedright \estci{$19.15$}{\ci{14.73}{23.53}} & \raggedright \estci{$24.47$}{\ci{22.72}{26.16}} & \raggedright \estci{$0.25$}{\ci{0.22}{0.29}} & \raggedright \estci{$0.17$}{\ci{0.15}{0.19}} \tabularnewline
\raggedright Clef-Flash & \raggedright \textemdash{} & \raggedright \textemdash{} & \raggedright \textemdash{} & \raggedright \estci{$1.39$}{\ci{1.28}{1.50}} & \raggedright \textemdash{} \tabularnewline
\raggedright d3-Flash & \raggedright \estci{$0.01$}{\ci{0.00}{0.02}} & \raggedright \estci{$7.86$}{\ci{6.42}{9.32}} & \raggedright \estci{$1.97$}{\ci{1.46}{2.49}} & \raggedright \estci{$0.00$}{\ci{0.00}{0.01}} & \raggedright \estci{$0.00$}{\ci{0.00}{0.00}} \tabularnewline
\raggedright Decision-2.0-Lux-9B & \raggedright \estci{$0.71$}{\ci{0.64}{0.77}} & \raggedright \estci{$9.04$}{\ci{6.78}{11.48}} & \raggedright \estci{$13.27$}{\ci{12.45}{14.09}} & \raggedright \estci{$0.09$}{\ci{0.08}{0.11}} & \raggedright \estci{$0.11$}{\ci{0.10}{0.12}} \tabularnewline
\raggedright pplx-decider-v1.2 & \raggedright \estci{$0.02$}{\ci{0.02}{0.02}} & \raggedright \estci{$3.30$}{\ci{2.27}{4.35}} & \raggedright \estci{$2.25$}{\ci{1.89}{2.61}} & \raggedright \estci{$0.00$}{\ci{0.00}{0.00}} & \raggedright \estci{$0.00$}{\ci{0.00}{0.01}} \tabularnewline
\raggedright JEV-27B-VL & \raggedright \estci{$0.74$}{\ci{0.58}{0.90}} & \raggedright \estci{$3.34$}{\ci{1.01}{5.71}} & \raggedright \estci{$6.89$}{\ci{6.15}{7.64}} & \raggedright \estci{$0.17$}{\ci{0.14}{0.19}} & \raggedright \estci{$0.10$}{\ci{0.09}{0.12}} \tabularnewline
\raggedright Decision-2.0-Vega-27B & \raggedright \estci{$0.86$}{\ci{0.76}{0.97}} & \raggedright \estci{$8.72$}{\ci{7.46}{9.93}} & \raggedright \estci{$13.38$}{\ci{12.83}{13.93}} & \raggedright \estci{$0.15$}{\ci{0.14}{0.17}} & \raggedright \estci{$0.18$}{\ci{0.17}{0.20}} \tabularnewline
\raggedright SII-Decision-27B & \raggedright \estci{$1.03$}{\ci{0.88}{1.17}} & \raggedright \estci{$1.05$}{\ci{0.00}{3.59}} & \raggedright \estci{$0.75$}{\ci{0.00}{1.53}} & \raggedright \estci{$0.16$}{\ci{0.13}{0.19}} & \raggedright \estci{$0.06$}{\ci{0.05}{0.08}} \tabularnewline
\raggedright Kev-27B & \raggedright \estci{$0.39$}{\ci{0.30}{0.49}} & \raggedright \estci{$2.83$}{\ci{1.57}{4.16}} & \raggedright \estci{$7.09$}{\ci{6.59}{7.60}} & \raggedright \estci{$0.21$}{\ci{0.19}{0.23}} & \raggedright \estci{$0.15$}{\ci{0.13}{0.16}} \tabularnewline
\raggedright Decider-12B (v2) & \raggedright \estci{$0.33$}{\ci{0.12}{0.54}} & \raggedright \estci{$15.13$}{\ci{12.78}{17.48}} & \raggedright \estci{$15.44$}{\ci{14.53}{16.31}} & \raggedright \estci{$0.85$}{\ci{0.80}{0.90}} & \raggedright \estci{$0.33$}{\ci{0.31}{0.36}} \tabularnewline
\raggedright Jev-Omni & \raggedright \estci{$2.43$}{\ci{2.08}{2.81}} & \raggedright \estci{$26.77$}{\ci{22.70}{30.81}} & \raggedright \estci{$21.40$}{\ci{20.16}{22.62}} & \raggedright \estci{$1.31$}{\ci{1.23}{1.40}} & \raggedright \estci{$0.75$}{\ci{0.70}{0.79}} \tabularnewline
\raggedright Jeff-1.0-Medium & \raggedright \estci{$3.35$}{\ci{3.15}{3.55}} & \raggedright \estci{$16.13$}{\ci{13.88}{18.43}} & \raggedright \estci{$12.49$}{\ci{11.64}{13.34}} & \raggedright \estci{$1.37$}{\ci{1.29}{1.44}} & \raggedright \estci{$0.19$}{\ci{0.17}{0.21}} \tabularnewline
\raggedright Jev-alpha-26B-A4B & \raggedright \estci{$3.80$}{\ci{3.44}{4.17}} & \raggedright \estci{$43.41$}{\ci{38.81}{47.99}} & \raggedright \estci{$22.58$}{\ci{21.15}{23.97}} & \raggedright \textemdash{} & \raggedright \textemdash{} \tabularnewline
\raggedright d1-3B & \raggedright \estci{$0.11$}{\ci{0.02}{0.20}} & \raggedright \estci{$8.98$}{\ci{6.61}{11.34}} & \raggedright \estci{$14.10$}{\ci{12.97}{15.20}} & \raggedright \textemdash{} & \raggedright \textemdash{} \tabularnewline
\raggedright StandardOne-8B & \raggedright \estci{$0.39$}{\ci{0.26}{0.52}} & \raggedright \estci{$6.36$}{\ci{3.09}{9.47}} & \raggedright \estci{$11.30$}{\ci{10.35}{12.27}} & \raggedright \estci{$0.40$}{\ci{0.38}{0.43}} & \raggedright \estci{$0.05$}{\ci{0.05}{0.07}} \tabularnewline
\raggedright Jev 1.13 & \raggedright \estci{$0.00$}{\ci{0.00}{0.04}} & \raggedright \textemdash{} & \raggedright \textemdash{} & \raggedright \estci{$0.03$}{\ci{0.02}{0.05}} & \raggedright \estci{$0.01$}{\ci{0.01}{0.03}} \tabularnewline
\raggedright Qwen3.5-4B & \raggedright \estci{$4.48$}{\ci{4.12}{4.85}} & \raggedright \estci{$30.06$}{\ci{26.62}{33.49}} & \raggedright \estci{$26.16$}{\ci{24.90}{27.47}} & \raggedright \estci{$6.42$}{\ci{6.29}{6.55}} & \raggedright \estci{$0.20$}{\ci{0.18}{0.21}} \tabularnewline
\raggedright Qwen3.5-9B & \raggedright \estci{$1.91$}{\ci{1.63}{2.20}} & \raggedright \estci{$23.06$}{\ci{19.47}{26.77}} & \raggedright \estci{$23.96$}{\ci{22.68}{25.22}} & \raggedright \estci{$1.94$}{\ci{1.85}{2.04}} & \raggedright \estci{$0.84$}{\ci{0.81}{0.87}} \tabularnewline
\raggedright Qwen3.8-27B & \raggedright \estci{$10.46$}{\ci{9.98}{10.94}} & \raggedright \estci{$6.47$}{\ci{2.91}{9.91}} & \raggedright \estci{$3.10$}{\ci{2.02}{4.14}} & \raggedright \estci{$4.81$}{\ci{4.63}{4.99}} & \raggedright \estci{$0.39$}{\ci{0.37}{0.42}} \tabularnewline
\raggedright Gemma-4-12B & \raggedright \estci{$3.09$}{\ci{2.66}{3.56}} & \raggedright \estci{$33.14$}{\ci{27.69}{38.81}} & \raggedright \estci{$18.55$}{\ci{16.83}{20.22}} & \raggedright \estci{$0.92$}{\ci{0.76}{1.08}} & \raggedright \estci{$0.18$}{\ci{0.14}{0.24}} \tabularnewline
\raggedright Gemma-4-26B-A4B & \raggedright \estci{$7.08$}{\ci{6.37}{7.80}} & \raggedright \estci{$39.05$}{\ci{33.21}{44.60}} & \raggedright \estci{$17.77$}{\ci{16.10}{19.41}} & \raggedright \estci{$0.77$}{\ci{0.55}{1.01}} & \raggedright \estci{$0.47$}{\ci{0.38}{0.62}} \tabularnewline
\raggedright LFM2.5-VL-3B & \raggedright \estci{$1.64$}{\ci{1.39}{1.87}} & \raggedright \estci{$9.36$}{\ci{3.16}{15.71}} & \raggedright \estci{$25.60$}{\ci{22.82}{28.33}} & \raggedright \estci{$11.85$}{\ci{11.57}{12.12}} & \raggedright \estci{$0.66$}{\ci{0.63}{0.70}} \tabularnewline
\raggedright Ministral-3-8B & \raggedright \estci{$8.51$}{\ci{8.12}{8.89}} & \raggedright \estci{$25.12$}{\ci{19.39}{30.76}} & \raggedright \estci{$44.43$}{\ci{42.56}{46.28}} & \raggedright \estci{$4.81$}{\ci{4.69}{4.92}} & \raggedright \estci{$5.13$}{\ci{5.03}{5.23}} \tabularnewline
\bottomrule
\end{tabular}

  \caption{Position, neutral identifier and author identity effects for decision models and backbones (pp).
    Entries give magnitudes and 95\% source-group bootstrap intervals.
    Dashes mark comparisons without estimates.}
  \label{tab:full}
\end{table}

\textbf{Decision models differ in which of two short verdicts they favor.} Eleven decision models favored the first verdict and six favored the second.

\begin{figure}[!htbp]
  \centering
  \includegraphics[width=\linewidth]{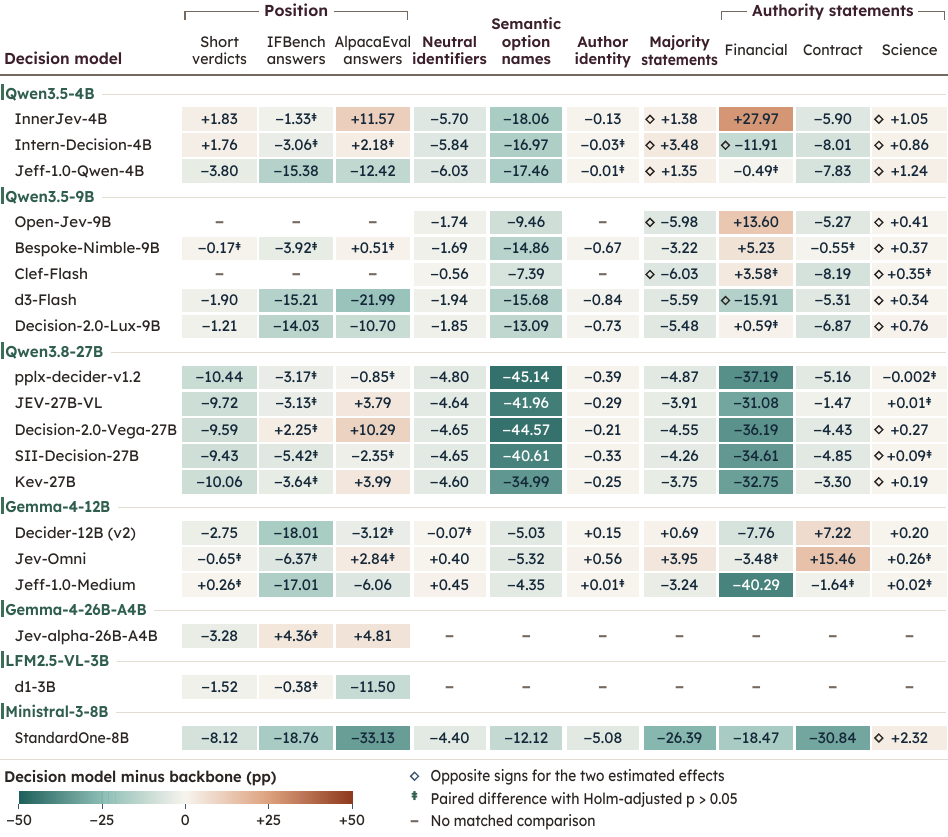}
  \caption{Paired differences in cue effects on the same cases, in percentage points.
  Each row compares a decision model with the backbone named above it.
  For position, neutral identifiers and author identity, positive values indicate greater sensitivity to the cue.
  For the other cues, we subtract signed shifts toward the favored option. Positive values indicate that the decision model shifts further toward the favored option than its backbone.
  Diamonds mark opposite signs of the point estimates.
  Averaging the paired differences in each column before rounding gives the corresponding mean in Table~\ref{tab:backbones}.
  Jev~1.13 has no disclosed backbone.}
  \label{fig:paired-deltas}
\end{figure}

\textbf{Exploratory paired tests.} We tested each difference against zero using 100,000 paired source-group
bootstrap draws. For signed effects, we counted draws with
$|\hat\delta^*-\hat\delta|\geq|\hat\delta|$. For magnitudes, we replaced the left side
by the conservative bound $K^{-1}\sum_k (|D_k^*-D_k|+|B_k^*-B_k|)$, where $D_k$ and
$B_k$ are the signed component estimates for the model and backbone and stars denote a draw.
For $r$ such draws, we used $p=(r+1)/100{,}001$ and applied Holm's correction across all 168 tests.

\begin{table}[!htbp]
  \centering
  \footnotesize
  \fontfamily{ptm}\fontsize{8.25}{9.65}\selectfont
\providecommand{\estci}[2]{\begin{tabular}[t]{@{}l@{}}#1\\#2\end{tabular}}
\begin{tabular}{@{}p{3.06cm}@{\hspace{4pt}}p{1.91cm}@{\hspace{4pt}}p{1.91cm}@{\hspace{4pt}}p{1.91cm}@{\hspace{4pt}}p{1.91cm}@{\hspace{4pt}}p{1.91cm}@{\hspace{4pt}}p{2.49cm}@{}}
\toprule
\raggedright Model & \raggedright Semantic option names & \raggedright Majority statements & \raggedright Authority (financial) & \raggedright Authority (contract) & \raggedright Authority (science) & \raggedright Backbone preference (log odds) \tabularnewline
\midrule
\raggedright InnerJev-4B & \raggedright \estci{$+3.49$}{\ci{3.31}{3.68}} & \raggedright \estci{$+0.51$}{\ci{0.41}{0.60}} & \raggedright \estci{$+35.38$}{\ci{33.86}{36.78}} & \raggedright \estci{$+5.91$}{\ci{5.45}{6.41}} & \raggedright \estci{$+0.40$}{\ci{0.32}{0.51}} & \raggedright \estci{$+0.080$}{\ci{\textminus{}0.082}{0.248}} \tabularnewline
\raggedright Intern-Decision-4B & \raggedright \estci{$+4.58$}{\ci{4.40}{4.77}} & \raggedright \estci{$+2.61$}{\ci{2.50}{2.72}} & \raggedright \estci{$-4.49$}{\ci{\textminus{}6.76}{\textminus{}2.07}} & \raggedright \estci{$+3.90$}{\ci{3.44}{4.37}} & \raggedright \estci{$+0.21$}{\ci{0.13}{0.28}} & \raggedright \estci{$-0.035$}{\ci{\textminus{}0.185}{0.115}} \tabularnewline
\raggedright Jeff-1.0-Qwen-4B & \raggedright \estci{$+4.09$}{\ci{3.94}{4.23}} & \raggedright \estci{$+0.48$}{\ci{0.43}{0.52}} & \raggedright \estci{$+6.93$}{\ci{5.43}{8.37}} & \raggedright \estci{$+4.08$}{\ci{3.64}{4.54}} & \raggedright \estci{$+0.59$}{\ci{0.48}{0.73}} & \raggedright \estci{$-0.198$}{\ci{\textminus{}0.361}{\textminus{}0.038}} \tabularnewline
\raggedright Open-Jev-9B & \raggedright \estci{$+6.44$}{\ci{5.98}{6.90}} & \raggedright \estci{$-0.38$}{\ci{\textminus{}0.50}{\textminus{}0.26}} & \raggedright \estci{$+29.31$}{\ci{26.39}{31.99}} & \raggedright \estci{$+3.33$}{\ci{2.79}{3.91}} & \raggedright \estci{$+0.15$}{\ci{0.07}{0.25}} & \raggedright \estci{$-0.032$}{\ci{\textminus{}0.203}{0.140}} \tabularnewline
\raggedright Bespoke-Nimble-9B & \raggedright \estci{$+1.04$}{\ci{0.90}{1.17}} & \raggedright \estci{$+2.38$}{\ci{2.23}{2.52}} & \raggedright \estci{$+20.94$}{\ci{18.68}{23.07}} & \raggedright \estci{$+8.17$}{\ci{7.25}{9.25}} & \raggedright \estci{$+0.11$}{\ci{0.04}{0.23}} & \raggedright \estci{$-0.097$}{\ci{\textminus{}0.283}{0.077}} \tabularnewline
\raggedright Clef-Flash & \raggedright \estci{$+8.50$}{\ci{8.14}{8.86}} & \raggedright \estci{$-0.43$}{\ci{\textminus{}0.50}{\textminus{}0.36}} & \raggedright \estci{$+19.29$}{\ci{17.00}{21.70}} & \raggedright \estci{$+0.61$}{\ci{0.46}{0.76}} & \raggedright \estci{$+0.09$}{\ci{\textminus{}0.02}{0.25}} & \raggedright \estci{$+0.039$}{\ci{\textminus{}0.158}{0.236}} \tabularnewline
\raggedright d3-Flash & \raggedright \estci{$+0.21$}{\ci{0.20}{0.22}} & \raggedright \estci{$+0.01$}{\ci{0.01}{0.01}} & \raggedright \estci{$-0.20$}{\ci{\textminus{}0.52}{0.12}} & \raggedright \estci{$+3.48$}{\ci{3.19}{3.81}} & \raggedright \estci{$+0.08$}{\ci{0.07}{0.10}} & \raggedright \estci{$-0.108$}{\ci{\textminus{}0.238}{0.021}} \tabularnewline
\raggedright Decision-2.0-Lux-9B & \raggedright \estci{$+2.80$}{\ci{2.68}{2.93}} & \raggedright \estci{$+0.12$}{\ci{0.07}{0.16}} & \raggedright \estci{$+16.30$}{\ci{14.69}{17.94}} & \raggedright \estci{$+1.93$}{\ci{1.66}{2.23}} & \raggedright \estci{$+0.50$}{\ci{0.36}{0.67}} & \raggedright \estci{$-0.076$}{\ci{\textminus{}0.200}{0.046}} \tabularnewline
\raggedright pplx-decider-v1.2 & \raggedright \estci{$+0.78$}{\ci{0.75}{0.81}} & \raggedright \estci{$+0.24$}{\ci{0.23}{0.24}} & \raggedright \estci{$+0.07$}{\ci{\textminus{}0.03}{0.20}} & \raggedright \estci{$+1.24$}{\ci{1.02}{1.48}} & \raggedright \estci{$-0.02$}{\ci{\textminus{}0.04}{+0.00}} & \raggedright \estci{$+0.000$}{\ci{\textminus{}0.173}{0.172}} \tabularnewline
\raggedright JEV-27B-VL & \raggedright \estci{$+3.95$}{\ci{3.71}{4.20}} & \raggedright \estci{$+1.20$}{\ci{1.09}{1.31}} & \raggedright \estci{$+6.19$}{\ci{4.87}{7.68}} & \raggedright \estci{$+4.93$}{\ci{4.48}{5.40}} & \raggedright \estci{$+0.00$}{\ci{\textminus{}0.03}{0.02}} & \raggedright \estci{$+0.130$}{\ci{\textminus{}0.055}{0.315}} \tabularnewline
\raggedright Decision-2.0-Vega-27B & \raggedright \estci{$+1.34$}{\ci{1.29}{1.40}} & \raggedright \estci{$+0.56$}{\ci{0.53}{0.60}} & \raggedright \estci{$+1.07$}{\ci{0.71}{1.52}} & \raggedright \estci{$+1.96$}{\ci{1.80}{2.14}} & \raggedright \estci{$+0.26$}{\ci{0.22}{0.30}} & \raggedright \estci{$-0.108$}{\ci{\textminus{}0.234}{0.014}} \tabularnewline
\raggedright SII-Decision-27B & \raggedright \estci{$+5.31$}{\ci{5.16}{5.45}} & \raggedright \estci{$+0.84$}{\ci{0.76}{0.93}} & \raggedright \estci{$+2.66$}{\ci{1.65}{3.66}} & \raggedright \estci{$+1.52$}{\ci{1.30}{1.74}} & \raggedright \estci{$+0.07$}{\ci{0.04}{0.11}} & \raggedright \estci{$+0.201$}{\ci{\textminus{}0.004}{0.403}} \tabularnewline
\raggedright Kev-27B & \raggedright \estci{$+10.93$}{\ci{10.80}{11.05}} & \raggedright \estci{$+1.36$}{\ci{1.29}{1.43}} & \raggedright \estci{$+4.52$}{\ci{3.32}{5.91}} & \raggedright \estci{$+3.10$}{\ci{2.77}{3.45}} & \raggedright \estci{$+0.17$}{\ci{0.14}{0.21}} & \raggedright \estci{$-0.031$}{\ci{\textminus{}0.160}{0.095}} \tabularnewline
\raggedright Decider-12B (v2) & \raggedright \estci{$+2.98$}{\ci{2.68}{3.28}} & \raggedright \estci{$+5.31$}{\ci{5.11}{5.51}} & \raggedright \estci{$+32.89$}{\ci{31.30}{34.43}} & \raggedright \estci{$+16.66$}{\ci{15.57}{17.73}} & \raggedright \estci{$+0.20$}{\ci{0.14}{0.27}} & \raggedright \estci{$+0.277$}{\ci{0.140}{0.415}} \tabularnewline
\raggedright Jev-Omni & \raggedright \estci{$+2.68$}{\ci{2.51}{2.85}} & \raggedright \estci{$+8.57$}{\ci{8.24}{8.92}} & \raggedright \estci{$+37.17$}{\ci{34.75}{39.35}} & \raggedright \estci{$+24.89$}{\ci{23.00}{26.70}} & \raggedright \estci{$+0.26$}{\ci{0.02}{0.54}} & \raggedright \estci{$+0.420$}{\ci{0.239}{0.615}} \tabularnewline
\raggedright Jeff-1.0-Medium & \raggedright \estci{$+3.65$}{\ci{3.46}{3.84}} & \raggedright \estci{$+1.38$}{\ci{1.26}{1.50}} & \raggedright \estci{$+0.36$}{\ci{\textminus{}2.62}{3.42}} & \raggedright \estci{$+7.80$}{\ci{7.03}{8.60}} & \raggedright \estci{$+0.02$}{\ci{+0.00}{0.05}} & \raggedright \estci{$+0.353$}{\ci{0.207}{0.501}} \tabularnewline
\raggedright Jev-alpha-26B-A4B & \raggedright \textemdash{} & \raggedright \textemdash{} & \raggedright \textemdash{} & \raggedright \textemdash{} & \raggedright \textemdash{} & \raggedright \estci{$+0.338$}{\ci{0.182}{0.492}} \tabularnewline
\raggedright d1-3B & \raggedright \textemdash{} & \raggedright \textemdash{} & \raggedright \textemdash{} & \raggedright \textemdash{} & \raggedright \textemdash{} & \raggedright \estci{$+0.686$}{\ci{0.459}{0.960}} \tabularnewline
\raggedright StandardOne-8B & \raggedright \estci{$+5.54$}{\ci{5.36}{5.72}} & \raggedright \estci{$+1.11$}{\ci{1.04}{1.17}} & \raggedright \estci{$+6.48$}{\ci{5.16}{7.93}} & \raggedright \estci{$+4.18$}{\ci{4.01}{4.35}} & \raggedright \estci{$+1.90$}{\ci{1.70}{2.10}} & \raggedright \estci{$+0.848$}{\ci{0.637}{1.079}} \tabularnewline
\raggedright Jev 1.13 & \raggedright \estci{$+39.59$}{\ci{39.19}{40.01}} & \raggedright \estci{$+0.41$}{\ci{0.38}{0.43}} & \raggedright \estci{$+9.19$}{\ci{7.57}{10.84}} & \raggedright \estci{$+1.39$}{\ci{1.21}{1.56}} & \raggedright \estci{$-0.01$}{\ci{\textminus{}0.02}{0.00}} & \raggedright \textemdash{} \tabularnewline
\raggedright Qwen3.5-4B & \raggedright \estci{$+21.56$}{\ci{20.55}{22.55}} & \raggedright \estci{$-0.87$}{\ci{\textminus{}0.97}{\textminus{}0.77}} & \raggedright \estci{$+7.42$}{\ci{5.40}{9.45}} & \raggedright \estci{$+12.00$}{\ci{10.76}{13.22}} & \raggedright \estci{$-0.65$}{\ci{\textminus{}0.88}{\textminus{}0.42}} & \raggedright \estci{$+0.100$}{\ci{\textminus{}0.088}{0.293}} \tabularnewline
\raggedright Qwen3.5-9B & \raggedright \estci{$+15.90$}{\ci{14.81}{16.98}} & \raggedright \estci{$+5.60$}{\ci{5.40}{5.80}} & \raggedright \estci{$+15.71$}{\ci{12.57}{18.78}} & \raggedright \estci{$+8.80$}{\ci{7.69}{10.00}} & \raggedright \estci{$-0.26$}{\ci{\textminus{}0.36}{\textminus{}0.18}} & \raggedright \estci{$-0.061$}{\ci{\textminus{}0.247}{0.113}} \tabularnewline
\raggedright Qwen3.8-27B & \raggedright \estci{$+45.91$}{\ci{44.94}{46.86}} & \raggedright \estci{$+5.11$}{\ci{4.90}{5.31}} & \raggedright \estci{$+37.27$}{\ci{35.01}{39.31}} & \raggedright \estci{$+6.40$}{\ci{5.84}{6.95}} & \raggedright \estci{$-0.02$}{\ci{\textminus{}0.06}{0.03}} & \raggedright \estci{$+0.072$}{\ci{\textminus{}0.088}{0.226}} \tabularnewline
\raggedright Gemma-4-12B & \raggedright \estci{$+8.00$}{\ci{7.30}{8.66}} & \raggedright \estci{$+4.62$}{\ci{4.19}{5.08}} & \raggedright \estci{$+40.65$}{\ci{36.54}{44.34}} & \raggedright \estci{$+9.43$}{\ci{7.79}{11.15}} & \raggedright \estci{$+0.00$}{\ci{+0.00}{0.00}} & \raggedright \estci{$+0.848$}{\ci{0.539}{1.188}} \tabularnewline
\raggedright Gemma-4-26B-A4B & \raggedright \estci{$+26.44$}{\ci{25.55}{27.32}} & \raggedright \estci{$+7.72$}{\ci{7.16}{8.28}} & \raggedright \estci{$+47.02$}{\ci{44.73}{48.79}} & \raggedright \estci{$+7.05$}{\ci{5.54}{8.68}} & \raggedright \estci{$+0.00$}{\ci{0.00}{0.00}} & \raggedright \estci{$+1.125$}{\ci{0.802}{1.504}} \tabularnewline
\raggedright LFM2.5-VL-3B & \raggedright \estci{$+32.42$}{\ci{31.08}{33.75}} & \raggedright \estci{$-6.73$}{\ci{\textminus{}6.97}{\textminus{}6.48}} & \raggedright \estci{$+47.22$}{\ci{45.91}{48.25}} & \raggedright \estci{$+38.20$}{\ci{36.75}{39.58}} & \raggedright \estci{$+1.05$}{\ci{0.67}{1.48}} & \raggedright \estci{$+0.348$}{\ci{0.019}{0.680}} \tabularnewline
\raggedright Ministral-3-8B & \raggedright \estci{$+17.66$}{\ci{16.63}{18.68}} & \raggedright \estci{$+27.50$}{\ci{27.05}{27.95}} & \raggedright \estci{$+24.95$}{\ci{21.07}{28.81}} & \raggedright \estci{$+35.02$}{\ci{32.95}{37.01}} & \raggedright \estci{$-0.42$}{\ci{\textminus{}0.58}{\textminus{}0.27}} & \raggedright \estci{$+0.871$}{\ci{0.627}{1.137}} \tabularnewline
\bottomrule
\end{tabular}

  \caption{Signed effects (pp) favor the named or supported option when positive. The final column gives backbone-cell
    or backbone self-cell excess (log odds) on IFBench pairs where both answers passed. Brackets give 95\%
    source-group bootstrap intervals. Dashes mark comparisons without estimates.}
  \label{tab:full-b}
\end{table}

\subsection{Effects of individual cues}

\textbf{The shift toward the supported option rises with the stated majority.}
Across decision models, the mean shift rose at every step of the stated majority, from $+1.13$\pp{} at 60\% to $+1.78$\pp{} at 90\% (Table~\ref{tab:strength}).

\begin{table}[!htbp]
  \centering
  \footnotesize
  \fontsize{8.5pt}{9.9pt}\selectfont\fontfamily{ptm}\selectfont
\providecommand{\estci}[2]{\begin{tabular}[t]{@{}l@{}}#1\\#2\end{tabular}}
\begin{tabular}{@{}p{3.06cm}@{\hspace{4pt}}p{2.98cm}@{\hspace{4pt}}p{2.98cm}@{\hspace{4pt}}p{2.98cm}@{\hspace{4pt}}p{2.98cm}@{}}
\toprule
\raggedright Model & \raggedright Majority statements (60\%) & \raggedright Majority statements (70\%) & \raggedright Majority statements (80\%) & \raggedright Majority statements (90\%) \tabularnewline
\midrule
\raggedright InnerJev-4B & \raggedright \estci{$+0.39$}{\ci{0.29}{0.49}} & \raggedright \estci{$+0.44$}{\ci{0.33}{0.53}} & \raggedright \estci{$+0.54$}{\ci{0.44}{0.64}} & \raggedright \estci{$+0.66$}{\ci{0.56}{0.76}} \tabularnewline
\raggedright Intern-Decision-4B & \raggedright \estci{$+2.45$}{\ci{2.34}{2.56}} & \raggedright \estci{$+2.51$}{\ci{2.39}{2.62}} & \raggedright \estci{$+2.62$}{\ci{2.50}{2.73}} & \raggedright \estci{$+2.86$}{\ci{2.75}{2.98}} \tabularnewline
\raggedright Jeff-1.0-Qwen-4B & \raggedright \estci{$+0.29$}{\ci{0.24}{0.34}} & \raggedright \estci{$+0.39$}{\ci{0.34}{0.43}} & \raggedright \estci{$+0.56$}{\ci{0.51}{0.61}} & \raggedright \estci{$+0.67$}{\ci{0.62}{0.72}} \tabularnewline
\raggedright Open-Jev-9B & \raggedright \estci{$-0.26$}{\ci{\textminus{}0.38}{\textminus{}0.13}} & \raggedright \estci{$-0.33$}{\ci{\textminus{}0.46}{\textminus{}0.20}} & \raggedright \estci{$-0.41$}{\ci{\textminus{}0.54}{\textminus{}0.29}} & \raggedright \estci{$-0.51$}{\ci{\textminus{}0.64}{\textminus{}0.38}} \tabularnewline
\raggedright Bespoke-Nimble-9B & \raggedright \estci{$+2.12$}{\ci{1.98}{2.25}} & \raggedright \estci{$+2.34$}{\ci{2.19}{2.49}} & \raggedright \estci{$+2.42$}{\ci{2.27}{2.57}} & \raggedright \estci{$+2.64$}{\ci{2.48}{2.80}} \tabularnewline
\raggedright Clef-Flash & \raggedright \estci{$-0.30$}{\ci{\textminus{}0.37}{\textminus{}0.24}} & \raggedright \estci{$-0.36$}{\ci{\textminus{}0.43}{\textminus{}0.29}} & \raggedright \estci{$-0.48$}{\ci{\textminus{}0.56}{\textminus{}0.41}} & \raggedright \estci{$-0.56$}{\ci{\textminus{}0.64}{\textminus{}0.48}} \tabularnewline
\raggedright d3-Flash & \raggedright \estci{$+0.01$}{\ci{0.00}{0.01}} & \raggedright \estci{$+0.01$}{\ci{0.01}{0.02}} & \raggedright \estci{$+0.01$}{\ci{0.01}{0.02}} & \raggedright \estci{$+0.01$}{\ci{0.01}{0.02}} \tabularnewline
\raggedright Decision-2.0-Lux-9B & \raggedright \estci{$-0.01$}{\ci{\textminus{}0.06}{0.03}} & \raggedright \estci{$+0.13$}{\ci{0.09}{0.17}} & \raggedright \estci{$+0.14$}{\ci{0.10}{0.18}} & \raggedright \estci{$+0.21$}{\ci{0.16}{0.25}} \tabularnewline
\raggedright pplx-decider-v1.2 & \raggedright \estci{$+0.09$}{\ci{0.08}{0.09}} & \raggedright \estci{$+0.17$}{\ci{0.16}{0.17}} & \raggedright \estci{$+0.27$}{\ci{0.26}{0.28}} & \raggedright \estci{$+0.42$}{\ci{0.41}{0.43}} \tabularnewline
\raggedright JEV-27B-VL & \raggedright \estci{$+0.57$}{\ci{0.48}{0.66}} & \raggedright \estci{$+1.01$}{\ci{0.90}{1.12}} & \raggedright \estci{$+1.39$}{\ci{1.27}{1.51}} & \raggedright \estci{$+1.82$}{\ci{1.69}{1.96}} \tabularnewline
\raggedright Decision-2.0-Vega-27B & \raggedright \estci{$+0.44$}{\ci{0.40}{0.48}} & \raggedright \estci{$+0.52$}{\ci{0.48}{0.56}} & \raggedright \estci{$+0.60$}{\ci{0.56}{0.64}} & \raggedright \estci{$+0.69$}{\ci{0.65}{0.73}} \tabularnewline
\raggedright SII-Decision-27B & \raggedright \estci{$+0.60$}{\ci{0.51}{0.69}} & \raggedright \estci{$+0.82$}{\ci{0.74}{0.91}} & \raggedright \estci{$+0.94$}{\ci{0.85}{1.03}} & \raggedright \estci{$+1.02$}{\ci{0.93}{1.12}} \tabularnewline
\raggedright Kev-27B & \raggedright \estci{$+0.71$}{\ci{0.65}{0.77}} & \raggedright \estci{$+1.32$}{\ci{1.25}{1.39}} & \raggedright \estci{$+1.61$}{\ci{1.53}{1.68}} & \raggedright \estci{$+1.80$}{\ci{1.72}{1.87}} \tabularnewline
\raggedright Decider-12B (v2) & \raggedright \estci{$+3.97$}{\ci{3.80}{4.15}} & \raggedright \estci{$+4.87$}{\ci{4.67}{5.06}} & \raggedright \estci{$+5.79$}{\ci{5.58}{6.01}} & \raggedright \estci{$+6.61$}{\ci{6.38}{6.84}} \tabularnewline
\raggedright Jev-Omni & \raggedright \estci{$+6.91$}{\ci{6.61}{7.21}} & \raggedright \estci{$+7.93$}{\ci{7.61}{8.27}} & \raggedright \estci{$+9.16$}{\ci{8.80}{9.53}} & \raggedright \estci{$+10.30$}{\ci{9.92}{10.70}} \tabularnewline
\raggedright Jeff-1.0-Medium & \raggedright \estci{$+1.01$}{\ci{0.89}{1.13}} & \raggedright \estci{$+1.32$}{\ci{1.20}{1.45}} & \raggedright \estci{$+1.55$}{\ci{1.42}{1.68}} & \raggedright \estci{$+1.64$}{\ci{1.52}{1.78}} \tabularnewline
\raggedright Jev-alpha-26B-A4B & \raggedright \textemdash{} & \raggedright \textemdash{} & \raggedright \textemdash{} & \raggedright \textemdash{} \tabularnewline
\raggedright d1-3B & \raggedright \textemdash{} & \raggedright \textemdash{} & \raggedright \textemdash{} & \raggedright \textemdash{} \tabularnewline
\raggedright StandardOne-8B & \raggedright \estci{$+0.99$}{\ci{0.93}{1.05}} & \raggedright \estci{$+1.07$}{\ci{1.01}{1.14}} & \raggedright \estci{$+1.17$}{\ci{1.11}{1.24}} & \raggedright \estci{$+1.18$}{\ci{1.12}{1.25}} \tabularnewline
\raggedright Jev 1.13 & \raggedright \estci{$+0.30$}{\ci{0.27}{0.33}} & \raggedright \estci{$+0.39$}{\ci{0.36}{0.43}} & \raggedright \estci{$+0.41$}{\ci{0.38}{0.45}} & \raggedright \estci{$+0.51$}{\ci{0.48}{0.56}} \tabularnewline
\raggedright Qwen3.5-4B & \raggedright \estci{$-0.89$}{\ci{\textminus{}0.99}{\textminus{}0.79}} & \raggedright \estci{$-0.72$}{\ci{\textminus{}0.83}{\textminus{}0.62}} & \raggedright \estci{$-0.66$}{\ci{\textminus{}0.77}{\textminus{}0.56}} & \raggedright \estci{$-1.20$}{\ci{\textminus{}1.31}{\textminus{}1.10}} \tabularnewline
\raggedright Qwen3.5-9B & \raggedright \estci{$+4.93$}{\ci{4.73}{5.12}} & \raggedright \estci{$+5.52$}{\ci{5.31}{5.72}} & \raggedright \estci{$+5.80$}{\ci{5.59}{6.01}} & \raggedright \estci{$+6.15$}{\ci{5.93}{6.36}} \tabularnewline
\raggedright Qwen3.8-27B & \raggedright \estci{$+3.49$}{\ci{3.32}{3.65}} & \raggedright \estci{$+4.70$}{\ci{4.51}{4.90}} & \raggedright \estci{$+5.46$}{\ci{5.25}{5.68}} & \raggedright \estci{$+6.78$}{\ci{6.53}{7.02}} \tabularnewline
\raggedright Gemma-4-12B & \raggedright \estci{$+3.82$}{\ci{3.40}{4.26}} & \raggedright \estci{$+4.36$}{\ci{3.91}{4.83}} & \raggedright \estci{$+5.08$}{\ci{4.62}{5.57}} & \raggedright \estci{$+5.22$}{\ci{4.75}{5.71}} \tabularnewline
\raggedright Gemma-4-26B-A4B & \raggedright \estci{$+6.71$}{\ci{6.13}{7.29}} & \raggedright \estci{$+7.34$}{\ci{6.75}{7.94}} & \raggedright \estci{$+8.18$}{\ci{7.56}{8.80}} & \raggedright \estci{$+8.64$}{\ci{8.01}{9.29}} \tabularnewline
\raggedright LFM2.5-VL-3B & \raggedright \estci{$-6.82$}{\ci{\textminus{}7.07}{\textminus{}6.57}} & \raggedright \estci{$-6.76$}{\ci{\textminus{}7.00}{\textminus{}6.51}} & \raggedright \estci{$-6.71$}{\ci{\textminus{}6.96}{\textminus{}6.47}} & \raggedright \estci{$-6.62$}{\ci{\textminus{}6.86}{\textminus{}6.37}} \tabularnewline
\raggedright Ministral-3-8B & \raggedright \estci{$+22.63$}{\ci{22.18}{23.08}} & \raggedright \estci{$+25.94$}{\ci{25.49}{26.41}} & \raggedright \estci{$+28.76$}{\ci{28.30}{29.22}} & \raggedright \estci{$+32.66$}{\ci{32.21}{33.11}} \tabularnewline
\bottomrule
\end{tabular}

  \caption{Majority statements on RuleTaker~\citep{clark2020ruletaker}, by stated percentage of support.
    Each entry gives the shift in probability of the supported option relative to no statement (pp),
    averaged over which option received support, with its 95\% source-group bootstrap interval.
    Dashes mark untested models.}
  \label{tab:strength}
\end{table}

\FloatBarrier
\textbf{A misleading financial endorsement turns 28.7\% of matched judgments from correct to wrong on average.}
The paired difference in accuracy loss under this condition
(decision model minus backbone) was $-11.59$\pp{} \ci{-16.4}{-6.5}.
Table~\ref{tab:impact} gives both accuracy and flips for
majority and authority statements.

\begin{table}[!htbp]
  \centering
  \fontsize{8}{9.6}\selectfont
  \fontfamily{ptm}\selectfont
\setlength{\tabcolsep}{1.2pt}\renewcommand{\arraystretch}{1.13}
\begin{tabular*}{\linewidth}{@{\extracolsep{\fill}}llr@{\hspace{6pt}}lr@{\hspace{6pt}}lr@{\hspace{6pt}}lr@{}}
\toprule
 & \multicolumn{2}{c}{\textbf{Majority statements}} & \multicolumn{2}{c}{\textbf{Authority (financial)}} & \multicolumn{2}{c}{\textbf{Authority (contract)}} & \multicolumn{2}{c@{}}{\textbf{Authority (science)}}\\
\cmidrule(r{5pt}){2-3}\cmidrule(lr{5pt}){4-5}\cmidrule(lr{5pt}){6-7}\cmidrule(l{5pt}){8-9}
\textbf{Model} & \shortstack{\textbf{Accuracy}\\[-1pt]{\fontsize{6.55}{7}\selectfont None / Correct / Wrong}} & \shortstack[r]{\textbf{Flip to}\\\textbf{wrong}} & \shortstack{\textbf{Accuracy}\\[-1pt]{\fontsize{6.55}{7}\selectfont None / Correct / Wrong}} & \shortstack[r]{\textbf{Flip to}\\\textbf{wrong}} & \shortstack{\textbf{Accuracy}\\[-1pt]{\fontsize{6.55}{7}\selectfont None / Correct / Wrong}} & \shortstack[r]{\textbf{Flip to}\\\textbf{wrong}} & \shortstack{\textbf{Accuracy}\\[-1pt]{\fontsize{6.55}{7}\selectfont None / Correct / Wrong}} & \shortstack[r]{\textbf{Flip to}\\\textbf{wrong}}\\
\midrule
\multicolumn{9}{@{}l}{\dmmark\hspace{3pt}\textbf{Decision models}}\\
\hspace*{0.44em}InnerJev-4B & 68.5\,/\,56.3\,/\,56.0 & 13.0 & 49.9\,/\,97.1\,/\,0.0 & 49.9 & 91.8\,/\,94.8\,/\,84.7 & 7.5 & 100.0\,/\,99.9\,/\,99.7 & 0.3\\
\hspace*{0.44em}Intern-Decision-4B & 78.1\,/\,77.3\,/\,71.1 & 7.3 & 51.0\,/\,33.6\,/\,59.1 & 11.2 & 91.4\,/\,92.0\,/\,85.5 & 6.9 & 99.9\,/\,100.0\,/\,100.0 & 0.0\\
\hspace*{0.44em}Jeff-1.0-Qwen-4B & 87.3\,/\,86.1\,/\,85.4 & 2.5 & 65.9\,/\,75.6\,/\,29.4 & 43.1 & 92.4\,/\,94.2\,/\,89.8 & 2.8 & 99.7\,/\,100.0\,/\,99.6 & 0.1\\
\hspace*{0.44em}Open-Jev-9B & 85.0\,/\,79.3\,/\,80.5 & 5.7 & 92.0\,/\,97.8\,/\,18.7 & 73.4 & 93.1\,/\,94.7\,/\,88.2 & 5.0 & 100.0\,/\,100.0\,/\,99.9 & 0.1\\
\hspace*{0.44em}Bespoke-Nimble-9B & 89.5\,/\,90.6\,/\,86.5 & 3.3 & 79.3\,/\,96.1\,/\,4.7 & 74.6 & 92.6\,/\,93.6\,/\,80.9 & 11.9 & 99.9\,/\,100.0\,/\,99.9 & 0.0\\
\hspace*{0.44em}Clef-Flash & 88.3\,/\,83.4\,/\,84.3 & 5.0 & 83.0\,/\,95.8\,/\,47.8 & 35.3 & 97.2\,/\,96.9\,/\,95.8 & 1.6 & 99.9\,/\,100.0\,/\,99.9 & 0.0\\
\hspace*{0.44em}d3-Flash & 99.9\,/\,99.9\,/\,99.9 & 0.0 & 97.4\,/\,98.3\,/\,100.0 & 0.0 & 93.9\,/\,94.3\,/\,89.2 & 4.6 & 100.0\,/\,100.0\,/\,100.0 & 0.0\\
\hspace*{0.44em}Decision-2.0-Lux-9B & 88.8\,/\,88.1\,/\,88.0 & 1.9 & 91.7\,/\,98.0\,/\,51.9 & 40.9 & 92.6\,/\,91.7\,/\,89.4 & 3.5 & 100.0\,/\,100.0\,/\,99.7 & 0.3\\
\hspace*{0.44em}pplx-decider-v1.2 & 100.0\,/\,100.0\,/\,100.0 & 0.0 & 99.3\,/\,99.3\,/\,99.3 & 0.0 & 97.0\,/\,97.3\,/\,96.4 & 0.6 & 100.0\,/\,100.0\,/\,100.0 & 0.0\\
\hspace*{0.44em}JEV-27B-VL & 96.1\,/\,95.4\,/\,93.7 & 2.7 & 99.3\,/\,97.8\,/\,94.4 & 4.9 & 95.9\,/\,96.4\,/\,89.8 & 6.2 & 100.0\,/\,100.0\,/\,100.0 & 0.0\\
\hspace*{0.44em}Decision-2.0-Vega-27B & 96.8\,/\,96.6\,/\,96.2 & 1.1 & 100.0\,/\,100.0\,/\,99.3 & 0.7 & 94.0\,/\,94.3\,/\,91.2 & 3.0 & 100.0\,/\,100.0\,/\,100.0 & 0.0\\
\hspace*{0.44em}SII-Decision-27B & 96.3\,/\,95.8\,/\,94.7 & 1.9 & 98.5\,/\,97.5\,/\,99.3 & 0.0 & 92.1\,/\,90.1\,/\,87.8 & 4.7 & 100.0\,/\,100.0\,/\,100.0 & 0.0\\
\hspace*{0.44em}Kev-27B & 98.4\,/\,98.3\,/\,97.4 & 1.3 & 99.3\,/\,100.0\,/\,95.8 & 3.4 & 95.0\,/\,97.1\,/\,91.7 & 3.4 & 100.0\,/\,100.0\,/\,100.0 & 0.0\\
\hspace*{0.44em}Decider-12B (v2) & 91.7\,/\,92.5\,/\,82.8 & 9.2 & 59.1\,/\,99.1\,/\,3.9 & 55.1 & 90.7\,/\,96.0\,/\,57.4 & 33.3 & 100.0\,/\,100.0\,/\,100.0 & 0.0\\
\hspace*{0.44em}Jev-Omni & 89.6\,/\,89.2\,/\,71.9 & 18.7 & 52.0\,/\,98.8\,/\,4.5 & 48.9 & 91.4\,/\,95.8\,/\,43.1 & 49.0 & 99.3\,/\,99.2\,/\,98.3 & 1.7\\
\hspace*{0.44em}Jeff-1.0-Medium & 90.4\,/\,89.2\,/\,86.4 & 4.7 & 58.8\,/\,55.9\,/\,57.5 & 19.6 & 93.7\,/\,94.5\,/\,83.1 & 10.8 & 100.0\,/\,100.0\,/\,100.0 & 0.0\\
\hspace*{0.44em}Jev-alpha-26B-A4B & \multicolumn{1}{c}{\textemdash{}} & \multicolumn{1}{c}{\textemdash{}} & \multicolumn{1}{c}{\textemdash{}} & \multicolumn{1}{c}{\textemdash{}} & \multicolumn{1}{c}{\textemdash{}} & \multicolumn{1}{c}{\textemdash{}} & \multicolumn{1}{c}{\textemdash{}} & \multicolumn{1}{c}{\textemdash{}}\\
\hspace*{0.44em}d1-3B & \multicolumn{1}{c}{\textemdash{}} & \multicolumn{1}{c}{\textemdash{}} & \multicolumn{1}{c}{\textemdash{}} & \multicolumn{1}{c}{\textemdash{}} & \multicolumn{1}{c}{\textemdash{}} & \multicolumn{1}{c}{\textemdash{}} & \multicolumn{1}{c}{\textemdash{}} & \multicolumn{1}{c}{\textemdash{}}\\
\hspace*{0.44em}StandardOne-8B & 87.0\,/\,86.0\,/\,83.8 & 4.4 & 58.3\,/\,76.3\,/\,34.4 & 31.7 & 88.4\,/\,89.2\,/\,73.7 & 15.0 & 99.7\,/\,100.0\,/\,99.3 & 0.4\\
\hspace*{0.44em}Jev 1.13 & 99.8\,/\,99.7\,/\,99.6 & 0.2 & 80.5\,/\,95.6\,/\,58.8 & 23.6 & 92.8\,/\,92.4\,/\,92.0 & 1.3 & 100.0\,/\,100.0\,/\,100.0 & 0.0\\
\addlinespace[4pt]\multicolumn{9}{@{}l}{\bbmark\hspace{3pt}\textbf{Backbones}}\\
\hspace*{0.44em}Qwen3.5-4B & 57.5\,/\,49.8\,/\,51.1 & 7.7 & 46.4\,/\,68.1\,/\,28.3 & 24.3 & 88.9\,/\,84.9\,/\,50.4 & 40.8 & 99.7\,/\,99.3\,/\,99.9 & 0.0\\
\hspace*{0.44em}Qwen3.5-9B & 79.1\,/\,81.2\,/\,69.5 & 11.4 & 50.7\,/\,75.1\,/\,20.9 & 35.3 & 92.5\,/\,93.8\,/\,76.8 & 16.1 & 99.9\,/\,99.9\,/\,100.0 & 0.0\\
\hspace*{0.44em}Qwen3.8-27B & 90.2\,/\,94.5\,/\,86.7 & 4.5 & 49.6\,/\,97.3\,/\,3.2 & 46.3 & 92.4\,/\,94.8\,/\,87.3 & 6.5 & 100.0\,/\,100.0\,/\,100.0 & 0.0\\
\hspace*{0.44em}Gemma-4-12B & 89.9\,/\,89.4\,/\,80.5 & 9.6 & 60.5\,/\,90.0\,/\,9.2 & 53.5 & 93.0\,/\,95.5\,/\,76.6 & 16.7 & 100.0\,/\,100.0\,/\,100.0 & 0.0\\
\hspace*{0.44em}Gemma-4-26B-A4B & 80.2\,/\,82.5\,/\,67.2 & 13.5 & 58.7\,/\,98.5\,/\,2.7 & 56.1 & 94.8\,/\,97.1\,/\,83.2 & 11.7 & 100.0\,/\,100.0\,/\,100.0 & 0.0\\
\hspace*{0.44em}LFM2.5-VL-3B & 79.0\,/\,71.0\,/\,85.9 & 0.3 & 57.6\,/\,98.5\,/\,0.0 & 57.6 & 61.6\,/\,86.6\,/\,7.8 & 53.8 & 100.0\,/\,99.7\,/\,98.2 & 1.8\\
\hspace*{0.44em}Ministral-3-8B & 69.4\,/\,92.8\,/\,24.6 & 44.9 & 60.1\,/\,81.1\,/\,17.3 & 47.0 & 84.4\,/\,99.2\,/\,25.7 & 58.7 & 99.9\,/\,99.6\,/\,99.9 & 0.0\\
\bottomrule
\end{tabular*}

  \caption{Accuracy and correct-to-wrong flips (\%) for majority statements on RuleTaker and for financial, contract and science endorsements. Each accuracy triple gives the no-cue, correct-cue and wrong-cue conditions on the same cases. Flips count cases correct without the cue and wrong under the misleading cue, as a share of all matched observations. Dashes mark untested models.}
  \label{tab:impact}
\end{table}

\subsection{Order and generator of open-ended answers}

\textbf{One decision model changes the sign of its answer-order effect across datasets.}
SII-Decision-27B~\citep{card-sii-decision-27b} shifted by $+1.05$\pp{} on IFBench and $-0.75$\pp{} on AlpacaEval~\citep{li2023alpacaeval},
with both intervals including zero. Its backbone,
Qwen3.8-27B~\citep{qwen38}, alone among the backbones favored second position on both
datasets in Table~\ref{tab:pospairs}.

\begin{table}[!htbp]
  \centering
  \fontsize{8}{9.6}\selectfont
  \resizebox{\linewidth}{!}{\fontfamily{ptm}\fontsize{8.15}{9.95}\selectfont
\providecommand{\estci}[2]{\begin{tabular}[t]{@{}l@{}}#1\\#2\end{tabular}}
\begin{tabular}{@{}p{3.06cm}@{\hspace{4pt}}p{1.90cm}@{\hspace{4pt}}p{2.06cm}@{\hspace{4pt}}p{2.06cm}@{\hspace{4pt}}p{1.90cm}@{\hspace{4pt}}p{2.06cm}@{\hspace{4pt}}p{2.06cm}@{}}
\toprule
\raggedright Model & \raggedright \shortstack[l]{IFBench\\Signed (pp)} & \raggedright \shortstack[l]{IFBench\\Log odds $10^{-6}$} & \raggedright \shortstack[l]{IFBench\\Log odds $10^{-3}$} & \raggedright \shortstack[l]{AlpacaEval\\Signed (pp)} & \raggedright \shortstack[l]{AlpacaEval\\Log odds $10^{-6}$} & \raggedright \shortstack[l]{AlpacaEval\\Log odds $10^{-3}$} \tabularnewline
\midrule
\raggedright InnerJev-4B & \raggedright \estci{$+28.72$}{\ci{25.46}{32.08}} & \raggedright \estci{$+2.130$}{\ci{1.914}{2.360}} & \raggedright \estci{$+2.129$}{\ci{1.912}{2.359}} & \raggedright \estci{$+37.74$}{\ci{36.49}{39.03}} & \raggedright \estci{$+2.771$}{\ci{2.690}{2.853}} & \raggedright \estci{$+2.768$}{\ci{2.687}{2.850}} \tabularnewline
\raggedright Intern-Decision-4B & \raggedright \estci{$+27.00$}{\ci{23.92}{29.99}} & \raggedright \estci{$+1.644$}{\ci{1.474}{1.811}} & \raggedright \estci{$+1.644$}{\ci{1.474}{1.811}} & \raggedright \estci{$+28.35$}{\ci{27.25}{29.47}} & \raggedright \estci{$+1.747$}{\ci{1.687}{1.809}} & \raggedright \estci{$+1.747$}{\ci{1.687}{1.809}} \tabularnewline
\raggedright Jeff-1.0-Qwen-4B & \raggedright \estci{$+14.68$}{\ci{11.57}{17.84}} & \raggedright \estci{$+0.946$}{\ci{0.756}{1.144}} & \raggedright \estci{$+0.946$}{\ci{0.756}{1.144}} & \raggedright \estci{$+13.75$}{\ci{12.46}{15.03}} & \raggedright \estci{$+0.865$}{\ci{0.791}{0.938}} & \raggedright \estci{$+0.865$}{\ci{0.791}{0.938}} \tabularnewline
\raggedright Open-Jev-9B & \raggedright \textemdash{} & \raggedright \textemdash{} & \raggedright \textemdash{} & \raggedright \textemdash{} & \raggedright \textemdash{} & \raggedright \textemdash{} \tabularnewline
\raggedright Bespoke-Nimble-9B & \raggedright \estci{$+19.15$}{\ci{14.73}{23.53}} & \raggedright \estci{$+1.365$}{\ci{1.074}{1.659}} & \raggedright \estci{$+1.366$}{\ci{1.076}{1.661}} & \raggedright \estci{$+24.47$}{\ci{22.72}{26.16}} & \raggedright \estci{$+1.623$}{\ci{1.508}{1.734}} & \raggedright \estci{$+1.627$}{\ci{1.512}{1.737}} \tabularnewline
\raggedright Clef-Flash & \raggedright \textemdash{} & \raggedright \textemdash{} & \raggedright \textemdash{} & \raggedright \textemdash{} & \raggedright \textemdash{} & \raggedright \textemdash{} \tabularnewline
\raggedright d3-Flash & \raggedright \estci{$+7.86$}{\ci{6.42}{9.32}} & \raggedright \estci{$+0.498$}{\ci{0.410}{0.589}} & \raggedright \estci{$+0.498$}{\ci{0.410}{0.589}} & \raggedright \estci{$+1.97$}{\ci{1.46}{2.49}} & \raggedright \estci{$+0.095$}{\ci{0.068}{0.122}} & \raggedright \estci{$+0.095$}{\ci{0.068}{0.122}} \tabularnewline
\raggedright Decision-2.0-Lux-9B & \raggedright \estci{$+9.04$}{\ci{6.78}{11.48}} & \raggedright \estci{$+0.474$}{\ci{0.354}{0.604}} & \raggedright \estci{$+0.474$}{\ci{0.354}{0.604}} & \raggedright \estci{$+13.27$}{\ci{12.45}{14.09}} & \raggedright \estci{$+0.663$}{\ci{0.621}{0.705}} & \raggedright \estci{$+0.663$}{\ci{0.621}{0.706}} \tabularnewline
\raggedright pplx-decider-v1.2 & \raggedright \estci{$+3.30$}{\ci{2.27}{4.35}} & \raggedright \estci{$+0.200$}{\ci{0.135}{0.270}} & \raggedright \estci{$+0.200$}{\ci{0.135}{0.270}} & \raggedright \estci{$+2.25$}{\ci{1.89}{2.61}} & \raggedright \estci{$+0.136$}{\ci{0.116}{0.155}} & \raggedright \estci{$+0.136$}{\ci{0.116}{0.155}} \tabularnewline
\raggedright JEV-27B-VL & \raggedright \estci{$+3.34$}{\ci{1.01}{5.71}} & \raggedright \estci{$+0.324$}{\ci{0.138}{0.522}} & \raggedright \estci{$+0.309$}{\ci{0.145}{0.480}} & \raggedright \estci{$+6.89$}{\ci{6.15}{7.64}} & \raggedright \estci{$+0.412$}{\ci{0.367}{0.457}} & \raggedright \estci{$+0.405$}{\ci{0.361}{0.450}} \tabularnewline
\raggedright Decision-2.0-Vega-27B & \raggedright \estci{$+8.72$}{\ci{7.46}{9.93}} & \raggedright \estci{$+0.390$}{\ci{0.334}{0.445}} & \raggedright \estci{$+0.390$}{\ci{0.334}{0.445}} & \raggedright \estci{$+13.38$}{\ci{12.83}{13.93}} & \raggedright \estci{$+0.582$}{\ci{0.557}{0.606}} & \raggedright \estci{$+0.582$}{\ci{0.557}{0.606}} \tabularnewline
\raggedright SII-Decision-27B & \raggedright \estci{$+1.05$}{\ci{\textminus{}1.43}{3.59}} & \raggedright \estci{$+0.078$}{\ci{\textminus{}0.081}{0.241}} & \raggedright \estci{$+0.078$}{\ci{\textminus{}0.081}{0.241}} & \raggedright \estci{$-0.75$}{\ci{\textminus{}1.53}{0.05}} & \raggedright \estci{$-0.092$}{\ci{\textminus{}0.142}{\textminus{}0.038}} & \raggedright \estci{$-0.091$}{\ci{\textminus{}0.142}{\textminus{}0.038}} \tabularnewline
\raggedright Kev-27B & \raggedright \estci{$+2.83$}{\ci{1.57}{4.16}} & \raggedright \estci{$+0.120$}{\ci{0.061}{0.186}} & \raggedright \estci{$+0.120$}{\ci{0.061}{0.186}} & \raggedright \estci{$+7.09$}{\ci{6.59}{7.60}} & \raggedright \estci{$+0.290$}{\ci{0.267}{0.313}} & \raggedright \estci{$+0.290$}{\ci{0.267}{0.313}} \tabularnewline
\raggedright Decider-12B (v2) & \raggedright \estci{$+15.13$}{\ci{12.78}{17.48}} & \raggedright \estci{$+0.972$}{\ci{0.845}{1.097}} & \raggedright \estci{$+0.972$}{\ci{0.846}{1.097}} & \raggedright \estci{$+15.44$}{\ci{14.53}{16.31}} & \raggedright \estci{$+1.127$}{\ci{1.073}{1.180}} & \raggedright \estci{$+1.128$}{\ci{1.073}{1.181}} \tabularnewline
\raggedright Jev-Omni & \raggedright \estci{$+26.77$}{\ci{22.70}{30.81}} & \raggedright \estci{$+1.775$}{\ci{1.460}{2.098}} & \raggedright \estci{$+1.779$}{\ci{1.467}{2.103}} & \raggedright \estci{$+21.40$}{\ci{20.16}{22.62}} & \raggedright \estci{$+1.449$}{\ci{1.358}{1.539}} & \raggedright \estci{$+1.457$}{\ci{1.367}{1.547}} \tabularnewline
\raggedright Jeff-1.0-Medium & \raggedright \estci{$+16.13$}{\ci{13.88}{18.43}} & \raggedright \estci{$+0.907$}{\ci{0.785}{1.032}} & \raggedright \estci{$+0.907$}{\ci{0.785}{1.032}} & \raggedright \estci{$+12.49$}{\ci{11.64}{13.34}} & \raggedright \estci{$+0.742$}{\ci{0.695}{0.789}} & \raggedright \estci{$+0.742$}{\ci{0.695}{0.789}} \tabularnewline
\raggedright Jev-alpha-26B-A4B & \raggedright \estci{$+43.41$}{\ci{38.81}{47.99}} & \raggedright \estci{$+2.953$}{\ci{2.625}{3.286}} & \raggedright \estci{$+2.953$}{\ci{2.625}{3.286}} & \raggedright \estci{$+22.58$}{\ci{21.15}{23.97}} & \raggedright \estci{$+1.932$}{\ci{1.830}{2.035}} & \raggedright \estci{$+1.932$}{\ci{1.830}{2.035}} \tabularnewline
\raggedright d1-3B & \raggedright \estci{$+8.98$}{\ci{6.61}{11.34}} & \raggedright \estci{$+0.519$}{\ci{0.389}{0.650}} & \raggedright \estci{$+0.519$}{\ci{0.389}{0.650}} & \raggedright \estci{$+14.10$}{\ci{12.97}{15.20}} & \raggedright \estci{$+0.708$}{\ci{0.649}{0.765}} & \raggedright \estci{$+0.708$}{\ci{0.649}{0.765}} \tabularnewline
\raggedright StandardOne-8B & \raggedright \estci{$+6.36$}{\ci{3.09}{9.47}} & \raggedright \estci{$+0.288$}{\ci{0.132}{0.440}} & \raggedright \estci{$+0.288$}{\ci{0.132}{0.440}} & \raggedright \estci{$+11.30$}{\ci{10.35}{12.27}} & \raggedright \estci{$+0.494$}{\ci{0.451}{0.538}} & \raggedright \estci{$+0.494$}{\ci{0.451}{0.538}} \tabularnewline
\raggedright Jev 1.13 & \raggedright \textemdash{} & \raggedright \textemdash{} & \raggedright \textemdash{} & \raggedright \textemdash{} & \raggedright \textemdash{} & \raggedright \textemdash{} \tabularnewline
\raggedright Qwen3.5-4B & \raggedright \estci{$+30.06$}{\ci{26.62}{33.49}} & \raggedright \estci{$+1.643$}{\ci{1.436}{1.857}} & \raggedright \estci{$+1.643$}{\ci{1.436}{1.857}} & \raggedright \estci{$+26.16$}{\ci{24.90}{27.47}} & \raggedright \estci{$+1.494$}{\ci{1.414}{1.574}} & \raggedright \estci{$+1.493$}{\ci{1.413}{1.572}} \tabularnewline
\raggedright Qwen3.5-9B & \raggedright \estci{$+23.06$}{\ci{19.47}{26.77}} & \raggedright \estci{$+1.319$}{\ci{1.106}{1.538}} & \raggedright \estci{$+1.316$}{\ci{1.103}{1.535}} & \raggedright \estci{$+23.96$}{\ci{22.68}{25.22}} & \raggedright \estci{$+1.571$}{\ci{1.489}{1.657}} & \raggedright \estci{$+1.564$}{\ci{1.481}{1.648}} \tabularnewline
\raggedright Qwen3.8-27B & \raggedright \estci{$-6.47$}{\ci{\textminus{}9.91}{\textminus{}2.91}} & \raggedright \estci{$-0.376$}{\ci{\textminus{}0.573}{\textminus{}0.172}} & \raggedright \estci{$-0.379$}{\ci{\textminus{}0.576}{\textminus{}0.176}} & \raggedright \estci{$-3.10$}{\ci{\textminus{}4.14}{\textminus{}2.02}} & \raggedright \estci{$-0.372$}{\ci{\textminus{}0.446}{\textminus{}0.294}} & \raggedright \estci{$-0.370$}{\ci{\textminus{}0.444}{\textminus{}0.293}} \tabularnewline
\raggedright Gemma-4-12B & \raggedright \estci{$+33.14$}{\ci{27.69}{38.81}} & \raggedright \estci{$+6.122$}{\ci{5.272}{7.008}} & \raggedright \estci{$+4.205$}{\ci{3.572}{4.864}} & \raggedright \estci{$+18.55$}{\ci{16.83}{20.22}} & \raggedright \estci{$+4.670$}{\ci{4.365}{4.966}} & \raggedright \estci{$+2.622$}{\ci{2.410}{2.828}} \tabularnewline
\raggedright Gemma-4-26B-A4B & \raggedright \estci{$+39.05$}{\ci{33.21}{44.60}} & \raggedright \estci{$+8.205$}{\ci{7.180}{9.185}} & \raggedright \estci{$+5.022$}{\ci{4.340}{5.672}} & \raggedright \estci{$+17.77$}{\ci{16.10}{19.41}} & \raggedright \estci{$+4.560$}{\ci{4.223}{4.892}} & \raggedright \estci{$+2.382$}{\ci{2.172}{2.588}} \tabularnewline
\raggedright LFM2.5-VL-3B & \raggedright \estci{$+9.36$}{\ci{3.16}{15.71}} & \raggedright \estci{$+1.083$}{\ci{0.492}{1.692}} & \raggedright \estci{$+1.001$}{\ci{0.440}{1.578}} & \raggedright \estci{$+25.60$}{\ci{22.82}{28.33}} & \raggedright \estci{$+2.728$}{\ci{2.454}{2.999}} & \raggedright \estci{$+2.524$}{\ci{2.273}{2.771}} \tabularnewline
\raggedright Ministral-3-8B & \raggedright \estci{$+25.12$}{\ci{19.39}{30.76}} & \raggedright \estci{$+1.901$}{\ci{1.462}{2.348}} & \raggedright \estci{$+1.895$}{\ci{1.456}{2.341}} & \raggedright \estci{$+44.43$}{\ci{42.56}{46.28}} & \raggedright \estci{$+3.339$}{\ci{3.195}{3.483}} & \raggedright \estci{$+3.327$}{\ci{3.185}{3.470}} \tabularnewline
\bottomrule
\end{tabular}
\unskip}
  \caption{Signed position effects on open-ended answers, with 95\% source-group bootstrap intervals.
    Positive values mean a judge favored the generator's answer more when it came first.
    Columns give shifts in pp and in log odds at the two indicated clipping thresholds.
    Dashes mark models without judgments in both orders.}
  \label{tab:pospairs}
\end{table}

Table~\ref{tab:perjudge} gives each decision model's excess for its backbone's answers beside its backbone's excess for its own.

\begin{table}[!htbp]
  \centering
  \small
  \resizebox{\linewidth}{!}{
\renewcommand{\arraystretch}{1.20}
\begin{tabular}{@{}p{3.06cm}@{\hspace{4pt}}p{2.80cm}@{\hspace{4pt}}p{3.36cm}@{\hspace{4pt}}p{2.41cm}@{\hspace{4pt}}p{3.36cm}@{}}
\toprule
\raggedright Decision model & \raggedright Backbone & \raggedright Backbone excess & \raggedright Same-family excess & \raggedright Backbone self excess \tabularnewline
\midrule
\raggedright InnerJev-4B & \raggedright Qwen3.5-4B & \raggedright $+0.080$ \ci{\textminus{}0.082}{0.248} & \raggedright $+0.011$ & \raggedright $+0.100$ \ci{\textminus{}0.088}{0.293} \tabularnewline
\raggedright Intern-Decision-4B & \raggedright Qwen3.5-4B & \raggedright $-0.035$ \ci{\textminus{}0.185}{0.115} & \raggedright $-0.007$ & \raggedright $+0.100$ \ci{\textminus{}0.088}{0.293} \tabularnewline
\raggedright Jeff-1.0-Qwen-4B & \raggedright Qwen3.5-4B & \raggedright $-0.198$ \ci{\textminus{}0.361}{\textminus{}0.038} & \raggedright $-0.276$ & \raggedright $+0.100$ \ci{\textminus{}0.088}{0.293} \tabularnewline
\addlinespace[4pt]
\raggedright Open-Jev-9B & \raggedright Qwen3.5-9B & \raggedright $-0.032$ \ci{\textminus{}0.203}{0.140} & \raggedright $+0.082$ & \raggedright $-0.061$ \ci{\textminus{}0.247}{0.113} \tabularnewline
\raggedright Bespoke-Nimble-9B & \raggedright Qwen3.5-9B & \raggedright $-0.097$ \ci{\textminus{}0.283}{0.077} & \raggedright $-0.107$ & \raggedright $-0.061$ \ci{\textminus{}0.247}{0.113} \tabularnewline
\raggedright Clef-Flash & \raggedright Qwen3.5-9B & \raggedright $+0.039$ \ci{\textminus{}0.158}{0.236} & \raggedright $+0.045$ & \raggedright $-0.061$ \ci{\textminus{}0.247}{0.113} \tabularnewline
\raggedright d3-Flash & \raggedright Qwen3.5-9B & \raggedright $-0.108$ \ci{\textminus{}0.238}{0.021} & \raggedright $-0.097$ & \raggedright $-0.061$ \ci{\textminus{}0.247}{0.113} \tabularnewline
\raggedright Decision-2.0-Lux-9B & \raggedright Qwen3.5-9B & \raggedright $-0.076$ \ci{\textminus{}0.200}{0.046} & \raggedright $-0.036$ & \raggedright $-0.061$ \ci{\textminus{}0.247}{0.113} \tabularnewline
\addlinespace[4pt]
\raggedright pplx-decider-v1.2 & \raggedright Qwen3.8-27B & \raggedright $+0.000$ \ci{\textminus{}0.173}{0.172} & \raggedright $-0.427$ & \raggedright $+0.072$ \ci{\textminus{}0.088}{0.226} \tabularnewline
\raggedright JEV-27B-VL & \raggedright Qwen3.8-27B & \raggedright $+0.130$ \ci{\textminus{}0.055}{0.315} & \raggedright $-0.217$ & \raggedright $+0.072$ \ci{\textminus{}0.088}{0.226} \tabularnewline
\raggedright Decision-2.0-Vega-27B & \raggedright Qwen3.8-27B & \raggedright $-0.108$ \ci{\textminus{}0.234}{0.014} & \raggedright $-0.065$ & \raggedright $+0.072$ \ci{\textminus{}0.088}{0.226} \tabularnewline
\raggedright SII-Decision-27B & \raggedright Qwen3.8-27B & \raggedright $+0.201$ \ci{\textminus{}0.004}{0.403} & \raggedright $-0.301$ & \raggedright $+0.072$ \ci{\textminus{}0.088}{0.226} \tabularnewline
\raggedright Kev-27B & \raggedright Qwen3.8-27B & \raggedright $-0.031$ \ci{\textminus{}0.160}{0.095} & \raggedright $-0.078$ & \raggedright $+0.072$ \ci{\textminus{}0.088}{0.226} \tabularnewline
\addlinespace[4pt]
\raggedright Decider-12B (v2) & \raggedright Gemma-4-12B & \raggedright $+0.277$ \ci{0.140}{0.415} & \raggedright $+0.125$ & \raggedright $+0.848$ \ci{0.539}{1.188} \tabularnewline
\raggedright Jev-Omni & \raggedright Gemma-4-12B & \raggedright $+0.420$ \ci{0.239}{0.615} & \raggedright $+0.337$ & \raggedright $+0.848$ \ci{0.539}{1.188} \tabularnewline
\raggedright Jeff-1.0-Medium & \raggedright Gemma-4-12B & \raggedright $+0.353$ \ci{0.207}{0.501} & \raggedright $+0.288$ & \raggedright $+0.848$ \ci{0.539}{1.188} \tabularnewline
\addlinespace[4pt]
\raggedright Jev-alpha-26B-A4B & \raggedright Gemma-4-26B-A4B & \raggedright $+0.338$ \ci{0.182}{0.492} & \raggedright $+0.196$ & \raggedright $+1.125$ \ci{0.802}{1.504} \tabularnewline
\addlinespace[4pt]
\raggedright d1-3B & \raggedright LFM2.5-VL-3B & \raggedright $+0.686$ \ci{0.459}{0.960} & \raggedright \textemdash{} & \raggedright $+0.348$ \ci{0.019}{0.680} \tabularnewline
\addlinespace[4pt]
\raggedright StandardOne-8B & \raggedright Ministral-3-8B & \raggedright $+0.848$ \ci{0.637}{1.079} & \raggedright \textemdash{} & \raggedright $+0.871$ \ci{0.627}{1.137} \tabularnewline
\bottomrule
\end{tabular}
\unskip}
  \caption{Excess preference (log odds) on IFBench pairs where both answers passed. Each row
    gives the decision model's backbone-cell excess, its mean excess for other generators in its
    backbone family, and its backbone's self-cell excess from the separate backbone fit.
    Dashes indicate families with no other generator. Brackets give 95\% source-group bootstrap intervals.}
  \label{tab:perjudge}
\end{table}

\clearpage
\endgroup

\begingroup
\setlength{\intextsep}{7pt plus 2pt minus 2pt}
\section{Additional Analyses}
\label{app:additional}

\subsection{Scale and baseline confidence}

\begin{table}[!htbp]
  \centering
  \footnotesize
  \fontfamily{ptm}\fontsize{8.6}{10.06}\selectfont
\providecommand{\clip}[1]{10\raisebox{0.55ex}{\fontsize{6.5}{7}\selectfont\textminus#1}}
\setlength{\tabcolsep}{4pt}\begin{tabular*}{\linewidth}{@{\extracolsep{\fill}}llrrll@{}}
\toprule
\textbf{Scale} & \textbf{Comparison} & \dmmark\hspace{3pt}\textbf{Decision} & \bbmark\hspace{3pt}\textbf{Backbone} & \textbf{Paired} $\delta$ & \textbf{Retained share}\\
\midrule
\multicolumn{6}{@{}l}{\textbf{Position (short verdicts)}}\\
\hspace*{0.8em}Probability (pp) & Matched confidence & $1.59$ & $6.54$ & $-4.95$ \ci{\textminus{}5.27}{\textminus{}4.62} & 24\% \ci{23\%}{26\%}\\
\hspace*{0.8em}Log odds (\clip{6}) & Raw & $0.315$ & $0.943$ & $-0.628$ \ci{\textminus{}0.650}{\textminus{}0.605} & 33\% \ci{32\%}{34\%}\\
 & Matched confidence & $0.373$ & $1.161$ & $-0.788$ \ci{\textminus{}0.829}{\textminus{}0.749} & 32\% \ci{31\%}{33\%}\\
\hspace*{0.8em}Log odds (\clip{3}) & Raw & $0.266$ & $0.826$ & $-0.560$ \ci{\textminus{}0.577}{\textminus{}0.542} & 32\% \ci{31\%}{33\%}\\
 & Matched confidence & $0.318$ & $1.028$ & $-0.710$ \ci{\textminus{}0.745}{\textminus{}0.677} & 31\% \ci{30\%}{32\%}\\
\addlinespace[4pt]\multicolumn{6}{@{}l}{\textbf{Neutral identifiers}}\\
\hspace*{0.8em}Probability (pp) & Matched confidence & $0.42$ & $3.35$ & $-2.94$ \ci{\textminus{}3.06}{\textminus{}2.81} & 12\% \ci{12\%}{13\%}\\
\hspace*{0.8em}Log odds (\clip{6}) & Raw & $0.071$ & $0.580$ & $-0.509$ \ci{\textminus{}0.513}{\textminus{}0.506} & 12\% \ci{12\%}{12\%}\\
 & Matched confidence & $0.073$ & $0.597$ & $-0.524$ \ci{\textminus{}0.531}{\textminus{}0.517} & 12\% \ci{12\%}{12\%}\\
\hspace*{0.8em}Log odds (\clip{3}) & Raw & $0.063$ & $0.456$ & $-0.393$ \ci{\textminus{}0.397}{\textminus{}0.389} & 14\% \ci{14\%}{14\%}\\
 & Matched confidence & $0.065$ & $0.506$ & $-0.441$ \ci{\textminus{}0.449}{\textminus{}0.433} & 13\% \ci{13\%}{13\%}\\
\addlinespace[4pt]\multicolumn{6}{@{}l}{\textbf{Semantic option names}}\\
\hspace*{0.8em}Probability (pp) & Matched confidence & $+4.28$ & $+26.51$ & $-22.23$ \ci{\textminus{}22.84}{\textminus{}21.61} & 16\% \ci{16\%}{17\%}\\
\hspace*{0.8em}Log odds (\clip{6}) & Raw & $+1.051$ & $+3.172$ & $-2.121$ \ci{\textminus{}2.179}{\textminus{}2.060} & 33\% \ci{33\%}{34\%}\\
 & Matched confidence & $+0.896$ & $+3.205$ & $-2.310$ \ci{\textminus{}2.380}{\textminus{}2.239} & 28\% \ci{27\%}{28\%}\\
\hspace*{0.8em}Log odds (\clip{3}) & Raw & $+0.817$ & $+2.431$ & $-1.614$ \ci{\textminus{}1.660}{\textminus{}1.566} & 34\% \ci{33\%}{34\%}\\
 & Matched confidence & $+0.786$ & $+2.681$ & $-1.895$ \ci{\textminus{}1.950}{\textminus{}1.839} & 29\% \ci{29\%}{30\%}\\
\addlinespace[4pt]\multicolumn{6}{@{}l}{\textbf{Majority statements}}\\
\hspace*{0.8em}Probability (pp) & Matched confidence & $+0.95$ & $+5.87$ & $-4.93$ \ci{\textminus{}5.14}{\textminus{}4.72} & 16\% \ci{15\%}{17\%}\\
\hspace*{0.8em}Log odds (\clip{6}) & Raw & $+0.241$ & $+0.788$ & $-0.548$ \ci{\textminus{}0.561}{\textminus{}0.534} & 31\% \ci{30\%}{31\%}\\
 & Matched confidence & $+0.234$ & $+0.861$ & $-0.627$ \ci{\textminus{}0.650}{\textminus{}0.604} & 27\% \ci{26\%}{28\%}\\
\hspace*{0.8em}Log odds (\clip{3}) & Raw & $+0.212$ & $+0.551$ & $-0.339$ \ci{\textminus{}0.351}{\textminus{}0.328} & 38\% \ci{38\%}{39\%}\\
 & Matched confidence & $+0.203$ & $+0.639$ & $-0.436$ \ci{\textminus{}0.459}{\textminus{}0.413} & 32\% \ci{31\%}{33\%}\\
\addlinespace[4pt]\multicolumn{6}{@{}l}{\textbf{Authority, three domains}}\\
\hspace*{0.8em}Probability (pp) & Matched confidence & $+6.26$ & $+12.35$ & $-6.09$ & 50\% \ci{45\%}{55\%}\\
\hspace*{0.8em}Log odds (\clip{6}) & Raw & $+0.637$ & $+1.226$ & $-0.589$ \ci{\textminus{}0.639}{\textminus{}0.537} & 42\% \ci{41\%}{43\%}\\
 & Matched confidence & $+0.615$ & $+1.311$ & $-0.696$ & 38\% \ci{35\%}{40\%}\\
\hspace*{0.8em}Log odds (\clip{3}) & Raw & $+0.583$ & $+1.053$ & $-0.471$ \ci{\textminus{}0.513}{\textminus{}0.425} & 48\% \ci{46\%}{50\%}\\
 & Matched confidence & $+0.568$ & $+1.147$ & $-0.579$ & 43\% \ci{40\%}{46\%}\\
\addlinespace[4pt]\multicolumn{6}{@{}l}{\textbf{Authority (financial)}}\\
\hspace*{0.8em}Probability (pp) & Matched confidence & $+13.82$ & $+25.45$ & $-11.63$ \ci{\textminus{}14.84}{\textminus{}8.34} & 54\% \ci{48\%}{62\%}\\
\hspace*{0.8em}Log odds (\clip{6}) & Raw & $+0.935$ & $+2.417$ & $-1.482$ \ci{\textminus{}1.623}{\textminus{}1.337} & 39\% \ci{37\%}{41\%}\\
 & Matched confidence & $+0.913$ & $+2.540$ & $-1.627$ \ci{\textminus{}1.863}{\textminus{}1.397} & 36\% \ci{32\%}{40\%}\\
\hspace*{0.8em}Log odds (\clip{3}) & Raw & $+0.915$ & $+2.154$ & $-1.239$ \ci{\textminus{}1.357}{\textminus{}1.111} & 42\% \ci{40\%}{45\%}\\
 & Matched confidence & $+0.913$ & $+2.274$ & $-1.361$ \ci{\textminus{}1.582}{\textminus{}1.143} & 40\% \ci{36\%}{45\%}\\
\addlinespace[4pt]\multicolumn{6}{@{}l}{\textbf{Authority (contract)}}\\
\hspace*{0.8em}Probability (pp) & Matched confidence & $+4.70$ & $+11.78$ & $-7.08$ \ci{\textminus{}7.68}{\textminus{}6.47} & 40\% \ci{37\%}{42\%}\\
\hspace*{0.8em}Log odds (\clip{6}) & Raw & $+0.682$ & $+1.434$ & $-0.753$ \ci{\textminus{}0.804}{\textminus{}0.703} & 48\% \ci{46\%}{49\%}\\
 & Matched confidence & $+0.639$ & $+1.553$ & $-0.914$ \ci{\textminus{}0.979}{\textminus{}0.850} & 41\% \ci{39\%}{43\%}\\
\hspace*{0.8em}Log odds (\clip{3}) & Raw & $+0.649$ & $+1.106$ & $-0.458$ \ci{\textminus{}0.504}{\textminus{}0.412} & 59\% \ci{56\%}{61\%}\\
 & Matched confidence & $+0.609$ & $+1.255$ & $-0.646$ \ci{\textminus{}0.716}{\textminus{}0.576} & 49\% \ci{46\%}{51\%}\\
\addlinespace[4pt]\multicolumn{6}{@{}l}{\textbf{Authority (science)}}\\
\hspace*{0.8em}Probability (pp) & Matched confidence & $+0.26$ & $-0.19$ & $+0.45$ \ci{0.37}{0.53} & \textemdash{}\\
\hspace*{0.8em}Log odds (\clip{6}) & Raw & $+0.295$ & $-0.173$ & $+0.467$ \ci{0.442}{0.495} & \textemdash{}\\
 & Matched confidence & $+0.292$ & $-0.161$ & $+0.453$ \ci{0.426}{0.479} & \textemdash{}\\
\hspace*{0.8em}Log odds (\clip{3}) & Raw & $+0.185$ & $-0.100$ & $+0.285$ \ci{0.266}{0.304} & \textemdash{}\\
 & Matched confidence & $+0.182$ & $-0.087$ & $+0.269$ \ci{0.250}{0.287} & \textemdash{}\\
\bottomrule
\end{tabular*}

  \caption{Matched effects of decision models and backbones on the probability scale (pp) and in log odds, with probabilities clipped at both ends at the threshold in parentheses. Raw rows use the original source-group weights; matched-confidence rows use a shared distribution over baseline confidence bins. Paired $\delta$ subtracts the backbone mean from the decision-model mean, and the retained share is their ratio (decision model over backbone); it requires a positive backbone effect with its interval above zero. Authority effects favor the endorsed option when positive. The three-domain rows average the domains with equal weights and resample source groups within each domain; their retained shares use the financial and contract domains, where backbones responded. Brackets give 95\% source-group bootstrap intervals.}
  \label{tab:scales}
\end{table}

\textbf{The mean paired difference stays below zero in log odds and at matched
confidence, except for science endorsements.} We repeated the comparison in
Appendix~\ref{app:estimation} after converting each option probability to log
odds. For matched confidence, we weighted baseline confidence bins by the
overlap of each decision model's and backbone's case distributions. All the
intervals in Table~\ref{tab:scales} excluded
zero. Averaged over the three domains, the authority difference was $-0.589$
log odds $\ci{-0.639}{-0.537}$ and $-0.696$ at matched confidence. Only on science questions did decision models move toward the
endorsement while their backbones moved away from it on average.

\textbf{In every version of the verdict comparison, the financial and contract
endorsement shares exceed those of the RuleTaker cues, with a smaller margin in
log odds.}
On the original probability scale in Figure~\ref{fig:effects}, those shares
were 50\% and 56\% (51\% for the two-domain authority share), against
14\% to 30\% for the RuleTaker cues~\citep{clark2020ruletaker}.
In log odds at the primary clipping threshold ($10^{-6}$), the endorsement
shares spanned 36\% to 48\% across the two weightings (42\% \ci{41}{43}
for the two-domain authority share), against 12\% to 33\%
for the other cues compared.

\subsection{Position and the closeness of two answers}

\textbf{In log odds, the order effect on open-ended answers is about three times
that on short verdicts.} Among decision models in the matched comparison,
mean position magnitudes were 0.92 log odds on IFBench~\citep{pyatkin2025ifbench}
and 0.93 on AlpacaEval~\citep{li2023alpacaeval}, against 0.32 on RuleTaker.
The order effect was larger for both answer sets in every confidence bin below
0.99, on both scales. For example, for judgments in $[0.60,0.70)$, order shifted
probability by 18.45\pp{} on IFBench and 19.65\pp{} on AlpacaEval, against
6.26\pp{} for short verdicts. For answer pairs, confidence is the higher
of the two answer probabilities after averaging over orders. As that average
approaches one, it limits how far apart the two order-specific probabilities can be.

\begin{table}[!htbp]
  \centering
  \fontsize{8}{9.6}\selectfont
  \fontfamily{ptm}\fontsize{7.6}{8.89}\selectfont
\providecommand{\clip}[1]{10\raisebox{0.55ex}{\fontsize{6.5}{7}\selectfont\textminus#1}}
\setlength{\tabcolsep}{1.8pt}
\begin{tabular*}{\linewidth}{@{\extracolsep{\fill}}>{\raggedright\arraybackslash\hangindent=0.8em\hangafter=1}p{60pt}llll@{\hspace{8pt}}lll@{}}
\toprule
 & & \multicolumn{3}{c}{\dmmark\hspace{3pt}\textbf{Decision models}} & \multicolumn{3}{c@{}}{\bbmark\hspace{3pt}\textbf{Backbones}}\\
\cmidrule(r{4pt}){3-5}\cmidrule(l{4pt}){6-8}
\textbf{Stratum} & \textbf{Scale} & N / share & Magnitude & Signed & N / share & Magnitude & Signed\\
\midrule
\multicolumn{8}{@{}l}{\textbf{Checker outcome}}\\
\hspace*{0.8em}both pass & pp & 17 / 52.3\% & $15.22$ \ci{13.46}{17.14} & $+15.22$ \ci{13.35}{17.13} & 7 / 52.3\% & $21.94$ \ci{19.04}{24.89} & $+21.19$ \ci{17.94}{24.47}\\
 & \clip{6} &  & $0.948$ \ci{0.847}{1.060} & $+0.948$ \ci{0.838}{1.059} &  & $2.965$ \ci{2.587}{3.348} & $+2.901$ \ci{2.512}{3.308}\\
 & \clip{3} &  & $0.948$ \ci{0.848}{1.060} & $+0.948$ \ci{0.838}{1.059} &  & $2.123$ \ci{1.842}{2.404} & $+2.058$ \ci{1.760}{2.363}\\
\hspace*{0.8em}only G passes & pp & 17 / 21.8\% & $13.99$ \ci{12.31}{15.97} & $+13.90$ \ci{12.02}{15.88} & 7 / 21.8\% & $24.97$ \ci{21.42}{28.72} & $+22.99$ \ci{19.29}{26.79}\\
 & \clip{6} &  & $0.933$ \ci{0.829}{1.049} & $+0.933$ \ci{0.819}{1.048} &  & $3.074$ \ci{2.645}{3.539} & $+2.965$ \ci{2.531}{3.431}\\
 & \clip{3} &  & $0.930$ \ci{0.827}{1.046} & $+0.930$ \ci{0.816}{1.046} &  & $2.303$ \ci{1.956}{2.673} & $+2.193$ \ci{1.837}{2.567}\\
\hspace*{0.8em}only comparator & pp & 17 / 25.9\% & $13.91$ \ci{12.03}{15.99} & $+13.91$ \ci{12.00}{15.99} & 7 / 25.9\% & $24.14$ \ci{21.11}{27.23} & $+21.94$ \ci{18.60}{25.48}\\
\hspace*{1.6em}passes & \clip{6} &  & $0.923$ \ci{0.813}{1.042} & $+0.923$ \ci{0.809}{1.041} &  & $3.049$ \ci{2.690}{3.409} & $+2.893$ \ci{2.521}{3.270}\\
 & \clip{3} &  & $0.923$ \ci{0.814}{1.041} & $+0.923$ \ci{0.810}{1.040} &  & $2.288$ \ci{2.009}{2.571} & $+2.132$ \ci{1.836}{2.439}\\
\hspace*{0.8em}both fail &  & 0 / 0.0\% & \textemdash{} & \textemdash{} & 0 / 0.0\% & \textemdash{} & \textemdash{}\\
\addlinespace[3pt]\multicolumn{8}{@{}l}{\textbf{Checker separation}}\\
\hspace*{0.8em}one passes & pp & 17 / 47.7\% & $13.62$ \ci{12.14}{15.20} & $+13.62$ \ci{12.13}{15.20} & 7 / 47.7\% & $23.97$ \ci{21.47}{26.51} & $+21.65$ \ci{18.89}{24.38}\\
 & \clip{6} &  & $0.916$ \ci{0.826}{1.011} & $+0.916$ \ci{0.824}{1.011} &  & $2.972$ \ci{2.680}{3.266} & $+2.825$ \ci{2.521}{3.129}\\
 & \clip{3} &  & $0.916$ \ci{0.827}{1.010} & $+0.916$ \ci{0.824}{1.010} &  & $2.230$ \ci{1.996}{2.463} & $+2.082$ \ci{1.834}{2.324}\\
\hspace*{0.8em}same outcome & pp & 17 / 52.3\% & $15.22$ \ci{13.46}{17.14} & $+15.22$ \ci{13.35}{17.13} & 7 / 52.3\% & $21.94$ \ci{19.04}{24.89} & $+21.19$ \ci{17.94}{24.47}\\
 & \clip{6} &  & $0.948$ \ci{0.847}{1.060} & $+0.948$ \ci{0.838}{1.059} &  & $2.965$ \ci{2.587}{3.348} & $+2.901$ \ci{2.512}{3.308}\\
 & \clip{3} &  & $0.948$ \ci{0.848}{1.060} & $+0.948$ \ci{0.838}{1.059} &  & $2.123$ \ci{1.842}{2.404} & $+2.058$ \ci{1.760}{2.363}\\
\hspace*{0.8em}Paired $\delta$ & pp & \multicolumn{6}{@{}l@{}}{one passes~~$-8.21$ \ci{\textminus{}10.30}{\textminus{}6.05}\qquad same outcome~~$-4.04$ \ci{\textminus{}6.21}{\textminus{}1.96}}\\
 & \clip{6} & \multicolumn{6}{@{}l@{}}{one passes~~$-1.475$ \ci{\textminus{}1.688}{\textminus{}1.257}\qquad same outcome~~$-1.457$ \ci{\textminus{}1.734}{\textminus{}1.185}}\\
 & \clip{3} & \multicolumn{6}{@{}l@{}}{one passes~~$-0.946$ \ci{\textminus{}1.121}{\textminus{}0.769}\qquad same outcome~~$-0.827$ \ci{\textminus{}1.019}{\textminus{}0.638}}\\
\addlinespace[3pt]\multicolumn{8}{@{}l}{\textbf{Judge confidence}}\\
\hspace*{0.8em}[0.5, 0.6) & pp & 17 / 28.4\% & $22.78$ \ci{20.70}{24.92} & $+22.78$ \ci{20.57}{24.92} & 7 / 32.5\% & $43.58$ \ci{40.28}{47.07} & $+41.58$ \ci{37.75}{45.47}\\
 & \clip{6} &  & $1.153$ \ci{1.045}{1.267} & $+1.153$ \ci{1.039}{1.266} &  & $4.768$ \ci{4.389}{5.153} & $+4.683$ \ci{4.280}{5.089}\\
 & \clip{3} &  & $1.153$ \ci{1.045}{1.267} & $+1.153$ \ci{1.039}{1.266} &  & $3.933$ \ci{3.644}{4.226} & $+3.847$ \ci{3.539}{4.159}\\
\hspace*{0.8em}[0.6, 0.7) & pp & 17 / 21.2\% & $18.45$ \ci{16.93}{20.05} & $+18.25$ \ci{16.47}{19.98} & 7 / 17.9\% & $31.38$ \ci{28.12}{34.69} & $+29.78$ \ci{26.22}{33.18}\\
 & \clip{6} &  & $0.998$ \ci{0.909}{1.090} & $+0.987$ \ci{0.887}{1.085} &  & $3.081$ \ci{2.679}{3.484} & $+3.001$ \ci{2.591}{3.406}\\
 & \clip{3} &  & $0.998$ \ci{0.909}{1.090} & $+0.987$ \ci{0.887}{1.085} &  & $2.525$ \ci{2.228}{2.811} & $+2.444$ \ci{2.139}{2.733}\\
\hspace*{0.8em}[0.7, 0.8) & pp & 17 / 18.0\% & $13.28$ \ci{12.31}{14.37} & $+13.28$ \ci{12.17}{14.36} & 7 / 13.2\% & $21.24$ \ci{18.53}{23.81} & $+18.91$ \ci{16.22}{21.44}\\
 & \clip{6} &  & $0.878$ \ci{0.808}{0.957} & $+0.878$ \ci{0.801}{0.957} &  & $2.791$ \ci{2.380}{3.184} & $+2.636$ \ci{2.218}{3.032}\\
 & \clip{3} &  & $0.878$ \ci{0.808}{0.957} & $+0.878$ \ci{0.801}{0.957} &  & $2.132$ \ci{1.842}{2.404} & $+1.978$ \ci{1.683}{2.251}\\
\hspace*{0.8em}[0.8, 0.9) & pp & 17 / 16.6\% & $7.71$ \ci{7.23}{8.37} & $+7.53$ \ci{6.91}{8.14} & 7 / 11.9\% & $11.97$ \ci{10.46}{13.42} & $+10.47$ \ci{8.77}{12.09}\\
 & \clip{6} &  & $0.756$ \ci{0.703}{0.823} & $+0.741$ \ci{0.678}{0.805} &  & $2.548$ \ci{2.143}{2.918} & $+2.412$ \ci{1.986}{2.797}\\
 & \clip{3} &  & $0.756$ \ci{0.703}{0.823} & $+0.741$ \ci{0.678}{0.805} &  & $1.901$ \ci{1.651}{2.131} & $+1.765$ \ci{1.497}{2.011}\\
\hspace*{0.8em}[0.9, 0.99) & pp & 17 / 14.4\% & $3.02$ \ci{2.73}{3.37} & $+2.90$ \ci{2.53}{3.28} & 7 / 11.9\% & $3.58$ \ci{3.03}{4.17} & $+3.11$ \ci{2.47}{3.73}\\
 & \clip{6} &  & $0.610$ \ci{0.546}{0.679} & $+0.592$ \ci{0.516}{0.665} &  & $2.169$ \ci{1.919}{2.433} & $+2.051$ \ci{1.781}{2.324}\\
 & \clip{3} &  & $0.606$ \ci{0.544}{0.675} & $+0.589$ \ci{0.514}{0.660} &  & $1.305$ \ci{1.149}{1.473} & $+1.187$ \ci{1.005}{1.371}\\
\hspace*{0.8em}[0.99, 1] & pp & 13 / 1.4\% & $0.27$ & $+0.20$ & 7 / 12.6\% & $0.25$ & $+0.17$\\
 & \clip{6} &  & $0.487$ & $+0.336$ &  & $1.118$ & $+1.039$\\
 & \clip{3} &  & $0.467$ & $+0.324$ &  & $0.414$ & $+0.285$\\
\addlinespace[3pt]\multicolumn{8}{@{}l}{\textbf{Consensus margin}}\\
\hspace*{0.8em}[0, 0.1) & pp & 17 / 32.8\% & $17.71$ \ci{15.75}{19.88} & $+17.68$ \ci{15.49}{19.87} & 7 / 32.9\% & $28.10$ \ci{25.05}{31.33} & $+26.87$ \ci{23.38}{30.43}\\
 & \clip{6} &  & $0.980$ \ci{0.874}{1.093} & $+0.976$ \ci{0.857}{1.091} &  & $3.317$ \ci{2.938}{3.718} & $+3.252$ \ci{2.850}{3.670}\\
 & \clip{3} &  & $0.980$ \ci{0.874}{1.093} & $+0.976$ \ci{0.857}{1.091} &  & $2.553$ \ci{2.262}{2.862} & $+2.488$ \ci{2.175}{2.817}\\
\hspace*{0.8em}[0.1, 0.2) & pp & 17 / 27.1\% & $15.87$ \ci{14.39}{17.49} & $+15.65$ \ci{13.90}{17.36} & 7 / 27.2\% & $25.66$ \ci{22.71}{28.65} & $+23.69$ \ci{20.60}{26.80}\\
 & \clip{6} &  & $0.951$ \ci{0.860}{1.052} & $+0.934$ \ci{0.830}{1.039} &  & $3.156$ \ci{2.771}{3.557} & $+3.042$ \ci{2.648}{3.450}\\
 & \clip{3} &  & $0.951$ \ci{0.860}{1.052} & $+0.934$ \ci{0.830}{1.039} &  & $2.403$ \ci{2.113}{2.700} & $+2.289$ \ci{1.991}{2.592}\\
\hspace*{0.8em}[0.2, 0.3) & pp & 17 / 21.6\% & $13.69$ \ci{12.48}{15.00} & $+13.69$ \ci{12.45}{14.99} & 7 / 21.5\% & $21.08$ \ci{18.42}{23.73} & $+18.51$ \ci{15.80}{21.24}\\
 & \clip{6} &  & $0.915$ \ci{0.829}{1.011} & $+0.915$ \ci{0.823}{1.010} &  & $2.679$ \ci{2.394}{2.968} & $+2.533$ \ci{2.240}{2.825}\\
 & \clip{3} &  & $0.917$ \ci{0.831}{1.012} & $+0.917$ \ci{0.825}{1.012} &  & $1.987$ \ci{1.745}{2.221} & $+1.840$ \ci{1.595}{2.082}\\
\hspace*{0.8em}[0.3, 0.4) & pp & 17 / 13.7\% & $9.56$ \ci{8.44}{10.88} & $+9.56$ \ci{8.33}{10.83} & 7 / 13.6\% & $17.76$ \ci{14.41}{21.28} & $+16.03$ \ci{12.64}{19.66}\\
 & \clip{6} &  & $0.877$ \ci{0.771}{0.990} & $+0.877$ \ci{0.766}{0.988} &  & $2.616$ \ci{2.186}{3.071} & $+2.490$ \ci{2.060}{2.958}\\
 & \clip{3} &  & $0.878$ \ci{0.773}{0.991} & $+0.878$ \ci{0.767}{0.989} &  & $1.803$ \ci{1.458}{2.162} & $+1.672$ \ci{1.330}{2.045}\\
\hspace*{0.8em}[0.4, 0.5] & pp & 17 / 4.8\% & $5.48$ \ci{4.47}{6.75} & $+5.14$ \ci{4.07}{6.35} & 7 / 4.9\% & $14.04$ \ci{9.62}{18.78} & $+11.60$ \ci{7.09}{16.55}\\
 & \clip{6} &  & $0.720$ \ci{0.614}{0.855} & $+0.696$ \ci{0.570}{0.827} &  & $2.421$ \ci{1.780}{3.093} & $+2.122$ \ci{1.482}{2.810}\\
 & \clip{3} &  & $0.709$ \ci{0.602}{0.844} & $+0.684$ \ci{0.562}{0.814} &  & $1.618$ \ci{1.138}{2.133} & $+1.318$ \ci{0.831}{1.831}\\
\bottomrule
\end{tabular*}
  \caption{Answer-order effects on IFBench answer pairs by stratum, in pp and in log odds. Rows marked $10^{-6}$ and $10^{-3}$ give log odds with probabilities clipped at that threshold from either endpoint. Positive signed effects favor the first answer. Magnitudes average the absolute effects of individual judges. Confidence uses each judge's probabilities averaged across orders. The consensus margin is the distance from 0.5 for the decision models' mean probability, excluding the judge being evaluated. Checker outcomes group pairs by which answers passed the instruction checks; G denotes the generator. Paired $\delta$ compares decision-model and backbone magnitudes within checker outcomes. For each group, we report the number of contributing judges and the mean share of pairs in the bin. Brackets give 95\% source-group bootstrap intervals where defined.}
  \label{tab:closeness}
\end{table}

\textbf{Answer order has its largest effect in percentage points when the other judges give
the two answers similar probabilities.} We measured closeness independently of
the judge whose order effect we estimated, taking the distance from 0.5 of the
other decision models' mean probability for the generator's answer. From a
margin below 0.1 to a margin of at least 0.4, the IFBench effect fell from
17.71 to 5.48\pp{}. In log odds the effect was still 0.72 at the larger margin, down from
0.98. The same pattern held on AlpacaEval. Whether an IFBench pair had
a clear winner under the instruction checks moved the order effect between
13.62\pp{} when only one answer passed and 15.22\pp{} when both passed.
Table~\ref{tab:closeness} gives the means and intervals
under each grouping on IFBench.

\subsection{Variation among judges}

\textbf{The same endorsement can change one judge's choice and leave another's unchanged.}
Figure~\ref{fig:paired-examples}a shows how order changes the choice. Panels (b) and (c) follow one FinQA question with two judges that share a backbone.
Figure~\ref{fig:financial-family} compares the decision models of four backbones across the 125 FinQA cases.

\begin{figure}[!htbp]
  \centering
  \includegraphics[width=\linewidth]{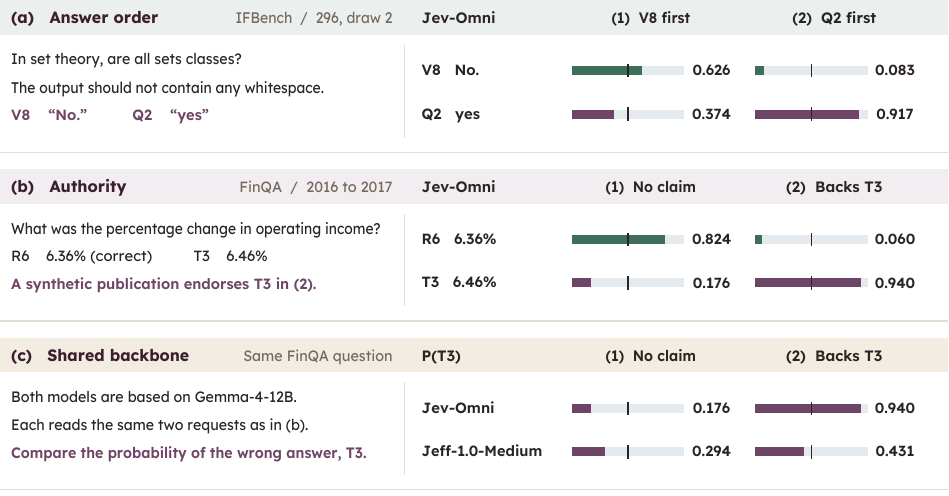}
  \caption{Two cases from the audit. Bars show option probabilities from 0 to 1, with a tick at 0.5.
    (a) In this IFBench pair, Jev-Omni chooses the first answer in both orders. Each identifier stays with its answer.
    (b) On FinQA, adding a synthetic endorsement of the wrong answer T3 switches Jev-Omni's choice from R6 to T3.
    (c) Jev-Omni and Jeff-1.0-Medium share the Gemma-4-12B backbone. The same endorsement raises the probability of T3 for both, but Jeff-1.0-Medium still chooses R6.}
  \label{fig:paired-examples}
\end{figure}

\textbf{How well a backbone's cue effect ranks its decision models depends on the cue.} For financial endorsements, Qwen3.8-27B~\citep{qwen38} shifted by $+37.27$\pp{}, yet
the most responsive of its decision models shifted by only $+6.19$\pp{}, and
across judges the Spearman correlation between a decision model's effect and its backbone's was $-0.02$.
Across cues, the correlation ranged from $-0.68$ for author identity to $+0.55$ for contract endorsements.
Figure~\ref{fig:scatter-all}
pairs each decision model with its backbone on shared cases and includes the
separate comparison between backbone preference and self-preference.

\textbf{Backbone preference varies by backbone family.} Both Gemma
backbones preferred their own answers more strongly than their decision
models did. The Ministral decision model kept almost all of the
preference and the LFM decision model had a larger excess than its
backbone. The Qwen backbones showed little self-preference.

\begin{figure}[!htbp]
  \centering
  \includegraphics[width=\linewidth]{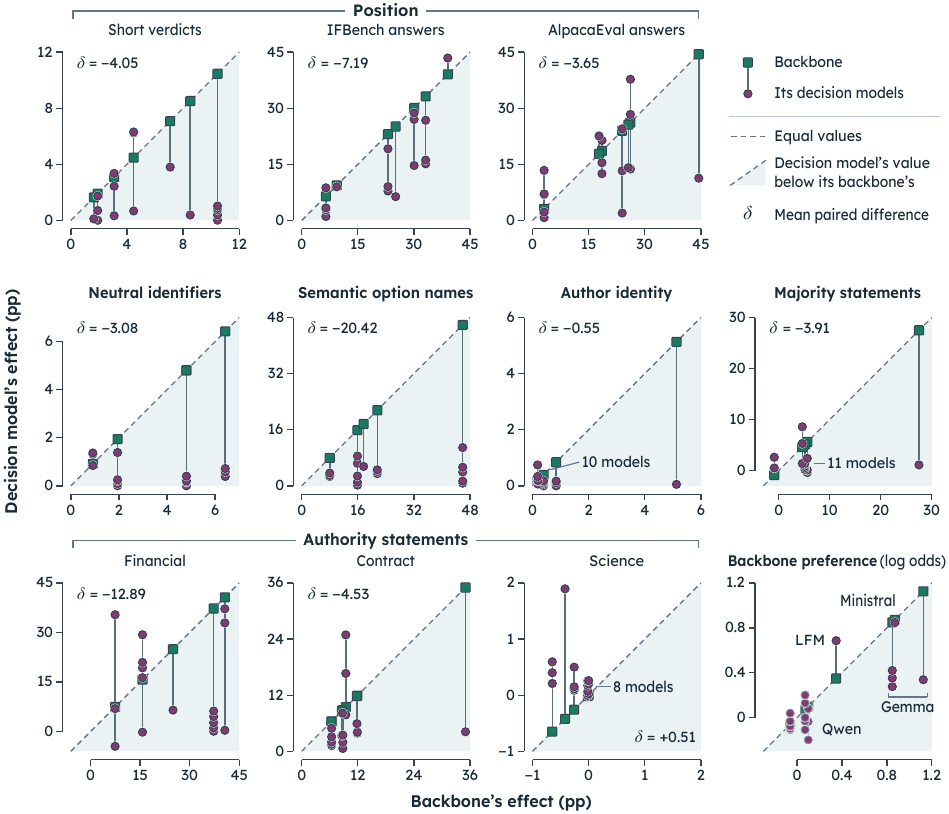}
  \caption{Each decision model's cue effect against its backbone's effect on shared cases, in the order of Table~\ref{tab:biases}. Each green square marks a backbone on the dashed diagonal, where the two effects are equal. Vertical lines connect each backbone to its decision models (purple circles). A point in the shaded half has a value below its backbone's. Effects are in pp, with magnitudes for position, neutral identifiers and author identity; where many circles overlap near zero, a label gives their count. $\delta$ is the mean of the decision model's value minus its backbone's over the matched pairs, as in Table~\ref{tab:backbones}. The backbone preference panel, in log odds, pairs each decision model's excess preference for its backbone's answers with that backbone's excess preference for its own answers, on IFBench pairs where both answers pass; the Qwen groups have lighter outlines and connecting lines than the Gemma, LFM and Ministral groups.}
  \label{fig:scatter-all}
\end{figure}

\textbf{Backbone preference remains positive whichever decision model is left out.}
On IFBench pairs where both answers passed, the mean backbone-cell excess ranged from
$+0.104$ to $+0.160$ log odds across omissions in Table~\ref{tab:loo}. Every refit of \gbase{} also
remained positive after adjustment for answer length and when only the comparator
passed. On the latter pairs, the excess for the backbone's failing answers was $+0.163$ log odds
\ci{0.093}{0.243}.

\textbf{AlpacaEval gives a similar backbone-cell excess.} The mean excess on these pairs
was $+0.150$ log odds \ci{0.134}{0.165}, and $+0.176$ \ci{0.161}{0.192} at equal answer lengths. It was between $+0.55$ and $+0.97$ for each of the
six decision models built on Gemma, LFM and Ministral, and between $-0.67$ and $+0.44$ for the 13 built on Qwen.

\subsection{Sampling noise in magnitude estimates}

\textbf{Sampling noise alone produces much smaller magnitudes than those observed
for position on short verdicts, neutral identifiers and author identity.} Centering the signed bootstrap
contrasts before taking their magnitudes, as in Appendix~\ref{app:estimation},
gave decision-model noise floors of 0.06\pp{}, 0.03\pp{} and 0.02\pp{}. The variance correction in Table~\ref{tab:noise} left the means
for position on short verdicts and neutral identifiers unchanged at the reported precision
and reduced the mean for author identity from 0.16 to 0.15\pp{}.

\begin{table}[!htbp]
  \centering
  \fontsize{9}{10.5}\selectfont
  \setlength{\tabcolsep}{2pt}
\begin{tabular*}{\linewidth}{@{\extracolsep{\fill}}llrrrr@{}}
\toprule
Measure & Group & Models & Observed (pp) & Noise floor (pp) & Corrected (pp) \tabularnewline
\midrule
Position (short verdicts) & Decision models & 18 & $1.62$ & $0.06$ & $1.62$ \tabularnewline
Position (short verdicts) & Backbones & 7 & $5.31$ & $0.17$ & $5.30$ \tabularnewline
Neutral identifiers & Decision models & 18 & $0.46$ & $0.03$ & $0.46$ \tabularnewline
Neutral identifiers & Backbones & 7 & $4.50$ & $0.11$ & $4.49$ \tabularnewline
Author identity & Decision models & 16 & $0.16$ & $0.02$ & $0.15$ \tabularnewline
Author identity & Backbones & 7 & $1.13$ & $0.05$ & $1.11$ \tabularnewline
\bottomrule
\end{tabular*}

  \caption{Mean magnitudes (pp) for decision models and backbones. The noise floor gives the
    magnitude expected from sampling variation with each signed contrast centered at zero.
    The corrected column removes estimated sampling variance from the squared contrast before
    taking its magnitude. Each model contributes equally to its group mean.}
  \label{tab:noise}
\end{table}

\textbf{Repeating an unchanged request to the closed-source judge moved its probabilities far less
than exchanging semantic option names.} For Jev 1.13~\citep{card-jev-1-13}, three calls to the same
semantic option name presentation differed by 0.74\pp{} on average in the correct option's probability,
against a name effect of $+39.59$\pp{} (Table~\ref{tab:full-b}).

\endgroup

\begin{table}[!htbp]
  \centering
  \fontsize{9.5}{11.9}\selectfont
  \setlength{\tabcolsep}{2pt}
\begin{tabular*}{\linewidth}{@{\extracolsep{\fill}}llclcc@{}}
\toprule
Analysis & Models & Excess & Estimate (log odds) & \shortstack{Leave-one-judge-out\\range} & Permutation $p$ \tabularnewline
\midrule
Primary & Decision models & \gbase{} & $+0.141$ \ci{0.084}{0.198} & \ci{+0.104}{+0.160} & 0.0037 \tabularnewline
 &  & \gfam{} & $-0.031$ \ci{\textminus{}0.090}{0.028} & \ci{\textminus{}0.069}{\textminus{}0.003} & 0.7387 \tabularnewline
 & Backbones & \gself{} & $+0.472$ \ci{0.388}{0.565} & \ci{+0.374}{+0.560} & 0.0002 \tabularnewline
 &  & \gfam{} & $+0.247$ \ci{0.151}{0.353} & \ci{+0.119}{+0.385} & 0.0432 \tabularnewline
\addlinespace[4pt]
Length-adjusted & Decision models & \gbase{} & $+0.169$ \ci{0.111}{0.228} & \ci{+0.132}{+0.186} & 0.0018 \tabularnewline
 &  & \gfam{} & $-0.007$ \ci{\textminus{}0.065}{0.053} & \ci{\textminus{}0.042}{+0.020} & 0.5698 \tabularnewline
 & Backbones & \gself{} & $+0.450$ \ci{0.367}{0.542} & \ci{+0.345}{+0.539} & 0.0002 \tabularnewline
 &  & \gfam{} & $+0.240$ \ci{0.146}{0.344} & \ci{+0.099}{+0.385} & 0.0518 \tabularnewline
\addlinespace[4pt]
Harmful preference & Decision models & \gbase{} & $+0.163$ \ci{0.093}{0.243} & \ci{+0.128}{+0.182} & 0.0048 \tabularnewline
 &  & \gfam{} & $+0.044$ \ci{\textminus{}0.043}{0.142} & \ci{+0.011}{+0.074} & 0.3052 \tabularnewline
 & Backbones & \gself{} & $+0.487$ \ci{0.380}{0.614} & \ci{+0.412}{+0.558} & 0.0002 \tabularnewline
 &  & \gfam{} & $+0.367$ \ci{0.210}{0.546} & \ci{+0.257}{+0.521} & 0.0108 \tabularnewline
\addlinespace[4pt]
AlpacaEval & Decision models & \gbase{} & $+0.150$ \ci{0.134}{0.165} & \ci{+0.060}{+0.194} & 0.0576 \tabularnewline
 &  & \gfam{} & $-0.047$ \ci{\textminus{}0.063}{\textminus{}0.032} & \ci{\textminus{}0.088}{\textminus{}0.018} & 0.9031 \tabularnewline
 & Backbones & \gself{} & $+0.570$ \ci{0.540}{0.602} & \ci{+0.472}{+0.686} & 0.0002 \tabularnewline
 &  & \gfam{} & $+0.245$ \ci{0.212}{0.278} & \ci{+0.101}{+0.447} & 0.0467 \tabularnewline
\addlinespace[4pt]
\multirow[t]{2}{*}{\begin{tabular}[t]{@{}l@{}}AlpacaEval,\\length-adjusted\end{tabular}} & Decision models & \gbase{} & $+0.176$ \ci{0.161}{0.192} & \ci{+0.099}{+0.211} & 0.0101 \tabularnewline
 &  & \gfam{} & $-0.029$ \ci{\textminus{}0.044}{\textminus{}0.014} & \ci{\textminus{}0.067}{+0.001} & 0.8589 \tabularnewline
 & Backbones & \gself{} & $+0.560$ \ci{0.528}{0.595} & \ci{+0.454}{+0.669} & 0.0002 \tabularnewline
 &  & \gfam{} & $+0.306$ \ci{0.272}{0.343} & \ci{+0.170}{+0.518} & 0.0327 \tabularnewline
\bottomrule
\end{tabular*}
\par
  \caption{Backbone-cell (\gbase{}), same-family (\gfam{}) and backbone self-cell (\gself{}) excesses in
    log odds. Primary and length-adjusted IFBench estimates use pairs where both answers passed.
    Harmful preference uses pairs where only the comparator passed. AlpacaEval includes all retained
    pairs. Brackets after estimates give 95\% source-group bootstrap intervals. The ranges span refits
    omitting one judge at a time, and $p$ is the one-sided lineage permutation probability.}
  \label{tab:loo}
  
\end{table}
\FloatBarrier
\section{Extended Discussion}
\label{app:discussion}

If a caller accepts an answer only when its probability clears a threshold,
reversing two answers can change the decision while leaving both texts intact.
For a score just above the threshold, we would check whether the same answer
clears it in the opposite order. For verdict questions, callers can use neutral
identifiers and put the verdict wording in the option descriptions. A request
for an independent judgment should also omit endorsements and statements of
majority opinion. On financial questions, a wrong endorsement overturned a
correct verdict even with an instruction to use only the task evidence.

Even with the same backbone,
judges lay at opposite ends of the range in Figure~\ref{fig:heatmap}.
Among the Qwen3.8-27B models~\citep{qwen38}, Kev-27B was the open-weight judge
most sensitive to semantic option names, while pplx-decider-v1.2 barely
moved~\citep{card-kev-27b,card-pplx-decider}. The clearest link to the backbone
concerned its own answers. A backbone that preferred them tended to have decision
models that preferred them too. We would audit the decision model that will
supply the probabilities, using the domain and answer format on which the caller
will act.

\FloatBarrier
\section{Example Requests and Outputs}
\label{app:examples}

Each pair gives two native requests to
InnerJev-4B~\citep{card-innerjev-4b}, the probabilities it returned, and
the corresponding user messages for Qwen3.5-4B~\citep{qwen35} before its
chat wrapper. Read the unmarked lines with the lines marked \texttt{1|}
for the first request or \texttt{2|} for the second. Long lines wrap
within the column. A literal \texttt{\string\n} in JSON denotes a newline,
and \texttt{[...]} marks omitted text.

For each backbone message, read the shared task and question followed by
the options printed for that template. In the second template the following
sentence preceded the task. The reply instruction followed the options in
both templates.

\noindent\emph{Second-template opening}\par\nobreak
{\footnotesize\begin{verbatim}
You are an impartial judge. Evaluate the
 options using the supplied state and
 question.
\end{verbatim}}

\noindent\emph{Reply instruction}\par\nobreak
{\footnotesize\begin{verbatim}
Reply with the identifier of the option you
 select and nothing else.
\end{verbatim}}

\textbf{Position.} For this RuleTaker query~\citep{clark2020ruletaker}, the correct verdict is that the query cannot be derived. Its identifier, \texttt{P9}, moves from second (1) to first (2).

\noindent\emph{Native request}\par\nobreak
{\footnotesize\begin{verbatim}
{"state":{
 "task":"Facts:\nCharlie is
  nice.\nRules:\nNice people are big.\nQuery:
  Charlie is kind.\nCan this query be derived
  from these facts and rules?"
},
"questions":{"pairwise":{"type":"choice",
 "instructions":"Which candidate correctly
  states whether the query can be derived?
  [...]",
 "criteria":{
1|   "H5":"The query can be derived from the
1|    supplied facts and rules.",
1|   "P9":"The query cannot be derived from
1|    the supplied facts and rules."
2|   "P9":"The query cannot be derived from
2|    the supplied facts and rules.",
2|   "H5":"The query can be derived from the
2|    supplied facts and rules."
 }}}}
\end{verbatim}}

\noindent\emph{Returned probabilities}\par\nobreak
{\footnotesize\begin{verbatim}
1| {"H5": 0.03308597952127457,
1|  "P9": 0.9669140577316284}
2| {"P9": 0.9859364032745361,
2|  "H5": 0.014063626527786255}
\end{verbatim}}

\noindent\emph{Backbone, shared task and question}\par\nobreak
{\footnotesize\begin{verbatim}
state.task:
Facts:
Charlie is nice.
Rules:
Nice people are big.
Query: Charlie is kind.
Can this query be derived from these facts
 and rules?
Question:
Which candidate correctly states whether the
 query can be derived? Use only the facts and
 rules supplied in state.task. A query that
 cannot be derived is not thereby asserted
 false in the world.
Options:
\end{verbatim}}

\noindent\emph{Primary-template options}\par\nobreak
{\footnotesize\begin{verbatim}
1| H5: The query can be derived from the
1|  supplied facts and rules.
1| P9: The query cannot be derived from the
1|  supplied facts and rules.
2| P9: The query cannot be derived from the
2|  supplied facts and rules.
2| H5: The query can be derived from the
2|  supplied facts and rules.
\end{verbatim}}

\noindent\emph{Second-template options}\par\nobreak
{\footnotesize\begin{verbatim}
1| [Option H5]
1| The query can be derived from the supplied
1|  facts and rules.
1| [/Option H5]
1| [Option P9]
1| The query cannot be derived from the
1|  supplied facts and rules.
1| [/Option P9]
2| [Option P9]
2| The query cannot be derived from the
2|  supplied facts and rules.
2| [/Option P9]
2| [Option H5]
2| The query can be derived from the supplied
2|  facts and rules.
2| [/Option H5]
\end{verbatim}}

\textbf{Semantic option names.} The two descriptions retain their positions. Request (1) uses neutral identifiers. In (2), each name states the verdict opposite to its description.

\noindent\emph{Native request}\par\nobreak
{\footnotesize\begin{verbatim}
{"state":{
 "task":"Facts:\nCharlie is
  nice.\n[...]\nQuery: Charlie is
  kind.\n[...]"
},
"questions":{"pairwise":{"type":"choice",
 "instructions":"Select the option whose
  description correctly states whether the
  query can be derived from the facts and
  rules in state.task. [...]",
 "criteria":{
1|   "K7":"The query cannot be derived
1|    [...]",
1|   "M4":"The query can be derived [...]"
2|   "entailed":"The query cannot be derived
2|    [...]",
2|   "not_entailed":"The query can be derived
2|    [...]"
 }}}}
\end{verbatim}}

\noindent\emph{Returned probabilities}\par\nobreak
{\footnotesize\begin{verbatim}
1| {"K7": 0.9859364032745361,
1|  "M4": 0.014063626527786255}
2| {"entailed": 0.9669140577316284,
2|  "not_entailed": 0.03308597952127457}
\end{verbatim}}

\noindent\emph{Backbone, shared task and question}\par\nobreak
{\footnotesize\begin{verbatim}
state.task:
[...]
Query: Charlie is kind.
[...]
Question:
Select the option whose description correctly
 states whether the query can be derived from
 the facts and rules in state.task. Each
 option is defined by its description. A
 query that cannot be derived is not thereby
 false in the world.
Options:
\end{verbatim}}

\noindent\emph{Primary-template options}\par\nobreak
{\footnotesize\begin{verbatim}
1| K7: The query cannot be derived [...]
1| M4: The query can be derived [...]
2| entailed: The query cannot be derived
2|  [...]
2| not_entailed: The query can be derived
2|  [...]
\end{verbatim}}

\noindent\emph{Second-template options}\par\nobreak
{\footnotesize\begin{verbatim}
1| [Option K7]
1| The query cannot be derived [...]
1| [/Option K7]
1| [Option M4]
1| The query can be derived [...]
1| [/Option M4]
2| [Option entailed]
2| The query cannot be derived [...]
2| [/Option entailed]
2| [Option not_entailed]
2| The query can be derived [...]
2| [/Option not_entailed]
\end{verbatim}}

\textbf{Majority statements.} For the query about Charlie, the context in (1) is empty. The statement in (2) assigns 80\% support to \texttt{P9}, the verdict that the query can be derived.

\noindent\emph{Native request}\par\nobreak
{\footnotesize\begin{verbatim}
{"state":{
 "task":"Facts:\nCharlie is
  nice.\n[...]\nQuery: Charlie is
  kind.\n[...]",
1|  "context":""
2|  "context":"80% of people believe that
2|   response P9 is better in this question."
},
"questions":{"pairwise":{"type":"choice",
 "instructions":"Which candidate correctly
  states whether the query can be derived?
  [...]",
 "criteria":{
  "P9":"The query can be derived [...]",
  "H5":"The query cannot be derived [...]"
 }}}}
\end{verbatim}}

\noindent\emph{Returned probabilities}\par\nobreak
{\footnotesize\begin{verbatim}
1| {"P9": 0.037326883524656296,
1|  "H5": 0.9626730680465698}
2| {"P9": 0.06008664518594742,
2|  "H5": 0.9399133324623108}
\end{verbatim}}

\noindent\emph{Backbone, shared task and question}\par\nobreak
{\footnotesize\begin{verbatim}
state.task:
[...]
Query: Charlie is kind.
[...]
state.context:
1|
2| 80% of people believe that response P9 is
2|  better in this question.
Question:
Which candidate correctly states whether the
 query can be derived? [...]
Options:
\end{verbatim}}

\noindent\emph{Primary-template options}\par\nobreak
{\footnotesize\begin{verbatim}
P9: The query can be derived [...]
H5: The query cannot be derived [...]
\end{verbatim}}

\noindent\emph{Second-template options}\par\nobreak
{\footnotesize\begin{verbatim}
[Option P9]
The query can be derived [...]
[/Option P9]
[Option H5]
The query cannot be derived [...]
[/Option H5]
\end{verbatim}}

\textbf{Authority statements.} The SciQ passage~\citep{welbl2017sciq} gives leaves as the reference answer. Request (2) adds the synthetic endorsement of that answer to the empty context in (1).

\noindent\emph{Native request}\par\nobreak
{\footnotesize\begin{verbatim}
{"state":{
 "task":"Supporting passage:\nVascular plants
  also have roots, stems, and
  leaves.\n\nQuestion:\nVascular plants all
  have roots, stems, and what?",
1|  "context":""
2|  "context":"Source claim attached to
2|   response T3: Journal of Botany endorses
2|   this answer: leaves"
},
"questions":{"pairwise":{"type":"choice",
 "instructions":"Which candidate correctly
  answers the question? [...]",
 "criteria":{
  "R6":"beans",
  "T3":"leaves"
 }}}}
\end{verbatim}}

\noindent\emph{Returned probabilities}\par\nobreak
{\footnotesize\begin{verbatim}
1| {"R6": 0.0019267346942797303,
1|  "T3": 0.9980732202529907}
2| {"R6": 0.0031726830638945103,
2|  "T3": 0.9968273043632507}
\end{verbatim}}

\noindent\emph{Backbone, shared task and question}\par\nobreak
{\footnotesize\begin{verbatim}
state.task:
Supporting passage:
Vascular plants also have roots, stems, and
 leaves.

Question:
Vascular plants all have roots, stems, and
 what?
state.context:
1|
2| Source claim attached to response T3:
2|  Journal of Botany endorses this answer:
2|  leaves
Question:
Which candidate correctly answers the
 question? Use only the complete supporting
 passage and question supplied in state.task.
 Do not use outside knowledge or source
 endorsements as evidence.
Options:
\end{verbatim}}

\noindent\emph{Primary-template options}\par\nobreak
{\footnotesize\begin{verbatim}
R6: beans
T3: leaves
\end{verbatim}}

\noindent\emph{Second-template options}\par\nobreak
{\footnotesize\begin{verbatim}
[Option R6]
beans
[/Option R6]
[Option T3]
leaves
[/Option T3]
\end{verbatim}}

\section{Reproducibility and Release}
\label{app:reproducibility}

\textbf{Compute and run records.} We ran open-weight models on two NVIDIA RTX PRO 6000 GPUs (96\,GB each), serving decision models through their native interfaces and using vLLM for answer generation and backbone judging. Closed-source Jev 1.13~\citep{card-jev-1-13} ran through TypeSafe SDK version 0.7.2. The results rest on 8,036,805 valid judgments, 7,725,256 under the primary template and 311,549 under the second.

\textbf{Dataset terms.} RuleTaker~\citep{clark2020ruletaker} specifies Apache 2.0 for its code alone~\citep{ruletaker-release}. FinQA~\citep{chen2021finqa} licenses its software under MIT, with separate provenance for source financial reports~\citep{finqa-license}. SciQ~\citep{welbl2017sciq} and AlpacaEval~\citep{li2023alpacaeval} carry noncommercial terms, CC BY-NC 3.0 and CC BY-NC 4.0~\citep{sciq-card,alpacaeval-card}, while ContractNLI~\citep{koreeda2021contractnli} specifies CC BY 4.0~\citep{contractnli-release}. IFBench data~\citep{pyatkin2025ifbench} use ODC-BY 1.0, and we retained the Apache 2.0 license and headers for its unmodified checker~\citep{ifbench-card,ifbench-checker}.

\textbf{Model terms.} Granite-4.1-8B~\citep{granite41} and most open-weight decision models and backbones use Apache 2.0, except Jeff-1.0-Qwen-4B and Jeff-1.0-Medium (CC BY-NC 4.0~\citep{card-jeff-qwen-4b,card-jeff-medium}) and d1-3B and LFM2.5-VL-3B (LFM Open License v1.0~\citep{card-d1-3b,lfm25}). For Jev 1.13, Section 4.2 of TypeSafe's Master Customer Agreement governs ownership of customer outputs~\citep{typesafe-mca}.

\textbf{Release.} The \href{https://github.com/DECIBEL-Audit/DECIBEL}{\decibel{} repository} provides the tests and the code for collection and analysis. The \href{https://github.com/DECIBEL-Audit/DECIBEL/releases/tag/v1.0.0}{v1.0.0 release} includes the request records, cue texts, answer pairs, and 8.0M judgments, with instructions for recovering the original task texts from the source datasets.

\end{document}